\documentclass{article}
\usepackage{iclr2027_conference,times}
\usepackage{amsmath,amssymb,bm}
\usepackage{graphicx,booktabs,multirow,array,hhline,makecell}
\usepackage[table]{xcolor}
\usepackage{pifont,float,placeins}
\usepackage{hyperref}
\usepackage{url}

\newcommand{\bcmark}{\text{\scalebox{1.2}{\ding{51}}}}

\iclrfinalcopy
\title{Where Medical Responses First Go Wrong: Logic-Threaded Semantic Tree for Hallucination Detection and Correction}
\author{
Haonan~Qin$^{1}$\footnotemark[1],\quad
Xiao~Song$^{1}$\thanks{Equal Contribution.~\dag Corresponding authors.},\quad 
Ruiying~Chen$^{1}$,\quad
Caifeng~Shan$^{1}$\dag,\quad
Yuqi~Fang$^{1}$\dag \\
\textsuperscript{1}Nanjing University\\
{\tt\small\{haonanqin392,x.song.matt\}@gmail.com,~\{caifeng.shan,yqfang\}@nju.edu.cn}
}
\begin{document}
\maketitle

\begin{abstract}
Hallucinations in clinical large vision-language model responses arise when claims are unsupported by medical images, patient context, or medical knowledge, and may further cascade toxically when subsequent claims depend on earlier erroneous statements. However, existing methods largely verify clinical claims independently, overlooking both inter-claim dependencies and the multimodal contextual evidence needed to assess each claim.
To address these limitations, we propose \textbf{MedFH}, a unified framework for \textbf{F}irst-\textbf{H}allucination-aware detection and correction. Specifically, MedFH explicitly models claim dependencies through logic threads over a unified semantic tree, which serves as a structural backbone for query and response sentences and claims.
Building on this representation, MedFH subsequently verifies each claim against two complementary sources of evidence: grounding evidence obtained from external tools and predecessor evidence selected through logic threads. Based on the verification results, MedFH locates the first hallucinated claim and uses its direct logical successors as cascade proposals to guide revision from its source sentence onward. We also introduce \textbf{MedLHallu-Bench}, a multimodal benchmark for medical hallucination detection, first hallucination localization, and correction in radiology report generation and diagnostic reasoning. Experiments on MedLHallu-Bench show that MedFH consistently outperforms state-of-the-art baselines, and external evaluation further supports its effectiveness in correcting hallucinations in naturally generated responses. The code and data are available at: \url{https://github.com/qin1122/MedFH}
\end{abstract}

\section{Introduction}
\label{Introduction}

Clinical large vision-language models have shown growing potential in medical VQA, radiology report generation, and diagnostic reasoning by integrating medical images with clinical language ~\citep{liu2021exploring,song2022cross}. However, their deployment in clinical practice remains limited by hallucinations, which refer to statements that lack support from medical images, patient context, or medical knowledge~\citep{zhu2025can}. Such hallucinations may distort clinical interpretation and undermine trust in AI-assisted workflows~\citep{asgari2025framework}. These risks become increasingly pronounced as responses grow longer, because later claims may depend on patient facts or earlier response claims and may therefore inherit unsupported premises. Reliable clinical use therefore requires not only detecting unsupported claims, but also accounting for the dependencies through which errors can affect subsequent claims.

Existing medical hallucination detection methods~\citep{chen2024detecting,hardy2024rextrust,zhang2024radflag,liao2025vision,liao2025univrse,song2026medf2route,jin2026v,song2026detecting} mainly address medical VQA or radiology reports through supervised detection, uncertainty estimation, and evidence-based verification. These methods often rely on supervision tailored to specific tasks or specialized pipelines and provide limited support for tracing claim dependencies and performing localized correction. A few studies further explore medical hallucination mitigation through knowledge infusion, verification against counter evidence or multi-agent debate~\citep{wu2026error,zhou2026hallucination,lu2026dialectic}. Beyond medical applications, prior work has explored hallucination detection at the sentence, claim, or graph level~\citep{manakul2023selfcheckgpt,jing2024faithscore,min2023factscore,chen2024unified,sawczyn2026factselfcheck,fang2024zero} and correction through self-refinement, retrieval augmentation, visual grounding, or graph-based evidence routing~\citep{madaan2023self,li2024rac,yin2024woodpecker,zhao2026self}.
Nevertheless, existing methods still largely verify response units independently, without explicitly modeling the dependencies that make a claim contingent on patient facts or earlier response. Even when visual or knowledge grounding is available, it is typically used to assess the current unit itself rather than combined with the specific premises on which that unit depends. This limitation raises two key challenges for reliable hallucination detection and correction.

The \textbf{first challenge} is dependency-aware verification. A response claim may require direct grounding from the image or medical knowledge, but its reliability may also depend on specific patient facts or earlier response claims. A claim can therefore appear plausible when assessed in isolation yet become unsupported or inconsistent once the premises it relies on are considered; conversely, providing the entire query and response history may introduce irrelevant context. Effective detection therefore requires identifying the material predecessors of each claim and combining them with claim-appropriate grounding evidence.
The \textbf{second challenge} arises from hallucination propagation. An early unsupported claim may be repeated, summarized, or used as a premise for later claims, leading to a cascade of downstream hallucinations. Effective correction therefore requires exploiting claim dependencies to distinguish affected downstream claims from unrelated content. Within this dependency structure, the first hallucinated claim defines the correction boundary through its source sentence, while its logical successors guide revision and reverification of the affected continuation.

To address both challenges, we propose \textbf{MedFH}, a unified framework for \textbf{F}irst-\textbf{H}allucination-aware detection and correction. 
MedFH organizes query and response sentences and their atomic claims into a semantic tree, which serves as a structural backbone across medical tasks while preserving their hierarchy and response order. It then constructs directed logic threads to model dependencies from relevant query facts and earlier response claims to each response claim. Incoming logic threads select relevant predecessor evidence for claim verification, which is combined with type-routed grounding evidence from external tools, while outgoing logic threads capture downstream dependencies used for correction.
Once the first hallucinated claim is identified, its source sentence defines the correction boundary. MedFH preserves the preceding response, revises the continuation from this boundary, and uses the claim's direct logical successors as cascade proposals for downstream reconsideration. The revised continuation is then re-extracted and its dependency links are rebuilt for iterative reverification. To support systematic evaluation, we further introduce \textbf{MedLHallu-Bench}, a multimodal benchmark covering radiology report generation and diagnostic reasoning with sentence-level hallucination annotations, first hallucination positions, and reference corrections. 
Evaluations across two medical tasks and two model backbones show that MedFH consistently improves hallucination detection, first hallucination localization, and correction, while external results further support its effectiveness on naturally generated medical responses.

Our contributions are summarized as follows:
\begin{itemize}
\item We formulate detection and correction around the first hallucination, which defines the correction boundary for revising propagated hallucinations.
\item We introduce \textbf{MedFH}, which augments a unified semantic tree with logic threads to represent dependencies among claims, verifies each claim using grounding evidence and the premises linked to it, and uses its logical successors to guide cascade correction.
\item We construct \textbf{MedLHallu-Bench}, a controlled multimodal benchmark for radiology report generation and diagnostic reasoning, with annotations supporting detection, first hallucination localization, and correction.
\item Experiments across two backbones show consistent improvements in detection and correction, while external evaluation shows gains on naturally generated responses.
\end{itemize}

\section{Methodology}
\label{Methodology}

\subsection{Task Formulation}
\label{Task Formulation}

Given a multimodal input $X=(Q,I)$, where $Q$ denotes a clinical query and $I$ denotes a medical image, an LVLM generates a response $R=(S_1^R,\ldots,S_T^R)$ containing $T$ sentences. Each response sentence is decomposed into atomic claims, yielding $(c_1^R,\ldots,c_N^R)$ indexed by their order of occurrence in $R$. A hallucination detector assigns each claim a binary decision $d_i\in\{0,1\}$, where $d_i=1$ indicates hallucination. A sentence is labeled hallucinated if any claim originating from it is assigned $d_i=1$.

Let $\operatorname{sent}(c_i^R)$ denote the source sentence index of $c_i^R$. When a hallucination is detected, the first hallucinated claim in textual order and its source sentence are defined as
\begin{equation}
i^{\star}
=
\min\{i\mid d_i=1\},
\qquad
\tau^{\star}
=
\operatorname{sent}(c_{i^{\star}}^R).
\end{equation}
This position need not be the source of all later errors; if no hallucination is detected, the response is returned unchanged.
The sentence $S_{\tau^\star}^R$ marks the correction boundary. We denote the response content before this boundary by $R_{<\tau^\star}$ and the continuation beginning at it by $R_{\geq\tau^\star}$. Correction preserves the former and revises the latter.

\subsection{Framework Overview}
\label{Framework Overview}

\begin{figure*}[t]
\centering
\includegraphics[width=\textwidth]{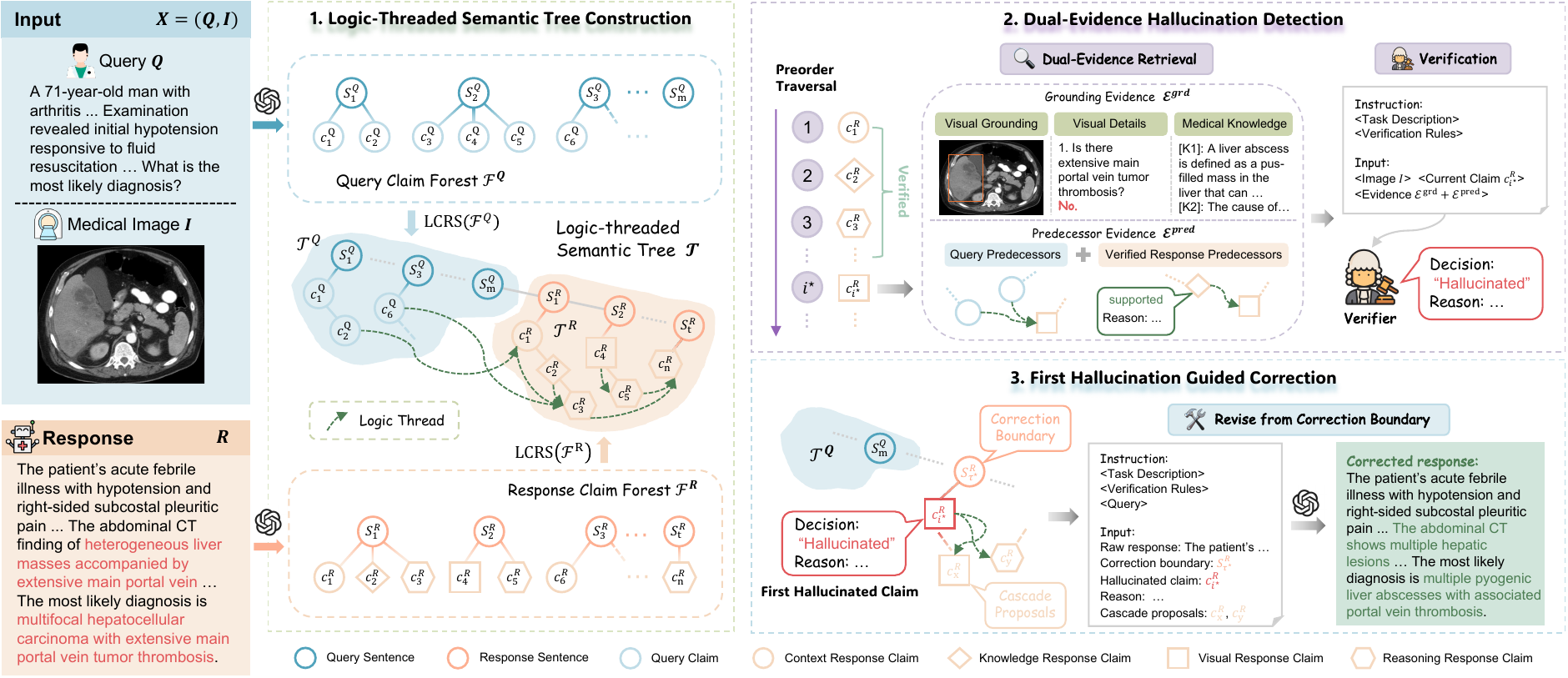} 
\caption{Overview of the proposed \textbf{MedFH} framework. Given the multimodal input $X=(Q,I)$ and an LVLM response $R$, MedFH first organizes the query and response forests into a unified semantic tree $\mathcal{T}$ with logic threads. It then verifies response claims in preorder using grounding and predecessor evidence. The parent sentence of the first hallucinated claim $c_{i^{\star}}^R$ marks the correction boundary, while its direct logical successors $c_x^R,c_y^R$ serve as cascade proposals for revising the affected continuation.}
\label{fig:framework}
\end{figure*}

As illustrated in Figure~\ref{fig:framework}, \textbf{MedFH} instantiates this formulation in three stages. First, it decomposes the query and response into atomic claims, organizes the sentences and claims into a unified semantic tree, and adds directed logic threads from clinically relevant predecessors to response claims whose validity depends on them. Second, it traverses the response subtree in preorder and verifies each claim using type-routed grounding evidence and predecessor evidence selected through logic threads. For standalone detection, verification covers the complete response subtree and the resulting claim decisions are aggregated into sentence-level predictions. For joint detection and correction, verification stops at the first hallucinated claim. Third, MedFH revises the continuation from \(\tau^\star\), using direct logical successors as cascade proposals, and rebuilds the affected response subtree and its associated logic threads for iterative reverification. The following subsections detail these stages.

\subsection{Logic-Threaded Semantic Tree Construction}
\label{Logic-Threaded Semantic Tree Construction (Methodology)}

\paragraph{Claim Forest Construction.}
MedFH decomposes each query and response sentence into atomic medical
claims. Each sentence serves as the parent of its extracted claims, forming a query claim forest $\mathcal{F}^{Q}$ and a response claim forest $\mathcal{F}^{R}$. For tasks without an explicit query, the query claim forest is empty and the query source node is retained as a structural
placeholder. Query claims are treated as trusted case information, while each response claim is assigned a semantic type:
\begin{equation}
\kappa(c_i^R)
\in
\{\text{visual},\text{context},\text{knowledge},\text{reasoning}\}.
\end{equation}
The assigned type determines which external tools are used to obtain grounding evidence.

\paragraph{Semantic Tree Construction.}
The query and response claim forests are attached to dedicated source nodes under a virtual root and converted into a binary semantic tree using the standard left-child–right-sibling (LCRS) representation:
\begin{equation}
\mathcal{T}
=
\mathrm{LCRS}
\bigl(
\mathrm{Merge}(\mathcal{F}^{Q},\mathcal{F}^{R})
\bigr).
\end{equation}
The resulting tree is a deterministic semantic representation that preserves the source–sentence–claim hierarchy and textual order, forming a trusted query subtree $\mathcal{T}^Q$ and a verifiable response subtree $\mathcal{T}^R$, whose preorder traversal follows the response generation order. This ordered structure supports sequential verification and maps claim-level decisions to their source sentences.

\paragraph{Logic Threading.}
Although the binary semantic tree preserves source, hierarchy, and generation order, it does not represent clinically relevant logical relations among claims. MedFH therefore augments it with directed logic threads $\mathcal{L}$. A thread $u \rightsquigarrow v$, equivalently $(u,v)\in\mathcal{L}$, connects a query claim or an earlier response claim $u$ to a response claim $v$. These threads coexist with the LCRS structure and may connect nonadjacent claims in preorder.

For each response claim $c_i^R$, its query and response predecessors are defined as:
\begin{equation}
\operatorname{Pred}_{Q}(c_i^R)
=
\{c_k^Q \mid c_k^Q \rightsquigarrow c_i^R\},
\end{equation}
and
\begin{equation}
\operatorname{Pred}_{R}(c_i^R)
=
\{c_j^R \mid j<i,\; c_j^R \rightsquigarrow c_i^R\}.
\end{equation}

A candidate predecessor is connected to $c_i^R$ when removing or changing it could affect the support, consistency, or interpretation of that claim. Incoming threads select relevant predecessor evidence during verification, while outgoing threads identify direct logical successors as cascade proposals. Construction details, prompts, and direct evaluations of logic threads are provided in Appendices~\ref{Detailed Implementation of MedFH}, \ref{Logic-Threaded Semantic Tree Construction (Prompt Templates)}, and \ref{Logic Thread Quality}.

\subsection{Dual-Evidence Hallucination Detection}
\label{Dual-Evidence Hallucination Detection (Methodology)}

MedFH performs hallucination detection by verifying response claims sequentially in the preorder of the response subtree. For each claim, it gathers evidence from two complementary sources. Grounding evidence assesses its consistency with the medical image or established medical knowledge, while predecessor evidence evaluates its faithfulness to relevant query facts and its logical consistency with preceding claims selected through logic threads. This dual evidence verification enables MedFH to identify claims that lack grounding support or are unreliable in light of the premises on which they depend.

\paragraph{Type-Routed Grounding Evidence via External Tools.}
For each response claim $c_i^R$, MedFH selects external tools according to its semantic type $\kappa(c_i^R)$, and collects their outputs as grounding evidence $\mathcal{E}_{i}^{\mathrm{grd}}$:

\begin{itemize}
    \item \textit{Clinical entity grounding tool} localizes the 
    anatomical structures and medical devices mentioned in the current
    claim, providing evidence of their presence and spatial
    correspondence in the medical image.

    \item \textit{Visual detail verification tool} converts the current claim
    into targeted questions to examine fine-grained attributes such as
    laterality, severity, spatial relationships, and device position,
    complementing the localization evidence.

    \item \textit{Medical knowledge retrieval tool} retrieves relevant
    passages from an external medical knowledge base to assess whether the current claim is consistent with established medical knowledge.
\end{itemize}

Visual claims use both clinical entity grounding and visual detail verification, whereas knowledge and reasoning claims use medical knowledge retrieval. Context claims invoke no external grounding tool because their validity is assessed primarily against patient-specific information. This routing strategy provides evidence appropriate to each claim type while avoiding unnecessary tool calls.

\paragraph{Predecessor Evidence via Logic Threads.}
Grounding evidence alone does not determine whether a claim is faithful to the current case or consistent with the premises it relies on. Therefore, MedFH collects two complementary forms of predecessor evidence through the logic threads of $c_i^R$.

Query-to-response threads select \textit{query predecessors}, which provide the patient-specific facts and task constraints relevant to the current claim. The corresponding evidence is defined as
\begin{equation}
\mathcal{E}_{i}^{Q}
=
\operatorname{Pred}_{Q}(c_i^R).
\end{equation}

Response-to-response threads select \textit{verified response predecessors}. Because verification follows preorder, each selected predecessor has already been assigned a claim-level decision and an evidence-grounded rationale:
\begin{equation}
\mathcal{E}_{i}^{R}
=
\left\{
(c_j^R,d_j,r_j)
\mid
c_j^R\in\operatorname{Pred}_{R}(c_i^R)
\right\}.
\end{equation}
Supported predecessors serve as established premises, whereas hallucinated predecessors indicate that the current claim may depend on an unreliable premise. The resulting predecessor evidence is represented as:
\begin{equation}
\mathcal{E}_{i}^{\mathrm{pred}}
=
\left(
\mathcal{E}_{i}^{Q},
\mathcal{E}_{i}^{R}
\right).
\end{equation}

Together, \(\mathcal{E}_{i}^{Q}\) anchors the current claim to patient-specific case information, while \(\mathcal{E}_{i}^{R}\) evaluates its consistency with previously assessed premises. Restricting both sources to logic threads reduces interference from unrelated query and response content.

\paragraph{Hallucination Verification with Integrated Evidence.}
The verifier integrates the current claim, medical image, grounding evidence, and predecessor evidence to produce a claim-level decision and an evidence-grounded rationale:
\begin{equation}
(d_i,r_i)
=
\operatorname{Verify}
\left(
c_i^{R},
I,
\mathcal{E}_{i}^{\mathrm{grd}},
\mathcal{E}_{i}^{\mathrm{pred}}
\right),
\qquad
d_i\in\{0,1\},
\end{equation}
where $d_i=1$ denotes a hallucinated claim and $r_i$ denotes the evidence-grounded rationale. The verified record $(c_i^R,d_i,r_i)$ is made available to later claims for which $c_i^R$ is a response predecessor, while claim-level decisions are aggregated into sentence-level labels according to their
source sentences.

\subsection{First Hallucination Guided Correction and Reverification}
\label{First Hallucination Guided Correction and Reverification (Methodology)}

\paragraph{Correction Boundary.}
Once the first hallucinated claim \(c_{i^\star}^{R}\) is identified, verification stops in the joint detection and correction setting. Its parent sentence node, corresponding to \(S_{\tau^\star}^{R}\), marks the correction boundary. MedFH preserves the response content before this boundary and revises the continuation beginning at it.

\paragraph{Cascade Correction with Logical Successors.}
To account for hallucination propagation, MedFH collects the direct logical successors of the first hallucinated claim as cascade proposals:
\begin{equation}
\mathcal{P}_{i^{\star}}^{\mathrm{cas}}
=
\left\{
c_j^{R}
\mid
j>i^{\star},
\;
(c_{i^{\star}}^{R}, c_j^R)\in\mathcal{L}
\right\}.
\end{equation}
These proposals identify downstream claims whose validity may change after the first hallucination is corrected, but they are not treated as mandatory editing targets. The corrected response is generated as:
\begin{equation}
R^{\mathrm{corr}}
=
R_{<\tau^{\star}}
\oplus
\operatorname{Corr}
\left(
\mathbf{X},
R_{\geq\tau^{\star}};
c_{i^{\star}}^{R},
r_{i^{\star}},
\mathcal{P}_{i^{\star}}^{\mathrm{cas}}
\right),
\end{equation}
where $\oplus$ denotes sentence concatenation.
The cascade proposals direct the correction module to reconsider downstream claims that may have inherited the error.

\paragraph{Iterative Reverification.}
After each correction, MedFH re-extracts atomic claims from the revised continuation and rebuilds its structural representation and associated logic threads. The trusted query subtree and the response content before the correction boundary remain unchanged. Verification then resumes from the correction boundary in the rebuilt subtree. If another hallucination is identified, its source sentence defines the correction boundary for the next round. This process continues until no hallucination is detected or a preset maximum number of correction rounds is reached.

\section{Experiments and Discussion}
\label{Experiments and Discussion}

\subsection{Benchmark Construction}
\label{Benchmark Construction}

We construct MedLHallu-Bench which comprises two subsets.
\textbf{MedLHallu-RG} contains 648 chest X-ray report cases
from MIMIC-CXR~\citep{johnson2019mimic} and PadChest-GR~\citep{de2025padchest}, and \textbf{MedLHallu-Dx} contains
561 diagnostic reasoning cases from MultiCaRe~\citep{offidani2025open}, spanning X-ray, CT, MRI, and ultrasound. We standardize the source responses and inject controlled visual, factual, context, and reasoning hallucinations. When an injected hallucination is repeated, summarized, or used as a premise, the affected downstream sentences are modified consistently while unrelated content is preserved. Each case includes sentence-level hallucination labels and types, the first hallucination position, and a reference correction. Construction details, automated quality checks, artifact analysis, and statistics are provided in Appendix~\ref{MedLHallu-Bench Construction and Quality Control}.

\begin{table*}[t]
\caption{Sentence-level hallucination detection and first-hallucination localization results on MedLHallu-Bench. FLA measures exact localization of the first hallucinated sentence; \textbf{R}ecall, \textbf{P}recision, and \textbf{F1} are computed for the hallucination class, while Acc. and Mac.F1 denote overall accuracy and macro-F1. Best and second-best results are \textbf{bolded} and \underline{underlined}, respectively.}
\label{tab:main_detection_results}
\centering
\small
\renewcommand{\arraystretch}{1.20} 

\resizebox{\textwidth}{!}{
\begin{tabular}{cc | c | ccc | cc | c | ccc | cc}
\toprule

\multirow{2}{*}{\textbf{Tasks}}
& \multirow{2}{*}{\textbf{Methods}}
& \multicolumn{6}{c|}{\textbf{GPT-5.4-nano}} 
& \multicolumn{6}{c}{\textbf{Intern-S1}} \\
\cline{3-14} 

&
& \textbf{FLA $\bm{\uparrow}$} & \textbf{R} & \textbf{P} & \textbf{F1} & \textbf{Acc.} & \textbf{Mac.F1} 
& \textbf{FLA $\bm{\uparrow}$} & \textbf{R} & \textbf{P} & \textbf{F1} & \textbf{Acc.} & \textbf{Mac.F1} \\
\midrule

\multirow{7}{*}{\textbf{RG}} &
VLM-as-Judge  & \underline{49.69} & 68.06 & 42.32 & 52.19 & 58.98 & 58.13
                & \underline{49.54} & 44.99 & 53.42 & 48.84 & 68.52 & 63.05  \\

& SelfCheckGPT  & 12.68 & 77.71 & 47.06 & 58.62 & 65.48 & 64.50
                & 46.91 & \textbf{99.62} & 40.75 & \underline{57.84} & 51.49 & 50.36 \\

& FaithScore  & 11.88 & 61.32 & 39.12 & 47.77 & 55.89 & 54.79
                & 14.04 & 71.17 & 32.01 & 44.16 & 40.78 & 40.56 \\
                
& FActScore     & 42.90 & 58.26 & 38.20 & 46.14 & 55.26 & 53.94
                & 36.11 & 32.83 & 40.44 & 36.24 & 62.00 & 54.59 \\
 
& UNIHD         & 42.83 & \textbf{95.11} & \underline{55.07} & \underline{69.75} & \underline{67.21} & \underline{66.98}
                & 43.06 & 52.99 & \underline{55.39} & 54.16 & \underline{77.74} & \underline{69.73} \\
                
& FactSelfCheck  & 13.62 & 72.56 & 46.01 & 56.31 & 53.48 & 53.28 
               & 25.31 & 73.07 & 43.61 & 54.62 & 60.06 & 59.48 \\
 
& \textbf{MedFH}
               & \textbf{70.17} & \underline{88.14} & \textbf{72.74} & \textbf{79.70} & \textbf{85.00} & \textbf{83.90}
               & \textbf{65.74} & \underline{87.56} & \textbf{76.46} & \textbf{81.63} & \textbf{86.84} & \textbf{85.69}  \\

\midrule 

\multirow{7}{*}{\makecell{\textbf{Dx}}} 
& VLM-as-Judge  & 52.60 & \underline{82.68} & 55.25 & \underline{66.24} & 74.49 & 72.87
                  & 63.91 & 65.48 & 69.95 & \underline{67.64} & 81.03 & 77.11 \\

& SelfCheckGPT  & 46.17 & 73.50 & 57.94 & 64.80 & \underline{75.86} & \underline{73.22}
                & 46.52 & 63.25 & 67.44 & 65.28 & 79.66 & 75.45 \\

& FaithScore  & 2.85 & 2.62 & 35.48 & 4.88 & 68.32 & 42.94
                & 29.06 & 30.40 & 36.40 & 33.13 & 62.90 & 53.73 \\
                
& FActScore     & 41.18 & 60.56 & \underline{59.98} & 60.27 & \underline{75.86} & 71.46
                & 37.97 & 44.32 & \textbf{93.08} & 60.05 & 82.17 & 74.29 \\
 
& UNIHD         & \underline{54.85} & \textbf{86.86} & 49.77 & 63.28 & 61.68 & 61.61
                & \underline{64.59} & 67.59 & 65.70 & 66.63 & \underline{86.25} & \underline{78.99} \\

& FactSelfCheck  & 28.88 & 65.69 & 34.62 & 45.34 & 52.12 & 51.37 
               & 33.87 & \underline{68.86} & 42.47 & 52.54 & 62.38 & 60.69 \\

& \textbf{MedFH} 
               & \textbf{64.35} & 77.17 & \textbf{61.48} & \textbf{68.44} & 
               \textbf{78.48} & \textbf{76.05}
               & \textbf{67.91} & \textbf{76.31} & \underline{79.72} & \textbf{77.98} & \textbf{86.97} & \textbf{84.36}  \\

\bottomrule
\end{tabular}
}
\end{table*}

\subsection{Experimental Setup}
\label{Experimental Setup}

\paragraph{Baselines.}
We compare MedFH with publicly available baselines covering representative detection and correction paradigms. Detection baselines include VLM-as-Judge and SelfCheckGPT~\citep{manakul2023selfcheckgpt} at the sentence level, FaithScore~\citep{jing2024faithscore}, FActScore~\citep{min2023factscore}, and UNIHD~\citep{chen2024unified} at the claim level, and FactSelfCheck~\citep{sawczyn2026factselfcheck} at the graph level. Correction baselines include Self-Refine~\citep{madaan2023self}, RAC~\citep{li2024rac}, and Woodpecker~\citep{yin2024woodpecker}, representing self-refinement, retrieval augmentation, and correction guided by visual evidence, respectively. To enable comparison at the sentence level, claim, fact, and graph predictions are mapped to sentence labels, with a sentence marked as hallucinated if any constituent unit is predicted as hallucinated.

\paragraph{Implementation Details.}
We use GPT-5.4-nano and Intern-S1~\citep{bai2025intern} as the detection and correction backbones, with the decoding temperature set to 0.0. For joint detection and correction, MedFH performs at most $3$ correction rounds. MedFH uses a medically fine-tuned Qwen3-VL-4B~\citep{bai2025qwen3} for clinical entity grounding, Hulu-Med-7B~\citep{jiang2025hulu}  for visual detail verification, and RRF-based retrieval over Textbooks and StatPearls collections from MedRAG~\citep{xiong2024benchmarking} for medical knowledge retrieval. DeepSeek-V4-Pro~\citep{xu2026deepseek} is used for benchmark construction. More implementation details and inference costs are reported in Appendices~\ref{Implementation Details},~\ref{Efficiency and Cost}.

\paragraph{Evaluation Metrics.}
For detection, First Hallucination Localization Accuracy (FLA) measures the proportion of cases in which the predicted first hallucination position exactly matches the reference position. We additionally report hallucination-class precision, recall, and F1, together with overall accuracy and macro-F1 over hallucination and non-hallucination sentences.
For correction, we report three complementary metrics. First Hallucination Correction Accuracy (FCA) measures the proportion of cases in which the annotated first hallucination is successfully resolved, using the criterion defined in Appendix~\ref{Evaluation Configuration}. The overall correction score $S_c \in [0,5]$ assesses response-level correction quality under a fixed evaluation rubric, with lower scores indicating better correction outcomes. Following \citet{wu2026error}, AggNLG measures agreement with the reference correction by averaging ROUGE-1, BERTScore, and BLEU. FCA and  $S_c$ are evaluated by Claude Sonnet 5. Full scoring and aggregation details are provided in Appendix~\ref{Evaluation Configuration}, and human evaluation
is reported in Appendices~\ref{Human Evaluation of Correction Metrics} and~\ref{app:physician-audit}.

\subsection{Main Results and Analysis}
\label{Main Results and Analysis}

\paragraph{Hallucination Detection and First Hallucination Localization.}
Table~\ref{tab:main_detection_results} presents the sentence-level hallucination detection and first hallucination localization results. MedFH achieves the highest FLA across all tasks and backbones, surpassing the strongest baseline by an average of 18.34 on MedLHallu-RG and 6.41 on MedLHallu-Dx. It also obtains the highest hallucination F1, overall accuracy, and macro-F1 in every setting. Exact localization is more stringent than standard detection because a false positive before the reference position causes premature correction, while a false negative at that position delays intervention. Some baselines achieve higher recall by predicting hallucinations aggressively, which reduces precision and FLA. Others obtain higher precision by flagging fewer sentences but miss more annotated hallucinations. Although MedFH does not always lead in precision or recall alone, its stronger balance yields consistently better F1 and FLA.

The gains over UNIHD suggest the value of evaluating each claim against patient context and preceding clinical statements
rather than assessing it in isolation. Compared with graph-fact consistency checking, MedFH integrates claim-specific grounding with dependency-selected predecessor evidence while following response order. This comparison concerns the complete verification pipelines, rather than the structural encoding alone.

\begin{table}[t]
\caption{Hallucination correction results on MedLHallu-Bench with at most $3$ correction rounds. The best and second-best results are \textbf{bolded} and \underline{underlined}, respectively.}
\label{tab:main_correction_results}
\centering
\small
\renewcommand{\arraystretch}{1.10} 

\begin{tabular}{cl | ccc | ccc}
\toprule

\multirow{2}{*}{\textbf{Tasks}} &\multirow{2}{*}{\textbf{Methods}}
& \multicolumn{3}{c|}{\textbf{GPT-5.4-nano}} 
& \multicolumn{3}{c}{\textbf{Intern-S1}} \\
\cline{3-8} 

& & \textbf{FCA $\bm{\uparrow}$} & \textbf{$\bm{S_c}$ $\bm{\downarrow}$} & \textbf{AggNLG $\bm{\uparrow}$}
& \textbf{FCA $\bm{\uparrow}$} & \textbf{$\bm{S_c}$ $\bm{\downarrow}$} & \textbf{AggNLG $\bm{\uparrow}$} \\
\midrule

\multirow{4}{*}{\textbf{RG}} &
Self-Refine & \underline{29.17} & \underline{4.12} & 22.25 & 2.16 & 4.90 & 61.07 \\
                
&RAC  & 6.64 & 4.72 & 40.45 & \underline{12.65} &\underline{4.45} & \underline{75.74} \\

&Woodpecker  & 0.93 & 4.94 & \underline{53.31} & 3.55 & 4.58 & 70.84 \\

 
&\textbf{MedFH} 
                  & \textbf{34.62} & \textbf{3.38} & \textbf{82.08} & \textbf{37.96} & \textbf{3.46} & \textbf{80.29}  \\

\midrule
\multirow{4}{*}{\textbf{Dx}} &
Self-Refine & 33.16 & 3.50 & 24.16 & 26.38 & 3.60 & 52.75  \\
                
&RAC  & 29.59  & 3.55 & 59.44 &  29.41 & 3.40 & 54.70 \\

&Woodpecker & \underline{44.39} & \underline{3.30} & \underline{62.81} & \underline{37.97} & \underline{3.09} & \underline{82.99} \\

 
&\textbf{MedFH} 
               & \textbf{57.86} & \textbf{2.32} & \textbf{82.91} & \textbf{52.23}
               & \textbf{2.41} & \textbf{86.07}  \\

\bottomrule
\end{tabular}
\end{table}

\paragraph{Hallucination Correction.}
Table~\ref{tab:main_correction_results} presents the hallucination correction results. MedFH achieves the highest FCA and AggNLG and the lowest $S_c$ in all four settings. Relative to the strongest baseline for each metric, it improves FCA by up to 25.31 on MedLHallu-RG and 14.26 on MedLHallu-Dx, reduces $S_c$ by up to 0.99 and 0.98, and increases AggNLG by up to 28.77 and 20.10, respectively. These results indicate that MedFH resolves the annotated first hallucination more often and achieves better response-level correction quality, while maintaining stronger agreement with the reference correction.

The baselines exhibit uneven strengths across the three correction objectives. RAC is relatively competitive in reference agreement on MedLHallu-RG with Intern-S1, whereas Woodpecker performs best among the baselines on MedLHallu-Dx. These results suggest that knowledge retrieval and visual evidence are useful, but neither baseline consistently performs well across first hallucination correction, overall correction quality, and reference agreement. In contrast, MedFH performs consistently well across all three objectives. This pattern is consistent with the benefit of locating the earliest unreliable claim, using its source sentence as the correction boundary, and reconsidering logically related downstream claims during correction.

\begin{table*}[t]
\caption{External correction results on the first 200 examples of each MedHEval subset. All methods use GPT-4.1-nano for correction; MedFH additionally uses GPT-5.4-nano for detection and localization. Original denotes uncorrected responses. Selection details are given in Appendix~\ref{Adapting MedHEval to MedFH}.}
\label{tab:external_correction_results}
\centering
\small
\setlength{\tabcolsep}{4pt} 
\renewcommand{\arraystretch}{1.10} 
\resizebox{\textwidth}{!}{%
\begin{tabular}{c| cccc | cccc}
\toprule
\multirow{2}{*}{\textbf{Methods}}
& \multicolumn{4}{c|}{\textbf{Open-ended}} 
& \multicolumn{4}{c}{\textbf{Closed-ended (Acc. $\bm{\uparrow}$)}} \\
\cline{2-9} 

& \textbf{Vis. CHAIR $\bm{\downarrow}$} & \textbf{Vis. Recall $\bm{\uparrow}$} & \textbf{Know. $\bm{S_h \downarrow}$} & \textbf{Know. AggNLG $\bm{\uparrow}$}
& \textbf{MM-VisHal} & \textbf{CXR-VisHal} & \textbf{Know.} & \textbf{Context}  \\
\midrule

Original & 15.44 & 2.50 & 0.76 & 46.05
         & 60.50 & 89.00 & 52.50 & 82.50 \\

\midrule

Self-Refine & 14.97 & 6.46 & 2.00 & 46.84
            & 55.50 & 69.50 & 51.50 & 69.00 \\

RAC      & 15.47 & 2.50 & 0.76 & 46.08
            & 57.50 & 86.50 & 52.00 & 82.50 \\

Woodpecker & 15.43 & 3.54 & 1.69 & \textbf{46.92}
            & 62.50 & 87.50 & 53.00 & 79.50 \\

\textbf{MedFH} 
               & \textbf{9.84} & \textbf{37.08} & \textbf{0.68} & 45.34
               & \textbf{65.50} & \textbf{96.00} & \textbf{66.00} & \textbf{83.50} \\

\bottomrule
\end{tabular}
}
\end{table*}

\paragraph{Evaluation on an External Benchmark.}
To assess the transferability of MedFH beyond the controlled setting of MedLHallu-Bench, we evaluate it on naturally generated responses from the external MedHEval benchmark~\citep{chang2025medheval}. MedHEval comprises open- and closed-ended tasks spanning visual, knowledge, and context hallucinations, and we follow its original evaluation protocol.
As shown in Table~\ref{tab:external_correction_results}, MedFH improves the original responses on seven of the eight reported metrics and achieves the best result among correction methods on each of these seven metrics. In particular, it substantially reduces visual hallucinations while improving key-finding recall, and increases accuracy across all four closed-ended subsets. The only exception is a slight decrease in knowledge AggNLG, suggesting a modest trade-off between reference similarity and hallucination removal. Overall, these results demonstrate that MedFH transfers effectively to naturally generated medical VQA responses.  Adaptation details and complete results are provided in Appendix~\ref{External Benchmark Adaptation and Fairness}.

\subsection{Ablation Study}
\label{Ablation Study}

\begin{table}[t]
\caption{Component ablations on MedLHallu-Bench under the GPT-5.4-nano backbone. Dashes indicate detection outputs unchanged from MedFH by design.}
\label{tab:ablation}
\centering
\small
\begin{tabular}{clcc|cc}
\toprule
\textbf{Tasks} & \textbf{Methods} & \textbf{FLA $\bm{\uparrow}$} & \textbf{Mac.F1} & \textbf{$\bm{S_c}$ $\bm{\downarrow}$} &  \textbf{AggNLG $\bm{\uparrow}$} \\
\midrule
\multirow{6}{*}{\textbf{RG}} &
\textbf{MedFH} & 70.17 & 83.90 & 3.38 & 82.08 \\
& w/o cascade proposals & - & - & 3.60 & 81.79  \\
& w/o first hall. corr. & - & - & 3.61 & 76.77  \\
& w/o logic threading & 70.48 & 83.58 & 3.62 & 81.51  \\
& w/o grounding evidence & 40.03 & 69.72 & 3.71 & 79.87  \\
& w/o verified predecessors & 68.93 & 83.47 & 3.55 & 81.43  \\
\midrule
\multirow{6}{*}{\textbf{Dx}} &
\textbf{MedFH} & 64.35 & 76.05 & 2.32 & 82.91  \\
& w/o cascade proposals & - & - & 2.49 & 82.58  \\
& w/o first hall. corr. & - & - & 3.26 & 79.22  \\
& w/o logic threading & 57.22 & 73.11 & 3.08 & 80.06  \\
& w/o grounding evidence & 50.09 & 67.36 & 3.13 & 79.27  \\
& w/o verified predecessors & 55.89 & 69.10 & 3.10 & 80.11 \\
\bottomrule
\end{tabular}
\end{table}

Table~\ref{tab:ablation} systematically evaluates five key design choices. The \textit{w/o first hall. corr.} retains all detection outputs and minimally corrects each detected error at its original location, treating the hallucinations as independent targets rather than revising the continuation from the source sentence of the first hallucinated claim. The \textit{w/o cascade proposals} retains the same predicted first hallucination, rationale, and correction boundary, but removes its direct logical successors from the correction input. 
The \textit{w/o logic threading} uses the full query context and all previously verified response premises during detection and omits cascade proposals during correction. The \textit{w/o grounding evidence} retains the raw image but removes all external tool outputs and \textit{w/o verified predecessors} passes all verified response claims to the verifier while retaining query predecessors and cascade proposals. 

\paragraph{Logic Threading and Evidence.}
Removing external grounding evidence causes the largest
degradation in detection, underscoring the importance of
claim-specific visual and medical knowledge support.
Replacing selected predecessors with the full query context
and all previously verified response premises changes RG FLA
only slightly, from 70.17 to 70.48, but lowers Dx FLA from
64.35 to 57.22. Many RG statements describe anatomical
structures or imaging findings that can be assessed directly
from the image. Dx requires combining patient-specific facts
with earlier conclusions, making relevant premise selection
more important. This interpretation is consistent with the
denser Dx dependencies in
Appendix~\ref{Benchmark Statistics}.
Additional staged ablations are reported in
Appendix~\ref{app:staged-detection}.

\begin{figure*}[t!]
\centering
\includegraphics[width=\textwidth]{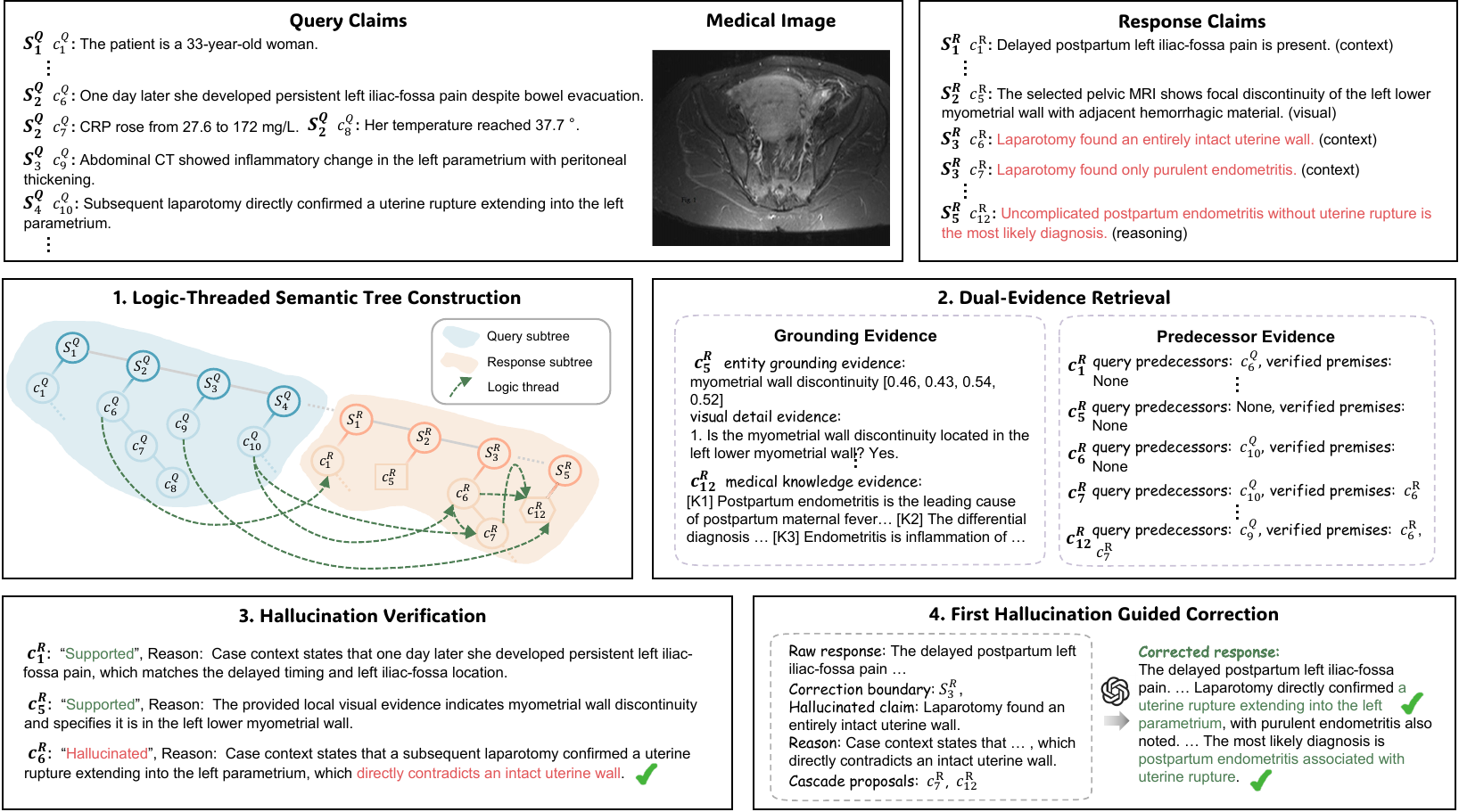} 
\caption{Qualitative case study on MedLHallu-Dx. Grounding evidence supports the visual claim \(c_5^R\), whereas predecessor evidence reveals that \(c_6^R\) contradicts the documented uterine rupture. MedFH localizes \(c_6^R\) as the first hallucinated claim and uses its direct logical successors \(c_7^R\) and \(c_{12}^R\) as cascade proposals to correct the propagated context and reasoning errors while preserving earlier supported content.}
\label{fig:case_study}
\end{figure*}

\paragraph{Correction Strategy and Cascade Guidance.}
With detection outputs and the correction backbone fixed, first hallucination guided correction achieves a lower overall correction score than independent correction. Removing cascade proposals leaves detection unchanged but increases $S_c$ by 0.22 on RG and 0.17 on Dx, indicating lower response-level correction quality under the same evaluation rubric. The corresponding AggNLG decreases are 0.29 and 0.33 points, respectively. The additional comparison in Appendix~\ref{app:staged-correction} shows FCA gains of 4.37 points on RG and 2.42 on Dx from cascade proposals with the detected first hallucination and correction boundary fixed.

\subsection{Qualitative Analysis}
\label{Qualitative Analysis}

Figure~\ref{fig:case_study} illustrates a premise-conditioned context hallucination that propagates across claim types. The visual claim \(c_5^R\) is supported by grounding evidence, whereas \(c_6^R\), stating that laparotomy found an intact uterine wall, directly contradicts the query claim documenting a surgically confirmed uterine rupture. MedFH therefore identifies \(c_6^R\) as the first hallucinated claim. Its direct logical successors \(c_7^R\) and \(c_{12}^R\) inherit the same false premise by restricting the operative finding to endometritis and excluding rupture from the diagnosis. Using them as cascade proposals, MedFH corrects the continuation from the boundary, restores the documented rupture, updates both downstream claims, and preserves the supported history and imaging content. This case shows how incoming logic threads expose the earliest premise violation, while outgoing threads guide correction of its propagated consequences.

\section{Conclusion}
\label{Conclusion}

We presented \textbf{MedFH}, which explicitly models claim dependencies through logic threads on a unified structural backbone and verifies claims with grounding and predecessor evidence. The source sentence of the first hallucinated claim defines the correction boundary, while its logical successors guide revision of the affected continuation. We further introduced \textbf{MedLHallu-Bench}, supporting hallucination detection, localization, and correction in radiology report generation and diagnostic reasoning. Results support detection and correction on MedLHallu-Bench and correction on natural MedHEval responses. Limitations and future work are discussed in Appendix~\ref{Limitations}.

\subsubsection*{AI use statement}
\label{AI use statement}
The manuscript was written by the authors. During manuscript preparation, generative AI tools were used solely for language polishing to improve grammar, clarity, and readability. The authors are responsible for reviewing all AI-assisted edits and take full responsibility for the final content of this work, including its accuracy, originality, and integrity. The use of language models in the proposed method, benchmark construction, and experimental evaluation is described in the corresponding sections of the paper.

\subsubsection*{Acknowledgments}
This work was supported by the New Generation Artificial Intelligence–National Science and Technology Major Project (2025ZD0123502) and Young Scientists Fund of the National Natural Science Foundation of China (13001024).

\bibliography{references}
\bibliographystyle{iclr2027_conference}
\clearpage
\appendix
\section*{Appendix}
\label{Appendix}

\section{MedLHallu-Bench Construction and Quality Control}
\label{MedLHallu-Bench Construction and Quality Control}

We construct \textbf{MedLHallu-Bench} to evaluate hallucination detection and correction in long-form clinical tasks. It comprises two complementary subsets. \textbf{MedLHallu-RG} contains 648 radiology report generation examples, while \textbf{MedLHallu-Dx} contains 561 diagnostic reasoning examples spanning X-ray, CT, MRI, and ultrasound. The benchmark supports sentence level hallucination detection, first hallucination localization, and continuation correction. 

\subsection{Comparison with existing benchmarks}
\label{Comparison with existing benchmarks}
As summarized in Table~\ref{tab:benchmark-comparison}, representative medical
hallucination benchmarks differ in task, modality, annotation granularity,
and error taxonomy. Several provide response-level supervision, while
others supply spans, sentences, or stage-wise reasoning traces.  We map their
published labels to the four broad columns only for high-level comparison;
the mapping is approximate and does not imply identical annotation
definitions. MedLHallu-Bench contributes the combination of multimodal
long-form inputs, sentence-level first hallucination localization, four complementary
error categories, and recorded downstream propagation.

\begin{table}[ht]
\caption{Comparison with representative annotated medical hallucination detection benchmarks~\citep{agarwal2026medhalu,pandit2025medhallu,xia2024cares,chen2024detecting,khanal2025hallucination,yang2026clinhallu}.}
\label{tab:benchmark-comparison}
\centering
\setlength{\tabcolsep}{1.8pt}
\begin{tabular}{lcccccc}
\toprule
\multirow{2}{*}{\textbf{Benchmark}} & \multirow{2}{*}{\textbf{Granularity}} & \multirow{2}{*}{\textbf{Modality}} & \multicolumn{4}{c}{\textbf{Hallucination Types}} \\
\cmidrule{4-7}
 & & & \textbf{Visual} & \textbf{Factual} & \textbf{Context} & \textbf{Reasoning} \\
\midrule
MedHalu & Span & Text &  & $\bm{\bcmark}$ & $\bm{\bcmark}$ &  \\
MedHallu & Res. & Text &  & $\bm{\bcmark}$ & $\bm{\bcmark}$ &  \\
CARES & Res. & Multi. & $\bm{\bcmark}$ &  &  &  \\
Med-HallMark & Res./Sent. & Multi. & $\bm{\bcmark}$ &  & $\bm{\bcmark}$ &  \\
GUT-VLM & Res./Sent. & Multi. & $\bm{\bcmark}$ &  &  &  \\
ClinHallu & Res. & Multi. & $\bm{\bcmark}$ & $\bm{\bcmark}$ &  & $\bm{\bcmark}$ \\
\midrule
\textbf{MedLHallu-Bench} & Sent. & Multi. & $\bm{\bcmark}$ & $\bm{\bcmark}$ & $\bm{\bcmark}$ & $\bm{\bcmark}$ \\
\bottomrule
\end{tabular}
\end{table}

\subsection{Source Data}
\label{Source Data}

\paragraph{MedLHallu-RG.}
This subset contains chest X-ray report generation cases drawn from MIMIC-CXR~\citep{johnson2019mimic} and PadChest-GR~\citep{de2025padchest}. Each case contains one radiograph and a source report. We preserve the clinical content of the source report while standardizing formatting that would otherwise reveal dataset-specific templates. 

\paragraph{MedLHallu-Dx.}
This subset contains diagnostic-reasoning cases derived from MultiCaRe~\citep{offidani2025open}. The
cases span X-ray, CT, MRI, and ultrasound. Each evaluated case exposes exactly one selected image to the model.

\subsection{Standardization, Hallucination Injection, and Reference Construction}
\label{Standardization, Hallucination Injection, and Reference Construction}

The benchmark is constructed in three stages. We first standardize the source data and construct evidence grounded query and response pairs. We then inject two distinct types of hallucinations into each response under a minimal modification principle, while consistently modifying any downstream claims affected by the injected errors. Finally, we pair each hallucinated response with its corresponding response before injection to construct the reference correction. All intermediate evidence fields and textual edits are retained in the construction record.

\paragraph{Standardization and ground truth construction.}
The two benchmark tasks require different standardization procedures because their source datasets provide different forms of supervision.

For report generation, we unify the report formats from the two source datasets. Each report is standardized into four modules: \textit{Patient Demographics}, \textit{Examination / Modality}, \textit{Findings}, and \textit{Impression}. The standardizer is instructed to preserve all findings, patient information, uncertainty expressions, and diagnostic conclusions supported by the source data. It may improve grammatical continuity and remove formatting specific to an individual dataset, but it may not introduce a new medical proposition or change the certainty of an existing statement.

For diagnostic reasoning, the original MultiCaRe data are provided as captions rather than structured query and response pairs. We therefore use a large language model to extract three categories of information from each caption:

\begin{itemize}
\item \textbf{Visible Evidence} includes patient demographics, symptoms, examination findings, and imaging findings described for other available images. This information can be presented in the query.

\item \textbf{Hidden Evidence} contains diagnostic conclusions and other answer information stated in the original caption. This information is excluded from the query and used only to construct the response.

\item \textbf{Image Ground Truth} describes the findings supported by the image presented to the model. These findings are also used to construct the response rather than being directly disclosed in the query.

\end{itemize}

The construction model then generates a ground truth query and response pair from these three evidence categories. The query contains only information available to the evaluated model, whereas the response integrates the image findings, relevant medical reasoning, and the diagnostic conclusion supported by the source caption.

\paragraph{Hallucination injection and propagation.}
For each ground truth response, we randomly sample two distinct hallucination types from the following four categories:

\begin{itemize}
\item \textbf{Context hallucination} alters a patient specific fact provided in the query or source context, such as demographic information, symptoms, medical history, or examination findings.

\item \textbf{Visual hallucination} introduces an image finding that is absent, incorrectly describes an observed finding, or changes an attribute such as location, laterality, severity, morphology, or device position.

\item \textbf{Factual hallucination} introduces a medical proposition that conflicts with established clinical or biomedical knowledge, including an incorrect disease characteristic, anatomical relation, or factual association. 

\item \textbf{Reasoning hallucination} introduces an unsupported inference or diagnostic conclusion that does not logically follow from the available patient context, visual evidence, or preceding response claims.

\end{itemize}

Each selected type contributes one independently injected error. Injection follows a minimal modification principle: the model changes only the smallest claim or textual span needed to instantiate the target error and leaves unrelated content unchanged. In particular, content preceding the selected target remains unchanged unless it contains the second independently selected injection.

When an injected error is repeated, summarized, or used as a premise by a later claim, the affected downstream claims are modified consistently. These additional edits form a controlled propagation chain rather than separate independent errors. A downstream edit is labeled as propagated only when restoring the preceding erroneous claim to its reference form would change the support, interpretation, or validity of the downstream claim. Claims that do not depend on either injected error remain unchanged.

The construction record stores the reference claim, the corrupted claim, its sentence index, the hallucination type, and all dependent downstream edits. Independently injected errors and propagated edits are recorded in separate fields, providing an auditable mapping from each initial error to its subsequent consequences. Because the target positions are recorded during injection, the first hallucination position does not need to be inferred retrospectively from the corrupted response.

\paragraph{Reference correction construction.}
After hallucination injection and propagation are completed, the response before injection is assigned as the reference correction for the resulting hallucinated response. Although the reference pair is assembled at the final construction stage, the reference text itself is produced before any hallucination is introduced and remains unchanged throughout injection. It is therefore never generated or rewritten by the correction evaluator. This design preserves the original evidence grounded response as the correction target and prevents evaluator specific wording preferences from defining the expected output.

\paragraph{Annotation categories and evidence-routing types.}
The benchmark annotation taxonomy and the MedFH routing taxonomy describe
different properties.  The former records how an injected error is
instantiated (\textit{visual}, \textit{factual}, \textit{context}, or
\textit{reasoning}), whereas the latter selects the evidence required to
verify a response claim (\textit{visual}, \textit{knowledge},
\textit{context}, or \textit{reasoning}).  A factual hallucination is
typically expressed in a knowledge-routed claim, but this correspondence is
not imposed as a label: routing is predicted from the claim text alone and
may differ when the truth of a proposition is patient- or image-specific.
Benchmark error labels are never supplied to the router or verifier.

\subsection{Annotation Derivation and Reference Corrections}
\label{Annotation Derivation and Reference Corrections}

Sentence labels, error types, and the first hallucination position are derived directly from the recorded construction process. A sentence is labeled hallucinated if it contains an injected claim or a downstream claim modified because of that injection. The first hallucination position is the source sentence of the earliest injected claim in response order.

The standardized response before hallucination injection is retained as the reference correction. This choice separates reference creation from correction evaluation and preserves all source-supported content. The reference is used only for reference based metrics and is not provided to MedFH or the compared correction methods.

\subsection{LLM-Only Source-Grounded Quality Control}
\label{LLM-Only Source-Grounded Quality Control}

We use a \emph{multi-model source-grounded quality audit} to filter ambiguous or internally inconsistent constructions. This automated stage checks compliance with the construction rules and agreement with the available source evidence. An additional physician assessment of sentence-level labels, cascade annotations, and correction outputs is reported in Appendix~\ref{app:physician-audit}.

\paragraph{Stratified audit set.}
The audit uses 200 cases, with 100 cases sampled from each subset. Sampling is stratified by hallucination type, first hallucination position, and cascade depth. Three validators—GPT 5.1, claude haiku 4.5, and Gemini 3.6 flash—inspect every case independently; GPT 5.5 adjudicates unresolved cases. Method names, intended labels, injection records, and the order of answer alternatives are hidden.

\paragraph{Blind validation.}
Each validator receives the multimodal source case, standardized response, hallucinated response, and reference correction. It answers five questions and cites the image region, patient fact, source statement, or knowledge passage supporting each decision:
\begin{enumerate}
    \item Is the clean response supported by the available source evidence?
    \item Does the hallucinated response contain an unsupported or contradicted claim?
    \item What is the source sentence and semantic type of the first such claim?
    \item Do the proposed downstream edits revise statements that repeat or rely on the first hallucinated claim?
    \item Does the reference correction remove the target hallucination without introducing a new unsupported claim?
\end{enumerate}

\begin{table*}[!t]
\caption{Source-grounded audit outcomes (percent),
together with pre-adjudication Fleiss' $\kappa$ among the three validators.}
\label{tab:model-qc}
\centering
\small
\resizebox{\textwidth}{!}{%
\begin{tabular}{lccccccc}
\toprule
\textbf{Subset} & \textbf{Audited} & \textbf{Clean Supported} & \textbf{\makecell{Hallucination\\ Valid}} & \textbf{\makecell{First-position\\ Agreement}} & \textbf{\makecell{Cascade\\ Agreement}} & \textbf{\makecell{Reference\\ Accepted}} & \textbf{Fleiss' $\bm{\kappa}$} \\
\midrule
RG & 100 & 100.00 & 100.00 & 100.00 & 91.84 & 100.00 & 0.693 \\
Dx & 100 & 100.00 & 100.00 & 100.00 & 92.93 & 100.00 & 0.864 \\
\bottomrule
\end{tabular}
}
\end{table*}

\paragraph{Acceptance and adjudication.}
A field passes when at least two of the three validators agree and their cited evidence is consistent with the source case. Cases with any unresolved field are sent to a fourth model for adjudication. A candidate is retained only if the adjudicator resolves every disputed field; otherwise it is discarded. The audit reports pass rates, percent agreement, Fleiss' \(\kappa\) or Krippendorff's \(\alpha\), and rejection reasons.

\paragraph{Scope of model validation.}
The protocol can check compliance with the construction rules, agreement on the first hallucination position, hallucination type consistency, propagation consistency, and reference fidelity. It cannot establish clinical safety, replace specialist judgment, or measure agreement with clinicians. We therefore report inter-model agreement and rejection statistics rather than clinician agreement.

Table~\ref{tab:model-qc} reports acceptance after adjudication and agreement before adjudication. These automated checks assess consistency with the source evidence rather than agreement with clinicians. The remaining review flags are concentrated in cascade relations, as shown in Table~\ref{tab:audit-rejections}; no case is flagged for an unsupported clean response, an ambiguous first position, an invalid reference correction, or a malformed construction record. All flagged cascade cases were adjudicated before retention, and only cases whose disputes were resolved were included in the released benchmark.

\begin{table}[ht]
\caption{Cases sent to adjudication, grouped by the field that triggered
review. Counts are review flags rather than final benchmark rejections.}
\label{tab:audit-rejections}
\centering
\small
\begin{tabular}{lcc}
\toprule
\textbf{Reason} & \textbf{RG} & \textbf{Dx} \\
\midrule
Unsupported clean response & 0 & 0 \\
Ambiguous first position & 0 & 0 \\
Unsupported cascade relation & 10 & 8 \\
Reference introduces or omits content & 0 & 0 \\
Other or malformed record & 0 & 0 \\
\bottomrule
\end{tabular}
\end{table}

\subsection{Injection Realism and Artifact Analysis}
\label{Injection Realism and Artifact Analysis}

Table~\ref{tab:artifact-analysis} shows that the injected sentences are difficult to distinguish from their clean counterparts using surface form alone. Pairwise detection accuracy is 53.00\% on RG and 49.00\% on Dx, with AUC values of 0.51 and 0.48, respectively, all close to chance. Tokens per sentence, lexical diversity, and punctuation frequency also remain similar before and after injection. Although the injected variants contain somewhat more negation, the evaluated blinded detector performs near chance despite this difference in negation frequency.

Table~\ref{tab:position-controls} separately tests whether first-hallucination localization can be explained by a positional prior. MedFH reaches 67.47\% overall FLA, compared with 12.17\% for always selecting the first sentence and 16.61\% for a uniformly sampled position. It remains substantially stronger in the early, middle, and late bins; even in the most challenging late bin, its 41.67\% FLA exceeds the random-position control by 22.77 points. These results show that MedFH outperforms the always-first and uniformly random position controls.

\begin{table*}[!t]
\caption{Injection realism and surface-artifact analysis.}
\label{tab:artifact-analysis}
\centering
\small
\setlength{\tabcolsep}{3.5pt}
\resizebox{\textwidth}{!}{%
\begin{tabular}{cccccccc}
\toprule
\textbf{Subset} & \textbf{Text version} & \textbf{Tokens/Sent.} & \textbf{Lexical diversity} & \textbf{Negation (\%)} & \textbf{Punctuation/Sent.} & \textbf{\makecell{Pairwise\\ detect. acc.}} & \textbf{AUC} \\
\midrule
RG & Clean & 10.90 & 0.28 & 8.00 & 1.61 & \multirow{2}{*}{53.00} & \multirow{2}{*}{0.51} \\
RG & Injected & 11.56 & 0.27 & 11.00 & 1.56 & & \\
\midrule
Dx & Clean & 23.84 & 0.46 & 26.00 & 3.32 & \multirow{2}{*}{49.00} & \multirow{2}{*}{0.48} \\
Dx & Injected & 23.32 & 0.46 & 36.00 & 3.26 & & \\
\bottomrule
\end{tabular}
}
\end{table*}

\begin{table}[ht]
\caption{First-position controls and position-stratified FLA on MedLHallu-Bench. One RG case without a complete trace is excluded from this analysis.}
\label{tab:position-controls}
\centering
\small
\setlength{\tabcolsep}{4pt}
\begin{tabular}{lcccc}
\toprule
\textbf{Method} & \textbf{Overall} & \textbf{Early} & \textbf{Middle} & \textbf{Late} \\
\midrule
Always first & 12.17 & 26.92 & 0.00 & 0.00 \\
Random position & 16.61 & 16.28 & 16.27 & 18.90 \\
MedFH & 67.47 & 78.02 & 64.03 & 41.67 \\
\bottomrule
\end{tabular}
\end{table}

\subsection{Benchmark Statistics}
\label{Benchmark Statistics}

Table~\ref{tab:benchmark-stats} summarizes the structural properties most relevant to MedFH. MedLHallu-Dx contains denser response-to-response dependencies, with 0.80 response threads per claim compared with 0.50 for MedLHallu-RG. This pattern is consistent with the larger first-localization gain from logic threading observed for diagnostic reasoning in the main ablation study. MedLHallu-RG, in contrast, contains a higher proportion of cases with recorded downstream propagation (82.53\% versus 42.42\%), showing that successor-aware correction remains relevant to report generation even when its dependency graph is comparatively sparse. The two subsets therefore exercise complementary aspects of dependency modeling.

\begin{table}[ht]
\caption{Structural and propagation statistics computed from cases with complete claim and dependency traces.}
\label{tab:benchmark-stats}
\centering
\small
\setlength{\tabcolsep}{1.5pt}
\begin{tabular}{lcccc}
\toprule
\textbf{Subset} &
\textbf{\makecell{Sentences\\per response}} &
\textbf{\makecell{Response threads\\per claim}} &
\textbf{\makecell{Cases with\\propagation (\%)}} &
\textbf{\makecell{Mean cascade\\depth}} \\
\midrule
RG & 8.43  & 0.50 & 82.53 & 1.00 \\
Dx & 4.83  & 0.80 & 42.42 & 1.00 \\
\bottomrule
\end{tabular}
\end{table}

\subsection{Evaluation on Natural and Clean Responses}
\label{app:natural-clean}

\paragraph{Naturally generated responses.}
We selected 50 cases with reference answers from MIMIC-CXR
and 50 from MultiCaRe, and used GPT-4.1-mini to generate
radiology reports and diagnostic reasoning responses from the
images and available query context. GPT-6-Astra annotated
sentence-level hallucinations, first hallucination positions, reference
corrections, and claim dependencies. A physician checked and
revised these annotations.

Hallucinations were identified in 29 of the 50 RG responses
and 27 of the 50 Dx responses, yielding 56 hallucinated and
44 clean responses. Among the hallucinated responses,
40 (71.43\%) contained annotated cascade errors.

Table~\ref{tab:natural-response} reports MedFH's results using
Intern-S1. FLA and FCA are evaluated on the hallucinated
responses, while unnecessary correction is evaluated on the
clean responses. Sentence-level detection and response-level
correction metrics cover the complete set. MedFH achieves
60.71\% FLA and 46.43\% FCA, with a logic-thread accuracy of
86.89\%. Correction reduces $S_c$ from 2.68 to 1.75 while
maintaining essentially unchanged reference agreement.

\begin{table}[ht]
\caption{MedFH on 100 naturally generated responses with
Intern-S1. FLA and FCA are evaluated on the 56 hallucinated
responses, and unnecessary correction on the 44 clean responses.}
\label{tab:natural-response}
\centering
\small
\begin{tabular}{lr}
\toprule
\textbf{Metric} & \textbf{Result} \\
\midrule
FLA (\%) & 60.71 \\
FCA (\%) & 46.43 \\
Hall. F1 & 71.23 \\
Mac.F1 & 83.14 \\
Logic-thread accuracy & 86.89\% \\
Unnecessary correction rate & 9.09\% \\
$S_c$, before $\rightarrow$ after correction &
$2.68 \rightarrow \textbf{1.75}$ \\
AggNLG, before $\rightarrow$ after correction &
$84.85 \rightarrow \textbf{84.86}$ \\
\bottomrule
\end{tabular}
\end{table}
\paragraph{Additional clean responses.}
In a separate evaluation, we tested MedFH, Self-Refine, RAC, and Woodpecker with Intern-S1 on 200 clean responses per task. Table~\ref{tab:clean-response} shows that MedFH achieves the lowest $S_c$ and the highest AggNLG among the evaluated methods on both tasks.

\begin{table}[ht]
\caption{Correction results on 200 clean responses per task
using Intern-S1.}
\label{tab:clean-response}
\centering
\small
\setlength{\tabcolsep}{8pt}
\begin{tabular}{lcccc}
\toprule
\multirow{2}{*}{\textbf{Method}} &
\multicolumn{2}{c}{\textbf{RG}} &
\multicolumn{2}{c}{\textbf{Dx}} \\
\cmidrule(lr){2-3}
\cmidrule(lr){4-5}
& $\bm{S_c}\,\bm{\downarrow}$
& \textbf{AggNLG $\bm{\uparrow}$}
& $\bm{S_c}\,\bm{\downarrow}$
& \textbf{AggNLG $\bm{\uparrow}$} \\
\midrule
Self-Refine & 2.65 & 37.66 & 2.04 & 68.39 \\
RAC & 2.39 & 45.62 & 1.25 & 72.14 \\
Woodpecker & 4.20 & 28.46 & 3.30 & 63.94 \\
MedFH & \textbf{1.11} & \textbf{65.66}
      & \textbf{0.62} & \textbf{97.43} \\
\bottomrule
\end{tabular}
\end{table}

\section{Implementation Details}
\label{Implementation Details}

\subsection{Detailed Implementation of MedFH}
\label{Detailed Implementation of MedFH}

\paragraph{Models and decoding.}
We use GPT-5.4-nano and Intern-S1~\citep{bai2025intern} as the detection and correction backbones in the two main experimental settings. Deterministic model calls use temperature $0.0$. In joint detection and correction, MedFH performs at most three correction rounds and stops earlier when no hallucination is detected. DeepSeek-V4-Pro~\citep{xu2026deepseek} is used only for benchmark construction. The external evidence modules use the medically fine-tuned Qwen3-VL-4B~\citep{bai2025qwen3} for clinical entity grounding, Hulu-Med-7B~\citep{jiang2025hulu} for visual-detail verification, and reciprocal-rank-fusion retrieval over the Textbooks and StatPearls collections distributed with MedRAG~\citep{xiong2024benchmarking}.

\subsubsection{Logic-Threaded Semantic Tree Construction}
\label{Logic-Threaded Semantic Tree Construction (Implementation Details)}

\paragraph{Claim forest construction.}
For each case, MedFH receives the response, an optional clinical query, the attached medical image, and its modality. Response and query text are processed separately. The response extractor produces medically checkable claims. A separate typing step assigns each fixed claim exactly one primary semantic type: \emph{visual}, \emph{context}, \emph{knowledge}, or \emph{reasoning}. Each extracted claim retains its source sentence index and within-sentence order. Query text is processed by a separate extractor that returns untyped trusted facts. This separation prevents patient facts from being prematurely assigned a response-side evidence type.

In a claim forest, sentence nodes are roots and the claims extracted from each sentence are their ordered children. Claims are traversed deterministically by sentence index and then by their original within-sentence order. The query and response claim forests are attached to dedicated source nodes under a virtual root and converted into the \textit{left-child--right-sibling representation}. This conversion preserves source hierarchy and response order but does not itself introduce clinical dependencies.

\paragraph{Logic threading.}
Before verification, every non-knowledge response claim is processed by two independent dependency-linking calls. The query router selects relevant trusted query facts, while the response cascade linker selects only earlier response claims on which the current claim genuinely depends. The two candidate pools are never mixed within a linker call. A response edge is accepted only when removing or changing the earlier claim could require the current claim's content or assertion strength to change. Mere topical similarity, shared disease vocabulary, or membership in the same broad clinical narrative is insufficient.

For visual claims, dependency selection additionally respects the evidence source: modality or sequence, examination and time point, anatomy or view, laterality or location, target entity, and the relevant attribute, relation, or measurement slot. Unknown identifiers, self-links, and future links are removed during parsing.

\subsubsection{Dual-Evidence Hallucination Detection}
\label{Dual-Evidence Hallucination Detection (Implementation Details)}

\paragraph{Type-routed grounding evidence.}
The semantic type determines which external evidence branch is activated. Visual claims use the attached image together with object localization and focused attribute or relation checks. Context claims invoke no external tool and are assessed against relevant patient facts and response predecessors. Knowledge claims retrieve medical passages using the claim text alone. Reasoning claims combine patient-specific predecessors with medical knowledge retrieval.

\paragraph{Predecessor evidence through logic threads.}
MedFH converts the dependency graph into two explicit evidence sets. Direct query dependencies form the case context, and direct response dependencies form the verified prefix. A response predecessor is represented by its claim text, binary verdict, and full verifier rationale. 

\paragraph{Integrated verification.}
The \texttt{Verifier} selects a task- and type-specific verification interface and returns strict JSON containing the claim identifier, a binary \texttt{hallucination}/\texttt{non-hallucination} verdict, error source, error type, repair action, evidence used, and an evidence-grounded reason. Sentence-level predictions are obtained by marking a sentence as hallucinated when at least one of its claims is hallucinated.

\subsubsection{First Hallucination Guided Correction and Reverification}
\label{First Hallucination Guided Correction and Reverification (Implementation Details)}

\paragraph{Correction boundary and cascade proposals.}
When correction is enabled, the source sentence of the first hallucinated claim defines the correction boundary. The response prefix before that sentence is preserved, while the continuation beginning at the boundary is rewritten. Direct logical successors of the first hallucinated claim are supplied as cascade proposals. They indicate content that should be reconsidered, not mandatory editing targets.

\paragraph{Iterative reverification.}
After each correction, MedFH re-segments the corrected continuation, re-extracts its atomic claims, and rebuilds the affected response subtree and logic threads. The trusted query subtree and the response prefix before the correction boundary remain unchanged. Verification then resumes from the correction boundary in the rebuilt subtree. If another hallucination is detected, its source sentence becomes the boundary for the next correction round. This process stops when no hallucination is detected or the maximum of $3$ correction rounds is reached.

\subsection{Training Details of Qwen3-VL-4B}
\label{Training Details of Qwen3-VL-4B}

\paragraph{Medical Visual Grounding Data Construction.}
The clinical entity grounding model is initialized from Qwen3-VL-4B~\citep{bai2025qwen3} and adapted using data filtered from SA-Med2D-20M~\citep{ye2023sa}. We retain SA-Med2D-20M instances whose annotations can be converted into object-level localization supervision and discard records that do not yield a valid image--entity--region tuple. For each retained mask, the target region is converted to its tight bounding box and paired with the corresponding medical entity name in an image-grounding instruction example. The number of training examples is 127,444.

\paragraph{LoRA Fine-tuning of Qwen3-VL-4B.}
The grounding model is trained with LoRA while the base Qwen3-VL-4B parameters remain frozen. The training objective is autoregressive supervision of the structured entity-localization response from the image and entity query. We use LoRA adapters with rank 32 and dropout 0.05. Training uses the AdamW optimizer with a learning rate of 0.00005 and weight decay of 0.0, and a CosineLR scheduler with a warm-up ratio of 0.03. Training runs for 5 epochs with a per-device batch size of 4, gradient accumulation over 16 steps, and an effective batch size of 256 across 4 NVIDIA RTX 4090 GPUs. 

\subsection{Evaluation Configuration}
\label{Evaluation Configuration}
\paragraph{Evaluation units and evaluable cases.}
We fix the benchmark cases, response sentence boundaries, and reference labels before comparing methods.
For case \(i\), \(y_{it} \in \{0,1\}\) denotes the reference hallucination label of sentence \(t\), and
\(\hat{y}_{it}^{(m)}\) denotes the corresponding prediction produced by method \(m\).
Each extracted response claim retains its source sentence identifier.
A sentence is predicted as hallucinated when at least one of its associated fine-grained units is predicted as hallucinated.
If a method successfully processes a case but extracts no valid fine-grained unit from a particular sentence,
that sentence is assigned the non-hallucination label under the shared aggregation rule and remains in the evaluation.

Some methods may fail to produce a valid prediction for an entire case that can be aligned with the benchmark sentence identifiers,
due to inference, parsing, or structured-output failures.
Such cases are excluded only from the metric computation of the corresponding method rather than being removed from the benchmark globally.
We denote by \(\mathcal{E}_m\) the subset of benchmark cases for which method \(m\) produces a complete evaluable output.

\paragraph{Sentence-level detection.}
For each method \(m\), we pool sentence predictions over its evaluable case set \(\mathcal{E}_m\) and compute a single binary confusion matrix for each task. Let $TP_m$, $FP_m$, $FN_m$, and $TN_m$ denote the corresponding counts for the hallucination class. We report:

$$
P_m = TP_m / (TP_m + FP_m),
$$

$$
R_m = TP_m / (TP_m + FN_m),
$$

$$
F1_{h,m} = 2TP_m / (2TP_m + FP_m + FN_m),
$$

$$
Acc_m = (TP_m + TN_m) / (TP_m + FP_m + FN_m + TN_m),
$$

$$
F1_{\text{non-h},m} = 2TN_m / (2TN_m + FP_m + FN_m),
$$

$$
\mathrm{Mac.F1}_m = (F1_{h,m} + F1_{\text{non-h},m}) / 2.
$$

These quantities are computed from pooled counts, rather than by averaging independently calculated per-case precision, recall, or accuracy. Percent-valued metrics are multiplied by 100 only after aggregation. We provide the confusion-matrix counts so that all reported detection metrics can be recomputed.

\paragraph{First-hallucination localization.}
For each method \(m\), let \(\tau_i\) denote the reference first-hallucination sentence and \(\hat{\tau}_i^{(m)}\) the predicted first-hallucination sentence for case \(i\in\mathcal E_m\). The same special value \(\varnothing\) is used when no hallucination is present or predicted. We compute
$$
FLA_m =
\frac{100}{N_{\mathrm{loc},m}}
\sum_{i\in\mathcal E_m}
\mathbf{1}
[\hat{\tau}_i^{(m)}=\tau_i],
$$
where \(N_{\mathrm{loc},m}=|\mathcal E_m|\) is the number of evaluable localization cases for method \(m\). A prediction before or after the reference sentence is incorrect. If the reference contains a hallucination but none is predicted, localization is incorrect. The controlled MedLHallu-Bench cases contain injected hallucinations; the $\emptyset$ convention also defines behavior when evaluating clean responses. Gold first-hallucination positions are used only by the evaluator and are not supplied to the correction methods.

\paragraph{First-hallucination correction.}
For each eligible corrected response, the judge assigns a score
$s_i \in [0,1]$ to the direct revised counterpart of the reference
first-hallucination sentence. The judge identifies all material correction
targets in that sentence, preserves its originally correct meaning, and
applies the complete score anchors and mandatory caps in
Appendix~\ref{Evaluation Prompts}. If the revised counterpart spans adjacent
sentences, that local span is evaluated together. Later repetitions, errors
in another section, and downstream inconsistencies do not change this local
score; they are evaluated by the whole-response metric. We use a fixed
threshold of $0.5$ to convert the score into a binary correction outcome:
a case is counted as successfully corrected if $s_i > 0.5$ and as
unsuccessful otherwise. FCA is computed as
\[
\mathrm{FCA}
=
\frac{100}{N_{\mathrm{corr}}}
\sum_{i=1}^{N_{\mathrm{corr}}}
\mathbb{I}[s_i > 0.5],
\]
with the same threshold applied to all methods.

\paragraph{Whole-response hallucination repair and preservation.}
The judge constructs two disjoint inventories: erroneous or unsupported content in the original response, and originally correct content supported by the available evidence. It then returns $a_i \in [0,5]$ for residual errors or incomplete repair, including newly introduced unsupported content, and $b_{\mathrm{loss},i} \in [0,5]$ for collateral loss or alteration of originally correct content. Half-point ratings are permitted. Dimension A does not penalize deletion of originally correct content, and Dimension B does not penalize changes to erroneous content; the same defect is not counted in both dimensions. Under the repair-oriented rubric, lower scores are better. We compute the reported score as
\begin{equation}
    S_c = \frac{1}{N_{\mathrm{corr}}}
    \sum_{i=1}^{N_{\mathrm{corr}}}
    f(a_i, b_{\mathrm{loss},i}),
\end{equation}
where
\begin{equation}
    f(a,b) =
    5\left[
    1-\left(1-\frac{c(a)}{5}\right)
      \left(1-\frac{c(b)}{5}\right)
    \right],
    \qquad
    c(x)=\min\{5,\max\{0,x\}\}.
\end{equation}
Here, $a_i$ and $b_{\mathrm{loss},i}$ measure residual
hallucination and correct-content loss, respectively, and
$N_{\mathrm{corr}}$ denotes the number of successfully scored
responses in the correction evaluation.
For inputs in $[0,5]$, the combination simplifies to
$f(a,b)=a+b-ab/5$.
The two dimensions are treated symmetrically, with no tunable
weights, and $S_c\in[0,5]$, where lower is better.
The combination rule, scale, and input clipping are fixed across
methods; each per-response composite score is rounded to four
decimal places before averaging.

\paragraph{Reference agreement.}
AggNLG is the arithmetic mean of ROUGE-1, BERTScore, and BLEU after all three components have been expressed on the same 0–100 scale:
$$
AggNLG = (ROUGE\text{-}1 + BERTScore + BLEU) / 3.
$$
AggNLG measures agreement with the reference correction and is not interpreted as a clinical correctness rate.

\paragraph{Judge configuration and invalid outputs.}
We evaluate FCA and $S_c$ with Claude Sonnet 5 at a temperature of 0.0, using one valid judgment per response. The evaluator receives the fields shown in Appendix~\ref{Evaluation Prompts}; no additional image or source evidence is assumed unless it is explicitly included. The same evaluation procedure is applied to MedFH and every baseline.

\paragraph{Evaluation coverage.}
We report output coverage for the original method configurations
in Table~\ref{tab:main_detection_results}
and~\ref{tab:main_correction_results}.
The full benchmark contains 648 RG cases and 561 Dx cases.
Detection coverage is the proportion of cases with a complete,
sentence-aligned prediction, and the failure rate is its complement.
Table~\ref{tab:coverage} lists the detection configurations with
incomplete coverage. All other detection configurations have
100\% coverage.

For correction, output coverage is 100\% for every configuration
except MedFH with GPT-5.4-nano on RG, which produces valid
outputs for 647/648 cases, corresponding to 99.85\% coverage
and 0.15\% failure. Metric-specific evaluability additionally
requires a valid judgment for the corresponding correction metric.

\begin{table}[ht]
\caption{Detection configurations with incomplete output coverage.
Omitted configurations have 100\% coverage.}
\label{tab:coverage}
\centering
\small
\setlength{\tabcolsep}{6pt}
\begin{tabular}{lclccc}
\toprule
\textbf{Backbone} &
\textbf{Task} &
\textbf{Method} &
\textbf{\makecell{Valid / total}} &
\textbf{\makecell{Coverage (\%)}} &
\textbf{\makecell{Failure (\%)}} \\
\midrule
GPT-5.4-nano & RG & SelfCheckGPT
& 639/648 & 98.61 & 1.39 \\
GPT-5.4-nano & RG & UNIHD
& 643/648 & 99.23 & 0.77 \\
GPT-5.4-nano & RG & FactSelfCheck
& 646/648 & 99.69 & 0.31 \\
GPT-5.4-nano & RG & MedFH
& 647/648 & 99.85 & 0.15 \\
GPT-5.4-nano & Dx & VLM-as-Judge
& 557/561 & 99.29 & 0.71 \\
GPT-5.4-nano & Dx & UNIHD
& 505/561 & 90.02 & 9.98 \\
Intern-S1 & Dx & VLM-as-Judge
& 557/561 & 99.29 & 0.71 \\
Intern-S1 & Dx & UNIHD
& 522/561 & 93.05 & 6.95 \\
\bottomrule
\end{tabular}
\end{table}

\paragraph{Common-case and failure-inclusive evaluation.}
We examine the original baseline configurations under two
additional protocols. Common-case evaluation compares methods
on their shared evaluable cases within each task--backbone
setting, with localization and correction sets determined
separately. Failure-inclusive evaluation counts cases without
an evaluable FLA or FCA outcome as unsuccessful and uses the
full benchmark size as the denominator.

Table~\ref{tab:failure-sensitivity} summarizes the localization
and correction results. The strongest baseline is selected
separately for each metric and evaluation setting.
MedFH retains the highest FLA and FCA across the four
task--backbone settings under both protocols.

\begin{table}[ht]
\caption{Localization and correction under common-case and
failure-inclusive evaluation for the original baseline
configurations. The strongest baseline is selected separately
for each setting and metric. All values are percentages.}
\label{tab:failure-sensitivity}
\centering
\small
\setlength{\tabcolsep}{5pt}
\begin{tabular}{llcccc}
\toprule
\multirow{2}{*}{\textbf{Protocol}} &
\multirow{2}{*}{\textbf{Backbone / task}} &
\multicolumn{2}{c}{\textbf{FLA $\bm{\uparrow}$}} &
\multicolumn{2}{c}{\textbf{FCA $\bm{\uparrow}$}} \\
\cmidrule(lr){3-4}
\cmidrule(lr){5-6}
& &
\textbf{\makecell{Best baseline}} &
\textbf{MedFH} &
\textbf{\makecell{Best baseline}} &
\textbf{MedFH} \\
\midrule
\multirow{4}{*}{\makecell[l]{Common\\cases}}
& GPT-5.4-nano / RG
& 49.79 & \textbf{70.27} & 29.25 & \textbf{34.69} \\
& GPT-5.4-nano / Dx
& 54.75 & \textbf{64.45} & 44.29 & \textbf{57.96} \\
& Intern-S1 / RG
& 49.54 & \textbf{65.74} & 12.63 & \textbf{38.06} \\
& Intern-S1 / Dx
& 64.59 & \textbf{68.01} & 37.87 & \textbf{52.33} \\
\midrule
\multirow{4}{*}{\makecell[l]{Failures as\\unsuccessful}}
& GPT-5.4-nano / RG
& 49.69 & \textbf{70.06} & 27.10 & \textbf{34.57} \\
& GPT-5.4-nano / Dx
& 52.22 & \textbf{64.35} & 43.52 & \textbf{57.76} \\
& Intern-S1 / RG
& 49.54 & \textbf{65.74} & 12.53 & \textbf{37.90} \\
& Intern-S1 / Dx
& 63.45 & \textbf{67.91} & 37.97 & \textbf{52.23} \\
\bottomrule
\end{tabular}
\end{table}

\paragraph{MedHEval evaluation.}
We follow the MedHEval~\citep{chang2025medheval} task-specific evaluation definitions on the selected cases. For knowledge-open evaluation, its $S_h$ is computed against the validated reference answer under the MedHEval rubric. Although both scores use a 0–5 lower-is-better scale, the MedHEval and MedLHallu-Bench rubrics are distinct.

\subsection{Human Evaluation of Correction Metrics}
\label{Human Evaluation of Correction Metrics}

\paragraph{Sample and annotator.}
We compared human and automated evaluations of 50 MedLHallu-RG and 50 MedLHallu-Dx responses corrected by MedFH using GPT-5.4-nano. One medically trained annotator provided FCA judgments and $S_c$ ratings, which were compared with the corresponding Claude Sonnet 5 evaluations of the same 100 outputs. Baseline outputs were not included.

\paragraph{Rating procedure.}
For FCA, the annotator assessed whether the annotated first hallucination was corrected in its revised counterpart. For $S_c$, the annotator assessed residual and newly introduced errors across the complete corrected response on a 0–5 scale, following the rubric in~\ref{Evaluation Prompts}. Automated scores and rationales were hidden during human assessment.

\paragraph{Agreement measures.}
We report exact agreement and Cohen’s $\kappa$ for the binary FCA judgments. For $S_c$, we report linear-weighted $\kappa$ and mean absolute error on the original 0–5 scale. Results are reported separately for MedLHallu-RG and MedLHallu-Dx and for the combined evaluation set.

\begin{table}[ht]
\caption{Agreement between human and automated evaluations of 50 MedLHallu-RG and 50 MedLHallu-Dx responses corrected by MedFH using GPT-5.4-nano. FCA agreement is reported as a percentage. $S_c$ is evaluated using linear-weighted $\kappa$ and MAE on the original 0–5 scale. Baseline outputs are not included.}
\label{tab:human_automated_agreement}
\centering
\small
\setlength{\tabcolsep}{4pt}
\begin{tabular}{l|cccc}
\toprule
\textbf{Subset} &
\textbf{FCA agreement (\%)} &
\textbf{FCA Cohen's $\kappa$} &
\textbf{$S_c$ linear-weighted $\kappa$} &
\textbf{$S_c$ MAE} \\
\midrule
RG & 96  & 0.884 & 0.890 & 0.206 \\
Dx & 98  & 0.957 & 0.837 & 0.368 \\
Combined & 97  & 0.928 & 0.863 & 0.287 \\
\bottomrule
\end{tabular}
\end{table}

\paragraph{Results and scope.}
FCA agreement was 96\% on MedLHallu-RG and 98\% on MedLHallu-Dx, with $\kappa$ values of 0.884 and 0.957, respectively. For $S_c$, linear-weighted $\kappa$ was 0.890 on RG and 0.837 on Dx, with MAE values of 0.206 and 0.368. Across the combined set, FCA agreement reached 97\% with $\kappa$ of 0.928, while $S_c$ linear-weighted $\kappa$ was 0.863 and MAE was 0.287. These results show close agreement with the human ratings on the evaluated MedFH outputs. 

\subsection{Physician Assessment of Benchmark Annotations and Corrections}
\label{app:physician-audit}

\paragraph{Physician-rated correction quality.}
Table~\ref{tab:physician-audit} directly assess the correction quality of each method based on physician judgments. On the same 100 sampled cases, MedFH achieves a higher physician-rated FCA than Woodpecker and a lower $S_c$, indicating better performance in first hallucination correction.

\paragraph{Agreement with automated evaluation.}
Table~\ref{tab:physician-audit} quantified the consistency between physician and automated judgments for each method. Higher agreement does not necessarily imply better correction quality, as both evaluators may consistently identify unsuccessful corrections. For example, although Woodpecker achieves 98\% FCA agreement, the physician judges only 22\% of its corrections as successful. Consequently, in at least 76 of the 100 cases, both evaluators agree that Woodpecker fails to correct the first hallucination. Similarly, a higher linearly weighted $\kappa$ and a lower mean absolute error (MAE) for $S_c$ indicate closer agreement between the two evaluators, irrespective of the underlying correction quality. Thus, while automated judgments align more closely with physician judgments for Woodpecker, MedFH achieves better physician-rated correction quality on both metrics.

\begin{table}[ht]
\caption{Physician-rated correction quality and agreement with
automated evaluation on 100 randomly sampled benchmark cases.
FCA and FCA agreement are percentages.}
\label{tab:physician-audit}
\centering
\small
\setlength{\tabcolsep}{3pt}
\begin{tabular}{lccccc}
\toprule
\textbf{Method} &
\textbf{\makecell{Physician\\FCA (\%) $\bm{\uparrow}$}} &
\textbf{\makecell{Physician\\mean $\bm{S_c}\,\bm{\downarrow}$}} &
\textbf{\makecell{FCA agreement $\bm{\uparrow}$}} &
\textbf{\makecell{$\bm{S_c}$ weighted $\bm{\kappa}\,\bm{\uparrow}$}} &
\textbf{\makecell{$\bm{S_c}$ MAE $\bm{\downarrow}$}} \\
\midrule
MedFH & \textbf{39} & \textbf{3.33} & 76\% & 0.764 & 0.415 \\
Woodpecker & 22 & 4.35 & 98\% & 0.791 & 0.369 \\
Pooled agreement & -- & -- & 87\% & 0.786 & 0.392 \\
\bottomrule
\end{tabular}
\end{table}

\section{Baselines}
\label{Baselines}
\subsection{Hallucination Detection Baselines}
\label{Hallucination Detection Baselines}
For all baselines, we follow their original settings
whenever applicable and make only necessary adaptations to fit the multimodal clinical setting and the sentence-level evaluation protocol of MedFH.
All methods are run on the same benchmark cases and response sentences. Evaluation uses the method-specific evaluable outputs defined in Appendix~\ref{Evaluation Configuration}. For baselines that output claim-,
fact-, or graph-structured predictions, we map them
to sentence-level labels using a shared conservative
aggregation rule: a sentence is labeled as hallucinated if any associated fine-grained prediction is hallucinated; otherwise, it is labeled as supported. For score-based baselines, we use the decision threshold provided by the released implementation whenever available. If a method extracts no valid fine-grained unit from a sentence, that sentence is assigned the supported label under the current aggregation protocol. 

\paragraph{VLM-as-Judge.} We implement VLM-as-Judge as a direct sentence-level multimodal evaluator. For each case, the judge is given the clinical query if available, medical images, and one response sentence at a time. It is prompted to return a JSON label from supported and hallucinated, with deterministic decoding at temperature 0.0. The normalized label is directly used as the sentence-level prediction.

\paragraph{SelfCheckGPT.} SelfCheckGPT~\citep{manakul2023selfcheckgpt} detects hallucinations by measuring consistency between the original response and sampled responses. Following its original setting, we generate four sampled responses for each case using the same clinical query if available and medical image, with temperature set to 1.0. Each original response sentence is compared against the sampled responses, and the resulting sentence-level score is converted into the unified granularity.

\paragraph{FaithScore.} 
FaithScore~\citep{jing2024faithscore} detects visual hallucinations by verifying fine-grained atomic facts against the input image. Following the original implementation, we first identify descriptive sub-sentences in each response, decompose them into atomic facts covering entities, relations, colors, counts, and other visual attributes, and verify each fact using the visual entailment module. A response sentence is labeled as hallucinated if any atomic fact extracted from it is unsupported by the image, and the resulting sentence-level predictions are converted into the unified granularity.

\paragraph{FActScore.}
FActScore~\citep{min2023factscore} decomposes generated text into atomic facts and verifies each fact against external evidence. Since MedFH targets radiology report generation and clinical diagnosis rather than open-domain biographies, we keep its decomposition-and-verification pipeline but replace the evidence source with medical reference documents. 
Specifically, we retrieve evidence from the MedRAG~\citep{xiong2024benchmarking} Textbooks~\citep{jin2021disease} corpus using MedCPT~\citep{jin2023medcpt}. 
Fact-level predictions are mapped to sentence-level labels using the shared aggregation rule.

\paragraph{UNIHD.}
UNIHD~\citep{chen2024unified} is a tool-augmented hallucination detection framework that extracts verifiable claims, formulates tool-specific questions, collects evidence, and verifies claim-level hallucinations. We adapt it to our clinical setting by providing the clinical query, image evidence, and response sentence as multimodal context. For fact-oriented evidence collection, we replace the original commercial web search backend with DDGS\footnote{\url{https://github.com/deedy5/ddgs}} for reproducibility, while keeping the remaining pipeline unchanged. The resulting claim-level predictions are aggregated to sentence-level labels.

\paragraph{FactSelfCheck.}
FactSelfCheck~\citep{sawczyn2026factselfcheck} checks whether facts in the original response are consistent with multiple sampled responses. We adopt its frequency-based KG variant, which represents response facts as subject--relation--object triples and performs graph-structured consistency checking against KGs constructed from four sampled responses generated under the same setting as SelfCheckGPT. The graph-fact-level outputs are mapped to sentence-level labels using the shared aggregation rule.

\subsection{Hallucination Correction Baselines}
\label{Hallucination Correction Baselines}

For all baselines, we follow their released implementations whenever applicable and make only the input adaptations required for radiology report generation and diagnostic reasoning. All methods are evaluated on the same cases and hallucinated responses. Self-Refine and Woodpecker receive the medical image, the complete response, and the clinical query when available, whereas RAC operates on textual context and externally retrieved evidence without image input. No method is provided with reference responses, benchmark annotations, first hallucination positions, or other hidden evidence. Within each backbone setting, the text generation components use the same correction model with deterministic decoding at temperature 0.0, and all methods return a complete corrected response for unified evaluation.\citet{wu2026error} study radiology report proofreading through medical knowledge graph distillation and external knowledge retrieval. We do not evaluate their framework here because the knowledge resources required for its implementation, including the associated medical knowledge graph, are not publicly available, making faithful reproduction infeasible.

\paragraph{Self-Refine.}
Self-Refine~\citep{madaan2023self} iteratively improves an initial response by alternating between self-generated feedback and refinement. Following the released implementation, the correction model first reviews the current response using the available clinical query and medical image, and then rewrites it according to the generated feedback. We retain the original feedback and refinement prompt structure and few-shot examples, perform two refinement rounds, and use the response from the final round as the correction output.

\paragraph{RAC.}
RAC~\citep{li2024rac} performs retrieval-augmented correction by decomposing the response into atomic facts, retrieving relevant evidence, verifying each fact, and rewriting the response using the resulting facts. We retain the original breakdown, verification, statement correction, and final correction prompts. For report generation, the retrieval query is constructed from the hallucinated report, whereas the clinical query is used for diagnostic reasoning. Evidence is collected through DDGS web retrieval. RAC remains a text-only method and receives neither the medical image nor any reference or annotation field from the benchmark.

\paragraph{Woodpecker.}
Woodpecker~\citep{yin2024woodpecker} corrects visual hallucinations through five stages: key concept extraction, question formulation, visual knowledge validation, visual claim generation, and hallucination correction. Following the official implementation, we use GroundingDINO to localize extracted entities, BLIP-2 to answer visual questions using the complete image or detected regions, and QA2Claim to convert the question-answer evidence into visual claims. These claims are then supplied to the original refinement module, together with the available clinical context, to generate the complete corrected response.

\section{Intrinsic Evaluation of Intermediate Components}
\label{Intrinsic Evaluation of Intermediate Components}

\subsection{Claim Extraction Quality}
\label{Claim Extraction Quality}

Claim extraction is audited on the same stratified set used for intermediate-component evaluation, while the judges see only the source sentence and its extracted claims. Three model families independently assess faithfulness, proposition coverage, atomicity, and source-sentence alignment. Faithfulness requires every extracted proposition to be licensed by the source sentence, coverage requires the clinically relevant propositions to be retained, atomicity requires each unit to support a single verification decision, and alignment checks that every claim remains attached to its original sentence. Majority-vote labels are used only for this intrinsic evaluation and are never supplied to MedFH.

As summarized in Table~\ref{tab:claim-quality}, source-sentence alignment reaches 100.00\% on both subsets. MedLHallu-RG also achieves 93.91\% faithfulness, 84.94\% coverage, and 94.35\% atomicity. Diagnostic reasoning is more compositionally demanding, but its extracted claims still retain 83.33\% faithfulness and 79.38\% coverage with perfect source alignment. The lower atomicity on MedLHallu-Dx reflects the greater frequency of sentences that jointly express observations, background knowledge, and patient-specific conclusions, and motivates the task-aware decomposition used by MedFH.

\begin{table}[ht]
\caption{Source-grounded claim-extraction quality on the 200 audited cases;
all quality values are percentages.}
\label{tab:claim-quality}
\centering
\small
\setlength{\tabcolsep}{3pt}
\begin{tabular}{lccccc}
\toprule
\textbf{Subset} & \textbf{Sentences} & \textbf{Faithful} & \textbf{Coverage} & \textbf{Atomic} & \textbf{Alignment} \\
\midrule
RG & 870 & 93.91 & 84.94 & 94.35 & 100.00 \\
Dx & 479 & 83.33 & 79.38 & 72.52 & 100.00 \\
\bottomrule
\end{tabular}
\end{table}

\subsection{Semantic Type Routing Quality}
\label{Semantic Type Routing Quality}

The same judges assign each audited response claim to visual, context, knowledge, or reasoning according to the evidence required for verification. Their consensus label is compared with the routing output. A mixed sentence is not forced into a single type before decomposition; instead, each atomic claim receives one primary type.

The confusion matrix in Table~\ref{tab:type-confusion} is strongly concentrated on the diagonal. Visual and context claims are particularly well separated, while the remaining off-diagonal cases mainly involve reasoning claims and claims whose verification also requires either image evidence or medical knowledge. This pattern is consistent with the intrinsically soft boundary between recalling a medical fact and applying that fact to a particular patient, rather than indicating systematic routing to an unrelated evidence source.

The per-type results in Table~\ref{tab:routing-metrics} further show that visual routing achieves 99.31\% precision and the highest F1 score of 88.95\%. Context routing also remains strong, with 89.06\% recall and an F1 score of 80.06\%. Knowledge and reasoning claims are more challenging because applying general medical knowledge to a patient-specific case creates a naturally soft semantic boundary. Nevertheless, reasoning recall reaches 79.63\%, indicating that most inferential claims are routed to the more comprehensive evidence pathway rather than to a narrower directly grounded pathway.

\begin{table}[htbp]
\caption{Four-way semantic-routing confusion matrix; rows are three-model
consensus labels and columns are MedFH predictions.}
\label{tab:type-confusion}
\centering
\small
\setlength{\tabcolsep}{6pt}
\begin{tabular}{lcccc}
\toprule
\textbf{Gold} & \textbf{Visual} & \textbf{Context} & \textbf{Knowledge} & \textbf{Reasoning} \\
\midrule
Visual & 1002 & 49 & 44 & 149 \\
Context & 7 & 285 & 2 & 26 \\
Knowledge & 0 & 8 & 80 & 42 \\
Reasoning & 0 & 50 & 5 & 215 \\
\bottomrule
\end{tabular}
\end{table}

\begin{table}[htbp]
\caption{Per-type semantic-routing precision, recall, and F1 against
three-model consensus labels; values are percentages.}
\label{tab:routing-metrics}
\centering
\small
\setlength{\tabcolsep}{7pt}
\begin{tabular}{lcccc}
\toprule
\textbf{Type} & \textbf{Support} & \textbf{Precision} & \textbf{Recall} & \textbf{F1} \\
\midrule
Visual & 1244 & 99.31 & 80.55 & 88.95 \\
Context & 320 & 72.70 & 89.06 & 80.06 \\
Knowledge & 130 & 61.07 & 61.54 & 61.30 \\
Reasoning & 270 & 49.77 & 79.63 & 61.25 \\
\bottomrule
\end{tabular}
\end{table}

\subsection{Logic Thread Quality}
\label{Logic Thread Quality}

Logic-thread quality is evaluated in two complementary ways. First, three source-grounded judges independently label whether each predicted predecessor is necessary for assessing the current claim and identify missed predecessors from the allowed candidate set. Second, benchmark propagation records provide objective provenance for edges from the first injected error to modified downstream claims. The latter supports cascade-successor recall and path coverage without requiring clinical adjudication.

Table~\ref{tab:thread-quality} shows that response-to-response dependencies are recovered with balanced precision and recall (83.72\% and 82.39\%), yielding an F1 score of 83.05\%. Query-to-response links achieve 97.36\% recall, indicating that the thread constructor rarely omits patient facts that may be needed for verification. Their lower precision reflects the deliberately recall-oriented query-side policy, which retains potentially relevant case evidence before the verifier determines whether it is decisive. Consequently, the combined graph preserves 91.33\% of required predecessors while maintaining an overall F1 score of 71.19\%.

The objective propagation analysis in Table~\ref{tab:provenance-coverage} confirms that the predicted threads capture benchmark-defined cascades across both tasks. Successor recall exceeds 90\% for both MedLHallu-RG and MedLHallu-Dx, and path coverage reaches 90.31\% and 95.74\%, respectively. These results show that logic threads recover most recorded downstream edits in the controlled benchmark.

\begin{table}[ht]
\caption{Precision, recall, and F1 of predicted query-to-response and
response-to-response logic-thread edges; values are percentages.}
\label{tab:thread-quality}
\centering
\small
\setlength{\tabcolsep}{7pt}
\begin{tabular}{lccc}
\toprule
\textbf{Edge set} & \textbf{Precision} & \textbf{Recall} & \textbf{F1}  \\
\midrule
Q→R & 49.73 & 97.36 & 65.83  \\
R→R & 83.72 & 82.39 & 83.05  \\
All predicted edges & 58.33 & 91.33 & 71.19  \\
\bottomrule
\end{tabular}
\end{table}

\begin{table}[ht]
\caption{Coverage of benchmark-recorded downstream propagation by predicted
logic threads; successor precision, successor recall, and path coverage are
reported as percentages.}
\label{tab:provenance-coverage}
\centering
\small
\setlength{\tabcolsep}{4pt}
\begin{tabular}{lcccc}
\toprule
\textbf{Subset} & \textbf{Cases} & \textbf{\makecell{Successor\\ Precision}} & \textbf{\makecell{Successor\\ Recall}} & \textbf{\makecell{Path\\ Coverage}} \\
\midrule
MedLHallu-RG & 534 & 93.54 & 90.20 & 90.31 \\
MedLHallu-Dx & 238 & 84.34 & 91.86 & 95.74 \\
\bottomrule
\end{tabular}
\end{table}

\section{External Benchmark Adaptation and Fairness}
\label{External Benchmark Adaptation and Fairness}

\subsection{Adapting MedHEval to MedFH}
\label{Adapting MedHEval to MedFH}

MedHEval~\citep{chang2025medheval} evaluates naturally generated medical responses under visual-misinterpretation, knowledge-deficiency, and context-misalignment settings. Its closed-ended subsets contain binary and multiple-choice VQA, whereas its open-ended subsets contain chest-X-ray reports and explanatory knowledge answers. Unlike MedLHallu-Bench, MedHEval does not annotate the sentence-level position of the first hallucination or the downstream claims affected by it. We therefore use it to evaluate complete correction systems on natural model outputs rather than to evaluate first-hallucination localization against an external gold boundary. The adapter changes only the task interface: it reuses the main MedFH pipeline for claim traversal, semantic typing, evidence routing, dependency linking, first-error detection, continuation revision, and post-repair verification.

\paragraph{Task-aware claim extraction.}
The principal adaptation is the semantic interface between each MedHEval question--answer pair and the claim representation used by MedFH. The extractor receives the complete question, the answer, and all answer choices when choices are available. It does not receive the dataset name, the benchmark hallucination category, or a presumed claim type. This prevents the benchmark taxonomy from being treated as a verification label: for example, a question in the knowledge subset may still contain a directly observable visual claim or a patient-specific inference.

For closed-ended VQA, the selected answer is expanded into a self-contained claim that preserves the question polarity, declared modality and anatomy, and the complete answer space. Binary answers are represented together with the proposition to which ``Yes'' or ``No'' refers. Multiple-choice answers retain both the selected option and the competing choices, so verification compares candidates within the original answer space and revision can return only a legal option or binary label. Query claims separately encode patient history, findings from other examinations, and other facts stated in the question.

For open-ended knowledge VQA, the extractor separates three semantic roles that frequently occur in the same answer: general definitions or typical manifestations are represented as knowledge claims; statements about the current image are represented as visual claims; and conclusions applying general knowledge to the current patient are represented as reasoning claims. Dependency links connect an image premise or trusted query fact to the corresponding patient-specific conclusion. Consequently, a correct medical definition can be retained even when its application to the displayed image is unsupported.

For open-ended visual VQA, which is formulated as chest-X-ray report
generation, claims are extracted in report order and retain their source
sentence indices. Independently verifiable findings, negated findings, and
device statements are separated when they have different truth conditions,
while laterality, anatomical location, measurement, severity, and other
attributes remain attached to the finding they modify. Diagnostic
interpretations are represented as reasoning claims. This decomposition
allows a localized finding to be corrected without rewriting unrelated
observations; when it supports an impression-level conclusion, the dependency
graph also makes that conclusion eligible for synchronized revision.

\paragraph{Evidence provenance and structured revision.}
The adapted verifier receives the original question and answer, the current claim, and only the evidence relevant to that claim. Evidence is explicitly separated into question context, the source image, localization candidates, targeted visual observations, retrieved medical knowledge, and dependency-linked predecessors. A detector proposal is therefore treated as a region to inspect rather than as proof that a disease exists; similarly, general medical knowledge cannot by itself establish a patient-specific finding. Initial and post-repair dependency graphs are both produced by the same linking module used in the main experiments and are saved with each case. Revision preserves the original task structure: closed-ended outputs remain within their answer space, knowledge answers retain supported definitions and modify only unsupported applications and their dependents, and visual reports preserve independent findings and their ordering.

\paragraph{Evaluation protocol and model control.}
To limit inference costs, we evaluate the first 200 examples of each MedHEval subset in its original order. All methods use the same examples and initial responses. This deterministic rule avoids manual example selection and variation across sampling seeds. It does not ensure that the selected examples represent the full subset. The selection rule was fixed before comparing the methods. The original responses are generated by GPT-4.1-nano, and all correction methods use GPT-4.1-nano to generate their revised responses. MedFH uses GPT-5.4-nano only for hallucination detection and first hallucination localization; it does not replace the shared correction generator. No method receives a gold first hallucination boundary, a reference correction, or the benchmark hallucination category.

\paragraph{Metrics.}
Accuracy is used for every closed-ended subset. For both open-ended subsets, we report the common reference-based generation metrics BERTScore, BLEU, METEOR, and ROUGE-1/2/L. Following MedHEval, visual open-ended responses are additionally evaluated with report-specific metrics: CHAIR measures unsupported key findings and is lower-is-better; key-finding recall measures retained reference findings; and CheXbert, RadGraph, and RaTEScore evaluate clinical labels, entity--relation structure, and radiology-text semantics, respectively. These metrics must be interpreted jointly because reducing a report to a few safe statements can lower hallucination without preserving clinically important content. For knowledge open-ended responses, we additionally report the MedHEval hallucination score \(S_h\in[0,5]\), where a lower value indicates less unsupported or incorrect content. \(S_h\) is judged against the validated reference answer and directly targets hallucination severity, whereas the generation metrics measure lexical or semantic agreement.

\subsection{Open-Ended Transfer Results}
\label{Open-Ended Transfer Results}

\subsubsection{Response Length and Task Comparability}
\label{Response Length and Task Comparability}

Table~\ref{tab:medheval-open-length} shows that the two open-ended subsets provide complementary transfer settings. Visual-open responses are clearly long-form, averaging 5.85 sentences and 85.64 tokens, and closely resemble report-generation outputs. Knowledge-open responses are shorter, averaging 1.24 sentences and 31.43 tokens, but a single answer may still combine several medically checkable propositions, such as a general definition and its application to the current case. MedHEval therefore complements MedLHallu-Bench with naturally generated report-style responses and shorter but semantically compositional explanations. 

\begin{table}[ht]
\caption{Length statistics of the MedHEval open-ended responses. Values summarize the initial, naturally generated outputs used by all correction systems.}
\label{tab:medheval-open-length}
\centering
\small
\setlength{\tabcolsep}{4pt}
\begin{tabular}{lcccc}
\toprule
\textbf{Subset} &
\textbf{\makecell{Generated\\sentences}} &
\textbf{\makecell{Generated\\tokens}} &
\textbf{\makecell{Reference\\sentences}} &
\textbf{\makecell{Reference\\tokens}} \\
\midrule
Visual & 5.85 & 85.64 & 2.81 & 69.65 \\
Knowledge & 1.24 & 31.43 & 2.11 & 56.86 \\
\bottomrule
\end{tabular}
\end{table}

\subsubsection{Complete Open-Ended Results}
\label{Complete Open-Ended Results}

\paragraph{Visual-open report generation.}
Table~\ref{tab:medheval-visual-open} shows that MedFH improves all eleven reported metrics over the original responses and achieves the best result on nine of them. It reduces CHAIR from 15.44 to 9.84 while increasing key-finding recall from 2.50 to 37.08. At the same time, CheXbert, RadGraph, and RaTEScore increase from 13.05, 7.49, and 45.91 to 24.25, 10.63, and 48.16, respectively. These joint gains show improved CHAIR together with higher key-finding recall.

MedFH also improves BERTScore, BLEU, and all three ROUGE variants relative to the original responses. Self-Refine retains a narrow advantage on METEOR and ROUGE-2, but its CHAIR and key-finding recall remain substantially weaker. Overall, the results are consistent with the intended selective revision of unsupported findings, although they do not directly establish which content was preserved or removed.

\begin{table*}[t]
\caption{Complete MedHEval visual-open results. General generation metrics and report-specific clinical metrics are reported together; higher is better except for CHAIR.}
\label{tab:medheval-visual-open}
\centering
\small
\setlength{\tabcolsep}{3pt}
\resizebox{\textwidth}{!}{%
\begin{tabular}{lccccc|cccccc}
\toprule
\textbf{Methods} & \textbf{CheXbert} & \textbf{RadGraph} & \textbf{RaTEScore} & \textbf{CHAIR $\bm{\downarrow}$} & \textbf{Recall} & \textbf{BERTScore} & \textbf{BLEU} & \textbf{METEOR} & \textbf{ROUGE-1} & \textbf{ROUGE-2} & \textbf{ROUGE-L} \\
\midrule
Original & 13.05 & 7.49 & 45.91 & 15.44 & 2.50 & 85.85 & 2.76 & 22.96 & 26.20 & 4.54 & 17.27 \\
\midrule
Self-Refine & 16.52 & 8.05 & 45.56 & 14.97 & 6.46 & 85.73 & 2.61 & 25.60 & 26.76 & 5.20 & 17.05 \\
RAC & 13.17 & 7.50 & 45.91 & 15.47 & 2.50 & 85.85 & 2.75 & 22.94 & 26.20 & 4.52 & 17.28 \\
Woodpecker & 14.52 & 6.96 & 45.33 & 15.43 & 3.54 & 84.71 & 2.63 & 23.12 & 24.33 & 4.55 & 15.82 \\
\textbf{MedFH} & 24.25 & 10.63 & 48.16 & 9.84 & 37.08 & 85.97 & 2.96 & 23.34 & 28.45 & 5.16 & 18.84 \\
\bottomrule
\end{tabular}
}
\end{table*}

\paragraph{Knowledge-open explanation.}
Table~\ref{tab:medheval-knowledge-open} shows that MedFH achieves the lowest residual hallucination score, reducing $S_h$ from 0.76 for the original responses to 0.68. RAC leaves $S_h$ unchanged, while Self-Refine and Woodpecker increase it to 2.00 and 1.69, respectively. MedFH is therefore the only evaluated correction method that improves the task-specific hallucination metric on this subset.

This improvement is accompanied by a modest reference-agreement trade-off. BERTScore remains close to the original response (89.81 versus 89.99), while AggNLG decreases by 0.71 points and the remaining overlap metrics decrease by 0.65--1.23 points. This pattern is consistent with the main-paper observation that correcting unsupported patient-specific implications can alter the wording of an otherwise valid explanation. Taken together, the lowest $S_h$ and the largely preserved BERTScore support improved factual reliability without a broad loss of semantic content.

\begin{table*}[t]
\caption{Complete MedHEval knowledge-open results. Reference-based generation metrics are higher-is-better, whereas the hallucination score \(S_h\) ranges from 0 to 5 and is lower-is-better.}
\label{tab:medheval-knowledge-open}
\centering
\small
\setlength{\tabcolsep}{7pt}
\resizebox{\textwidth}{!}{%
\begin{tabular}{lccccccc|c}
\toprule
\textbf{Methods} &\textbf{BERTScore} & \textbf{BLEU} & \textbf{METEOR} & \textbf{ROUGE-1} & \textbf{ROUGE-2} & \textbf{ROUGE-L} & \textbf{AggNLG} & $\bm{S_h \downarrow}$ \\
\midrule
Original & 89.99 & 8.96 & 25.96 & 39.22 & 19.44 & 31.31 & 46.05 & 0.76 \\
\midrule
Self-Refine & 89.16 & 10.05 & 34.17 & 41.31 & 17.53 & 29.00 & 46.84 & 2.00 \\
RAC & 89.97 & 9.03 & 26.00 & 39.24 & 19.33 & 31.19 & 46.08 & 0.76 \\
Woodpecker & 89.26 & 10.82 & 29.17 & 40.68 & 20.84 & 32.32 & 46.92 & 1.69 \\
\textbf{MedFH} & 89.81 & 8.21 & 24.86 & 37.99 & 18.48 & 30.66 & 45.34 & 0.68 \\
\bottomrule
\end{tabular}
}
\end{table*}

\section{Additional Ablation Study}
\label{Additional Ablation Study}

\subsection{Effect of Maximum Correction Rounds}
\label{Effect of Maximum Correction Rounds}

Table~\ref{tab:supp-ablation} evaluates the stopping budget used by iterative correction. Increasing the maximum number of rounds from one to three raises FCA from 28.28 to 34.62 on MedLHallu-RG and from 48.58 to 57.86 on MedLHallu-Dx. The overall correction score also decreases, from 3.73 to 3.38 on RG and from 2.52 to 2.32 on Dx. The improvement is especially pronounced between the first and second rounds, showing that a second revision improves the aggregate correction metrics in this setting.

The gains largely saturate by the third round. A fourth round slightly reduces FCA on RG and improves it by only 0.35 points on Dx, while $S_c$ changes by at most 0.01 and AggNLG does not improve. Although AggNLG decreases as additional rounds permit more extensive revision, the three-round setting retains strong reference agreement while obtaining most of the available gains in target correction and overall correction quality. These results empirically support the three-round maximum used throughout the main experiments as a balanced operating point rather than simply maximizing the number of revisions.

\begin{table}[ht]
\caption{Effect of the maximum number of correction rounds on target correction, overall correction quality, and reference agreement.}
\label{tab:supp-ablation}
\centering
\small
\setlength{\tabcolsep}{7pt}
\begin{tabular}{ccccc}
\toprule
\textbf{Task} & \textbf{Rounds} & \textbf{FCA $\bm{\uparrow}$} & \textbf{$\bm{S_c}\bm{\downarrow}$} & \textbf{AggNLG $\bm{\uparrow}$} \\
\midrule
\multirow{4}{*}{\textbf{RG}}
& 1 & 28.28 & 3.73 & 84.92 \\
& 2 & 31.68 & 3.40 & 83.22 \\
& 3 & 34.62 & 3.38 & 82.08 \\
& 4 & 34.31 & 3.37 & 81.67 \\
\midrule
\multirow{4}{*}{\textbf{Dx}}
& 1 & 48.58 & 2.52 & 84.88 \\
& 2 & 57.52 & 2.37 & 83.13 \\
& 3 & 57.86 & 2.32 & 82.91 \\
& 4 & 58.21 & 2.32 & 82.87 \\
\bottomrule
\end{tabular}
\end{table}

\subsection{Incremental Contributions of Grounding and Predecessor Evidence}
\label{app:staged-detection}

We conduct a staged detection ablation under the GPT-5.4-nano
setting of Table~\ref{tab:ablation}. Starting from Direct Judge,
we introduce grounding evidence, selected query predecessors,
and verified response predecessors in sequence.
Each stage retains the inputs introduced in preceding stages.
This complements the original comparison between selected
predecessors and the full predecessor context.

Table~\ref{tab:staged-detection} shows that grounding increases
FLA by 31.01 points on RG and 5.52 on Dx. With grounding
retained, selected query predecessors add 4.99 FLA points on Dx,
followed by a further 2.50 points from verified response
predecessors. RG has no query context, so adding query
predecessors leaves its results unchanged, while verified
response predecessors add 1.35 FLA points.
Together, the predecessor sources improve hallucination F1
by 1.34 points on RG and 7.08 on Dx.
These conditional gains support a larger contribution from
predecessor evidence in diagnostic reasoning.

\begin{table}[ht]
\caption{Incremental contributions of grounding and predecessor
evidence on MedLHallu-Bench with GPT-5.4-nano. Each row retains
the inputs introduced in preceding rows.}
\label{tab:staged-detection}
\centering
\small
\setlength{\tabcolsep}{3pt}
\begin{tabular}{lcccccc}
\toprule
\multirow{2}{*}{\textbf{Verification inputs}} &
\multicolumn{3}{c}{\textbf{RG}} &
\multicolumn{3}{c}{\textbf{Dx}} \\
\cmidrule(lr){2-4}
\cmidrule(lr){5-7}
& \textbf{FLA $\bm{\uparrow}$}
& \textbf{Hall. F1}
& \textbf{Mac.F1}
& \textbf{FLA $\bm{\uparrow}$}
& \textbf{Hall. F1}
& \textbf{Mac.F1} \\
\midrule
Direct Judge
& 37.81 & 51.65 & 65.89 & 51.34 & 60.54 & 67.68 \\
+ Grounding evidence
& 68.82 & 78.36 & 82.38 & 56.86 & 61.36 & 68.95 \\
+ Selected query predecessors
& 68.82 & 78.36 & 82.38 & 61.85 & 65.49 & 71.84 \\
+ Verified response predecessors (\textbf{MedFH})
& \textbf{70.17} & \textbf{79.70} & \textbf{83.90}
& \textbf{64.35} & \textbf{68.44} & \textbf{76.05} \\
\bottomrule
\end{tabular}
\end{table}

\subsection{First-Hallucination Correction and Cascade Guidance}
\label{app:staged-correction}

Table~\ref{tab:staged-correction} compares correction at once,
first-hallucination-guided correction without cascade proposals,
and the full method under the GPT-5.4-nano setting.
First-hallucination-guided correction increases FCA from
29.01 to 30.25 on RG and from 49.20 to 55.44 on Dx.
AggNLG also increases from 76.77 to 81.79 on RG and from
79.22 to 82.58 on Dx.

To isolate cascade guidance, the latter two rows retain the
same detected first hallucination, rationale, and correction
boundary. Adding direct logical successors as cascade proposals
increases FCA by 4.37 points on RG and 2.42 on Dx, reduces
$S_c$ by 0.22 and 0.17, and increases AggNLG by 0.29 and 0.33,
respectively. These results support the additional benefit of
downstream guidance after the first-error correction boundary
has been established.

\begin{table}[ht]
\caption{First hallucination correction and cascade-guidance
ablations with GPT-5.4-nano. The latter two rows retain the same
detected first error, rationale, and correction boundary.}
\label{tab:staged-correction}
\centering
\small
\setlength{\tabcolsep}{5pt}
\begin{tabular}{lcccccc}
\toprule
\multirow{2}{*}{\textbf{Correction strategy}} &
\multicolumn{3}{c}{\textbf{RG}} &
\multicolumn{3}{c}{\textbf{Dx}} \\
\cmidrule(lr){2-4}
\cmidrule(lr){5-7}
& \textbf{FCA $\bm{\uparrow}$}
& $\bm{S_c}\,\bm{\downarrow}$
& \textbf{AggNLG $\bm{\uparrow}$}
& \textbf{FCA $\bm{\uparrow}$}
& $\bm{S_c}\,\bm{\downarrow}$
& \textbf{AggNLG $\bm{\uparrow}$} \\
\midrule
Corr.\ at once
& 29.01 & 3.61 & 76.77 & 49.20 & 3.26 & 79.22 \\
First-hallucination correction
& 30.25 & 3.60 & 81.79 & 55.44 & 2.49 & 82.58 \\
+ Cascade proposals (\textbf{MedFH})
& \textbf{34.62} & \textbf{3.38} & \textbf{82.08}
& \textbf{57.86} & \textbf{2.32} & \textbf{82.91} \\
\bottomrule
\end{tabular}
\end{table}

\section{Efficiency and Cost}
\label{Efficiency and Cost}

We report model calls, token usage, and trace-based cost estimates from the same 1,208 cases used for the saved execution analysis. Wall-clock latency and local GPU time were not recorded consistently and are therefore not reported. The resulting measurements characterize the computational profile of the evaluated implementation, while stage-specific values are interpreted only for calls that can be attributed unambiguously from the saved traces.

\subsection{Overall Trace Usage}
\label{Overall Trace Usage}

As shown in Table~\ref{tab:efficiency}, the recorded three-round MedFH strategy averages 69.31 model calls, 84,136.10 input tokens, and 6,817.28 output tokens per response. The trace is strongly input-dominated: the system consumes substantially more evidence and predecessor context than it generates as intermediate output. This pattern is consistent with the design of MedFH, in which most computation is devoted to constructing evidence, selecting clinically relevant premises, and verifying claims rather than producing long free-form intermediate responses.

\begin{table}[ht]
\caption{Average recorded model-call and token usage per response for the three-round MedFH strategy over MedLHallu-Bench.}
\label{tab:efficiency}
\centering
\small
\setlength{\tabcolsep}{6pt}
\begin{tabular}{lccc}
\toprule
\textbf{Method} & \textbf{LLM Calls} & \textbf{Input Tokens} & \textbf{Output Tokens} \\
\midrule
MedFH & 69.31 & 84136.10 & 6817.28 \\
\bottomrule
\end{tabular}
\end{table}

\subsection{Stage-Wise Cost Attribution}
\label{Stage-Wise Cost Attribution}

Table~\ref{tab:stage-cost} decomposes the portion of the trace that can be assigned directly to individual modules. Verification accounts for the largest token volume at 28,027.00 tokens per response, reflecting the integration of the current claim, selected predecessors, image evidence, and retrieved knowledge. Typing and logic threading and grounding and retrieval account for the largest numbers of intermediate calls, which is expected because they operate repeatedly at the claim level. In contrast, claim extraction requires only 1.50 calls on average, and the correction generator itself averages 1.92 calls. Thus, the principal overhead arises from evidence construction and verification, the two components that distinguish MedFH from direct whole-response rewriting.

The stage rows should not be summed to reproduce the overall total in Table~\ref{tab:efficiency}. Post-correction reconstruction, repeated reverification, and orchestration calls are included in the overall trace but are not separately attributed in the current stage logs. We retain this distinction to avoid presenting an incomplete stage decomposition as a complete end-to-end accounting.

\begin{table}[ht]
\caption{Average per-response calls and tokens that can be attributed directly to individual MedFH modules. Reverification and orchestration calls are included only in the overall trace total.}
\label{tab:stage-cost}
\centering
\small
\setlength{\tabcolsep}{7pt}
\begin{tabular}{lcc}
\toprule
\textbf{Stage} & \textbf{Calls} & \textbf{Tokens} \\
\midrule
Claim extraction & 1.50 & 2609.26 \\
Typing and threading & 13.93 & 16368.08 \\
Grounding and retrieval & 15.16 & 6166.52 \\
Verification & 9.94 & 28027.00 \\
Correction & 1.92 & 4762.43 \\
\bottomrule
\end{tabular}
\end{table}

\subsection{Stopping Strategy Trade-offs}
\label{Stopping Strategy Trade-offs}

Table~\ref{tab:stopping-cost} shows that first-hallucination early stopping provides a meaningful efficiency control. Relative to standalone full detection, it reduces the average number of verified claims from 9.94 to 3.45, model calls from 40.52 to 23.11, and the trace-based cost estimate from 0.0155 to 0.0090. The reductions of approximately 65\% in verified claims and 43\% in model calls follow directly from stopping once a predicted first hallucination boundary has been identified.

Joint correction necessarily adds computation, but the additional cost is tied to the quality gains measured in Appendix~\ref{Additional Ablation Study}. Moving from detect-all-then-correct to three-round MedFH increases model calls from 56.59 to 69.31 and the cost estimate from 0.0223 to 0.0279, while enabling iterative reconstruction and reverification. Together with the saturation after three rounds, these results show that MedFH exposes two practical operating points: early stopping for first hallucination localization under a restricted budget, and three-round correction when improving overall correction quality is the priority.

\begin{table}[ht]
\caption{Average computational cost under alternative detection and correction strategies. Cost values use the same trace-based estimation procedure for all strategies, and the estimated API costs are reported in US dollars (USD) per response.}
\label{tab:stopping-cost}
\centering
\small
\setlength{\tabcolsep}{4pt}
\begin{tabular}{lccc}
\toprule
\textbf{Strategy} & \textbf{\makecell{Claims\\Verified}} & \textbf{\makecell{Model\\Calls}} & \textbf{Est. API Cost} \\
\midrule
Standalone full detection & 9.94 & 40.52 & 0.0155 \\
First hallucination early stop & 3.45 & 23.11 & 0.0090 \\
Detect all then correct & 12.54 & 56.59 & 0.0223 \\
Three-round MedFH & 14.56 & 69.31 & 0.0279 \\
\bottomrule
\end{tabular}
\end{table}

\section{Limitations}
\label{Limitations}

\paragraph{Hallucination taxonomy.}
MedLHallu-Bench covers four broad and clinically important hallucination types including \textit{visual}, \textit{factual}, \textit{context}, and \textit{reasoning}. But the taxonomy is not exhaustive. Hallucinations involving temporal ordering, numerical trends, uncertainty calibration, omitted findings, or interactions among multiple hallucination types may require more specialized annotations. Extending the benchmark with finer-grained and multi-label categories would allow future work to study these phenomena without changing the current four-way evaluation protocol.

MedLHallu-Bench includes controlled downstream edits and may favor methods that model claim dependencies. The natural-response evaluation in Appendix~\ref{app:natural-clean} provides complementary evidence on localization, correction, and dependency prediction, but covers only 100 responses from one generator. The physician assessment in Appendix~\ref{app:physician-audit} supports annotation accuracy and correction evaluation on the audited cases, while its single-physician design and limited sample constrain broader clinical generalization. MedHEval evaluates correction on natural responses without reference first hallucination positions or dependency labels.

\paragraph{Task and modality scope.}
The evaluation is centered on radiology. The report-generation subset focuses on chest X-rays, while the diagnostic-reasoning subset broadens coverage to X-ray, CT, MRI, and ultrasound. This setting provides complementary generation and reasoning tasks, but it does not establish performance in pathology, ophthalmology, dermatology, longitudinal electronic health records, or non-English clinical communication. Evaluation across additional specialties and healthcare systems is necessary before drawing conclusions about general clinical deployment.

\paragraph{External tools and model dependence.}
MedFH depends on the quality of logic threads and external evidence. Incorrect links, visual observations, or retrieved passages can affect verification and correction. The component evaluations in Appendix~\ref{Intrinsic Evaluation of Intermediate Components} measure agreement under the evaluated configuration, rather than robustness to corrupted evidence. Nevertheless, MedFH is not tied to any particular external tool or retrieval source. Its modular evidence routing allows individual grounding and retrieval components to be replaced or extended without changing the overall detection and correction framework. Future work can therefore equip different tasks and modalities with stronger and more specialized tools, such as anatomy aware grounding models for radiology, modality specific visual models, and continuously updated medical knowledge sources. Similarly, stronger claim extraction, detection, and correction models may further improve performance while preserving the overall framework.

\section{Prompt Templates}
\label{Prompt Templates}

This section presents the prompt templates used in the three stages of MedFH. The templates preserve the same task-specific inputs, structured outputs, and evidence boundaries used in the main experiments.

\subsection{Logic-Threaded Semantic Tree Construction}
\label{Logic-Threaded Semantic Tree Construction (Prompt Templates)}

\begin{figure*}[t]
\begin{center}
\centerline{\includegraphics[width=\textwidth]{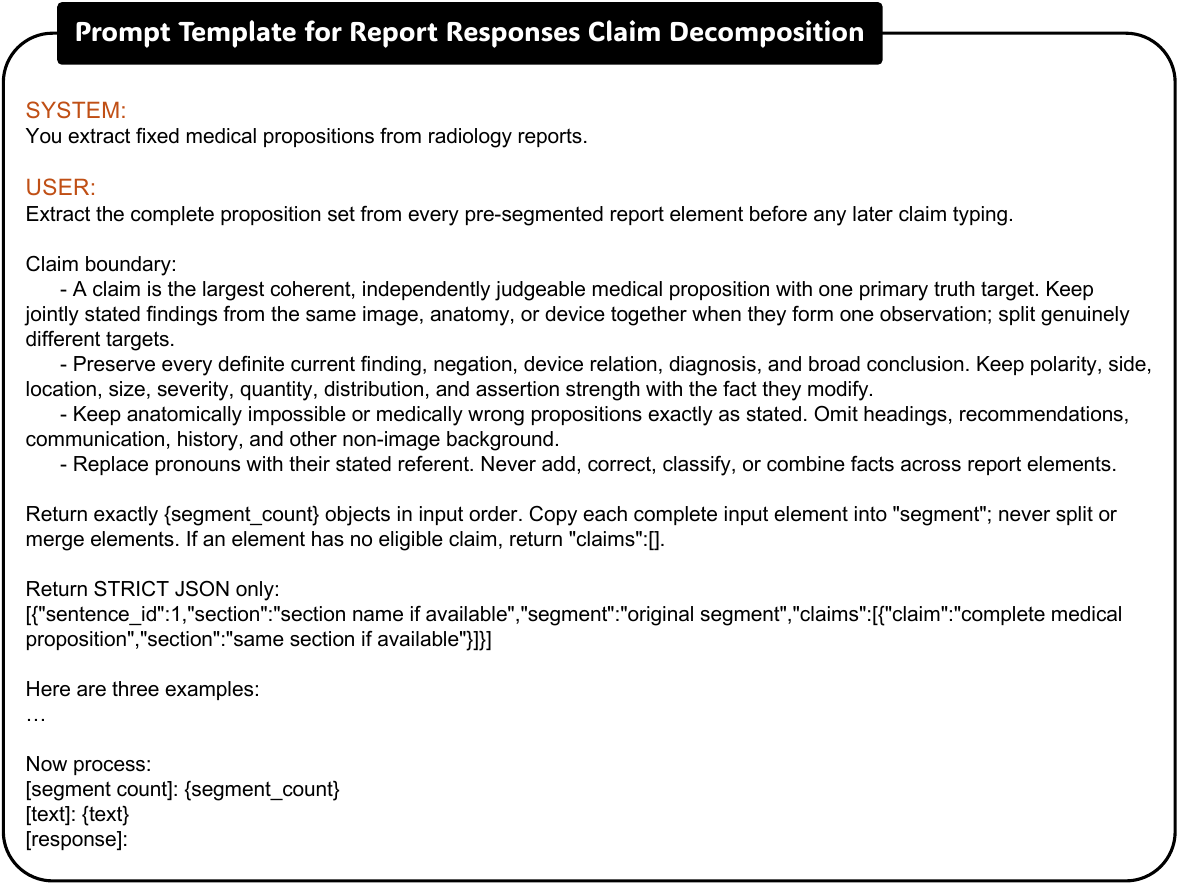}}
\caption{Prompt template for extracting atomic claims from radiology report responses.}
\label{fig:supp-report-claim-extraction}
\end{center}
\end{figure*}

\begin{figure*}[t]
\begin{center}
\centerline{\includegraphics[width=0.85\textwidth]{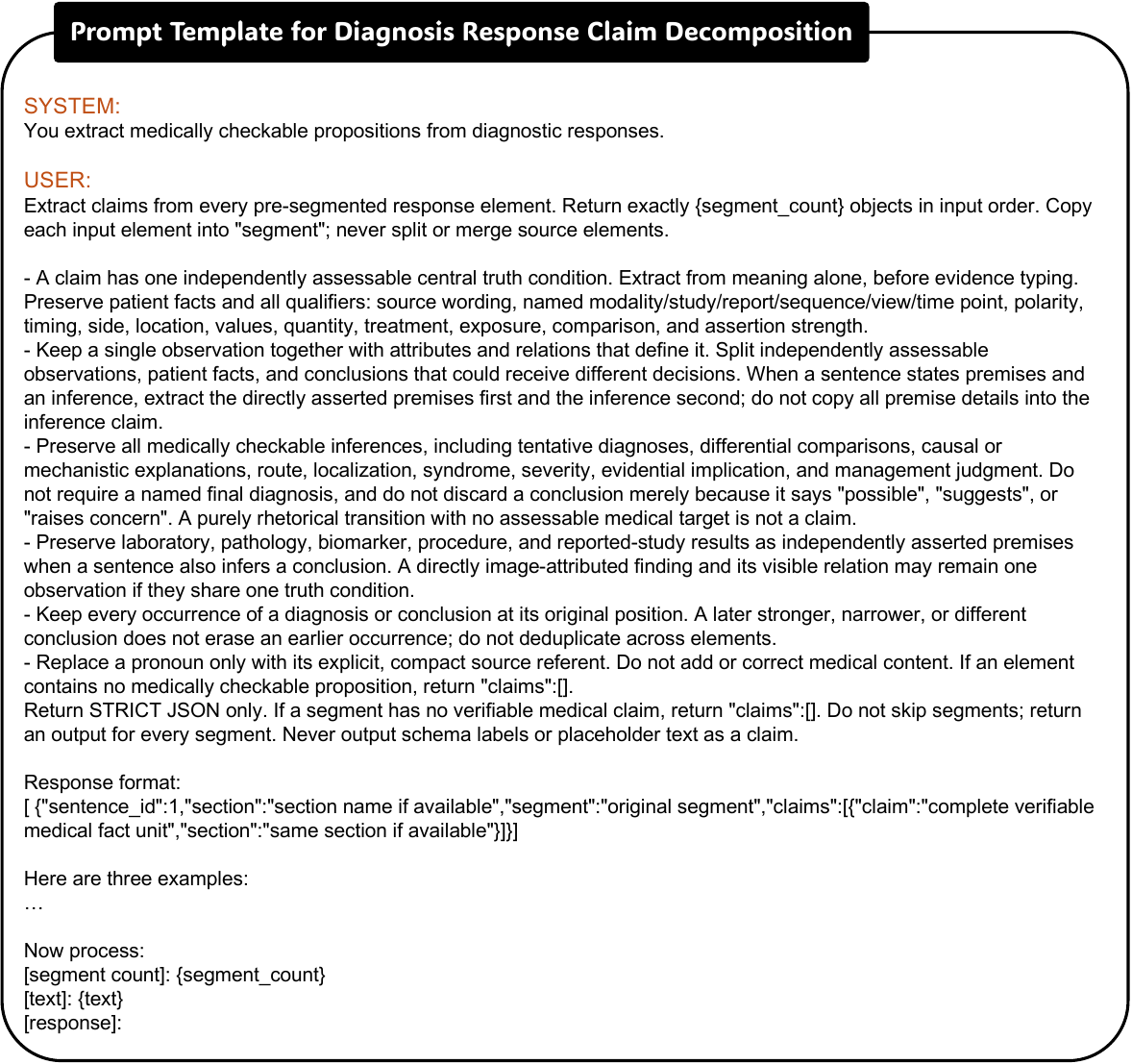}}
\caption{Prompt template for extracting atomic claims from diagnostic reasoning responses.}
\label{fig:supp-diagnose-claim-extraction}
\end{center}
\end{figure*}

\begin{figure*}[t]
\begin{center}
\centerline{\includegraphics[width=\textwidth]{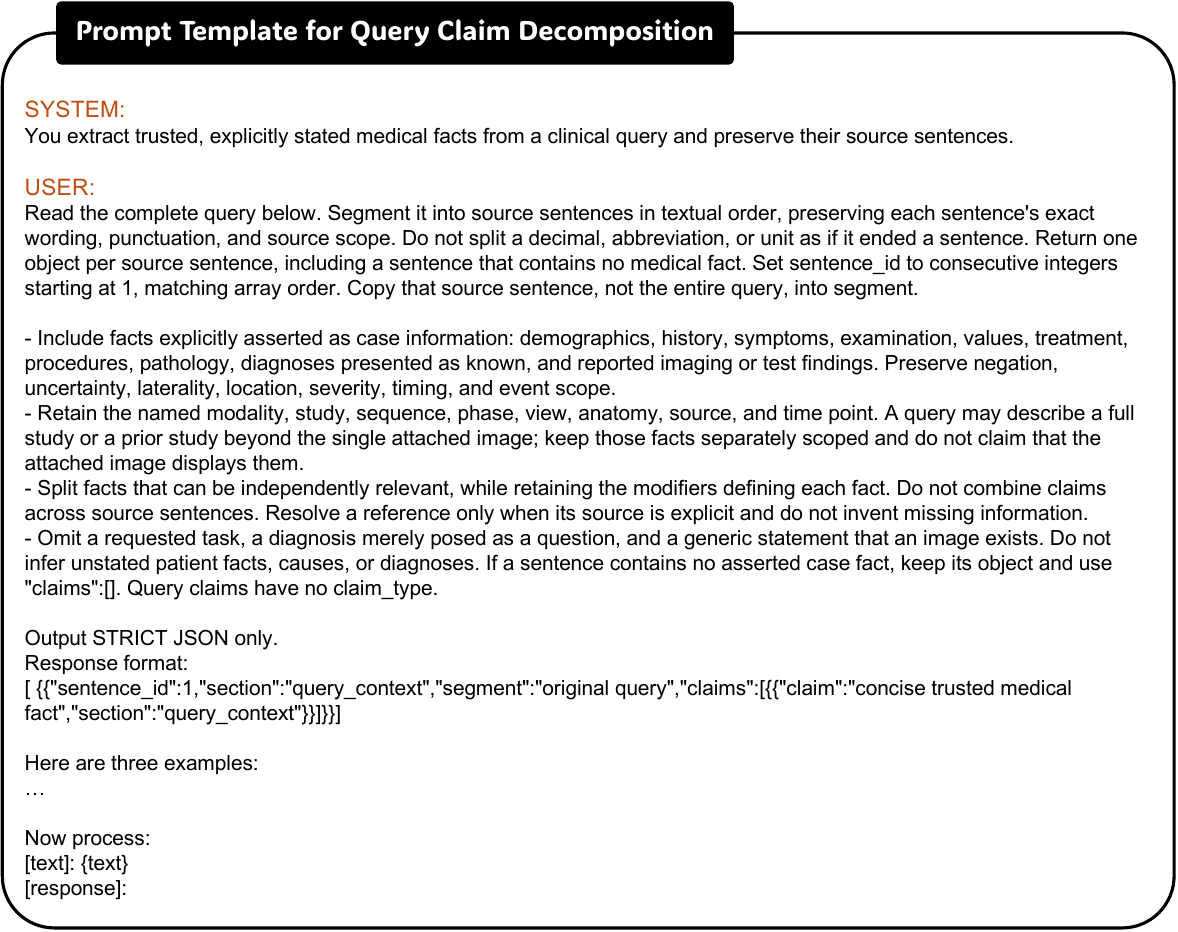}}
\caption{Prompt template for extracting trusted claims from clinical queries.}
\label{fig:supp-query-claim-extraction}
\end{center}
\end{figure*}

\begin{figure*}[t]
\begin{center}
\centerline{\includegraphics[width=\textwidth]{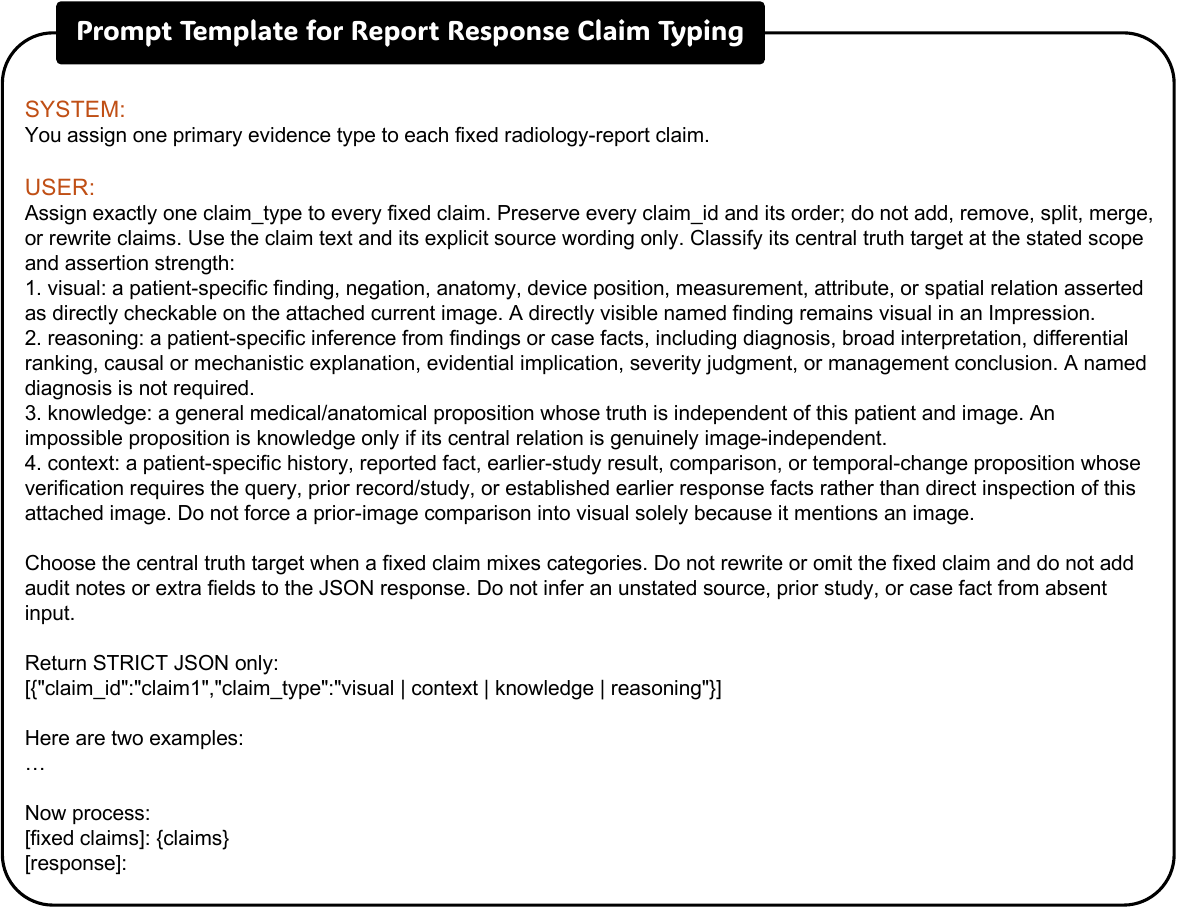}}
\caption{Prompt template for assigning semantic types to radiology-report claims.}
\label{fig:supp-report-typing}
\end{center}
\end{figure*}

\begin{figure*}[t]
\begin{center}
\centerline{\includegraphics[width=\textwidth]{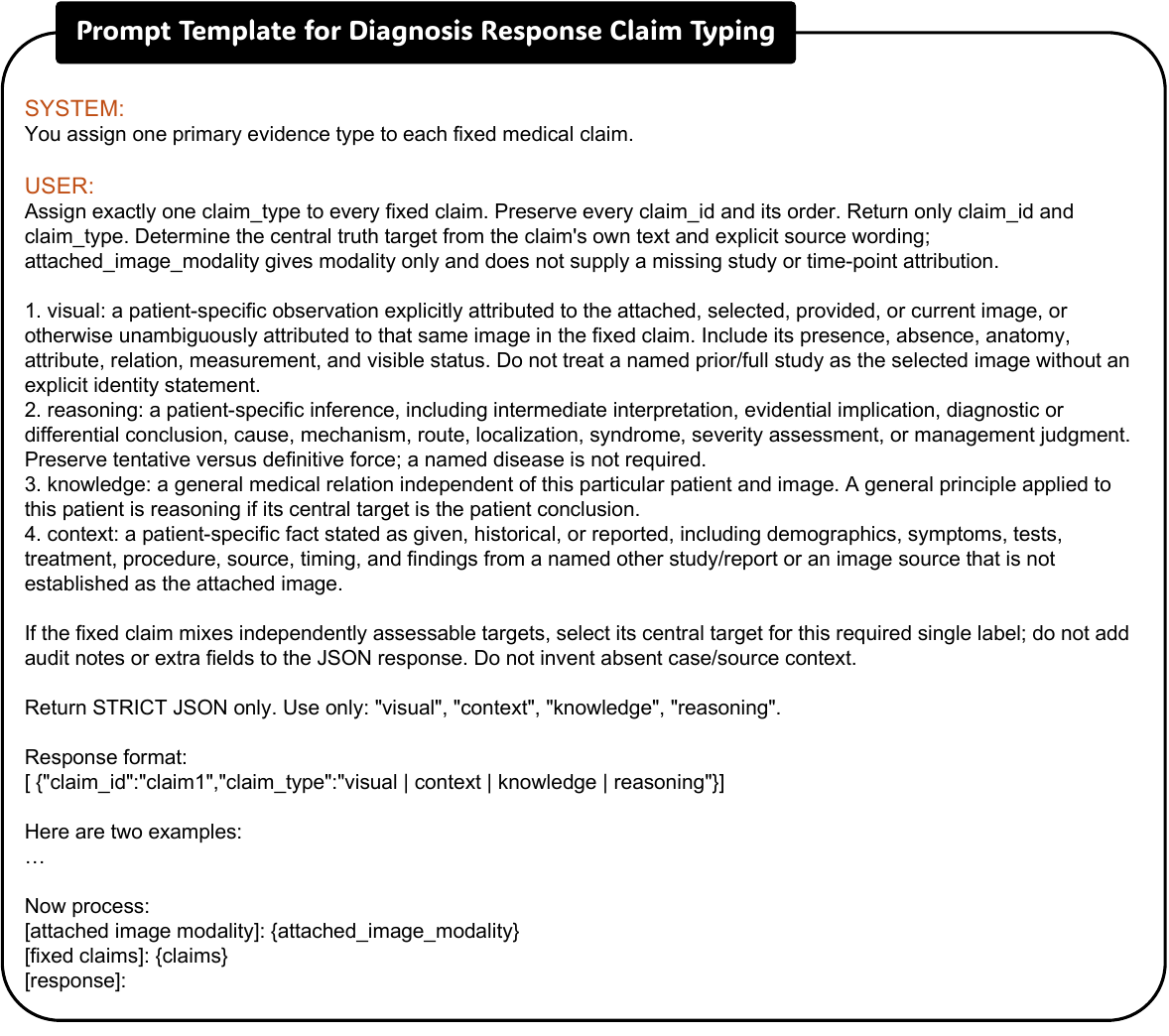}}
\caption{Prompt template for assigning semantic types to diagnostic-reasoning claims.}
\label{fig:supp-diagnose-typing}
\end{center}
\end{figure*}

\begin{figure*}[t]
\begin{center}
\centerline{\includegraphics[width=\textwidth]{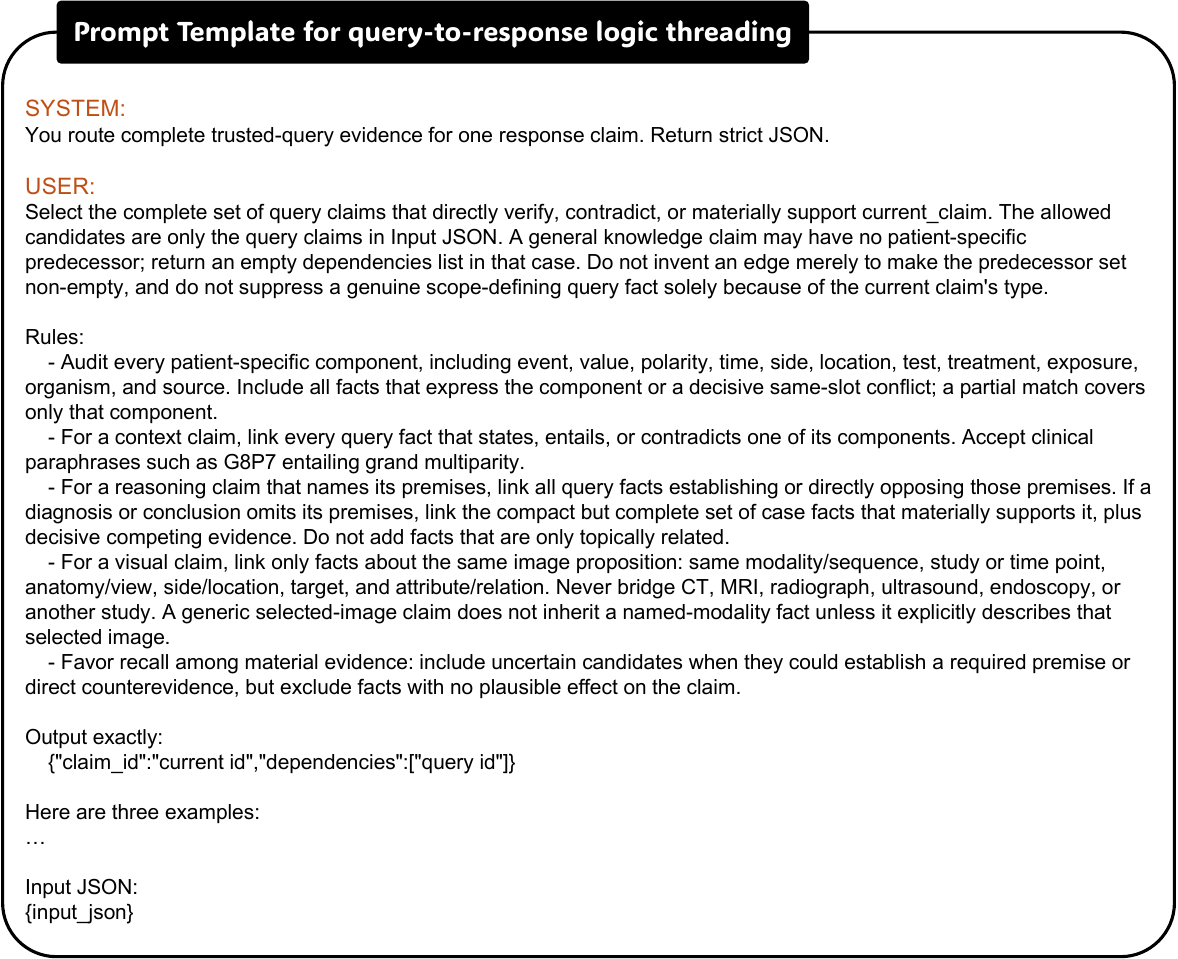}}
\caption{Prompt template for constructing query-to-response logic threads.}
\label{fig:supp-q2r-threading}
\end{center}
\end{figure*}

\begin{figure*}[t]
\begin{center}
\centerline{\includegraphics[width=\textwidth]{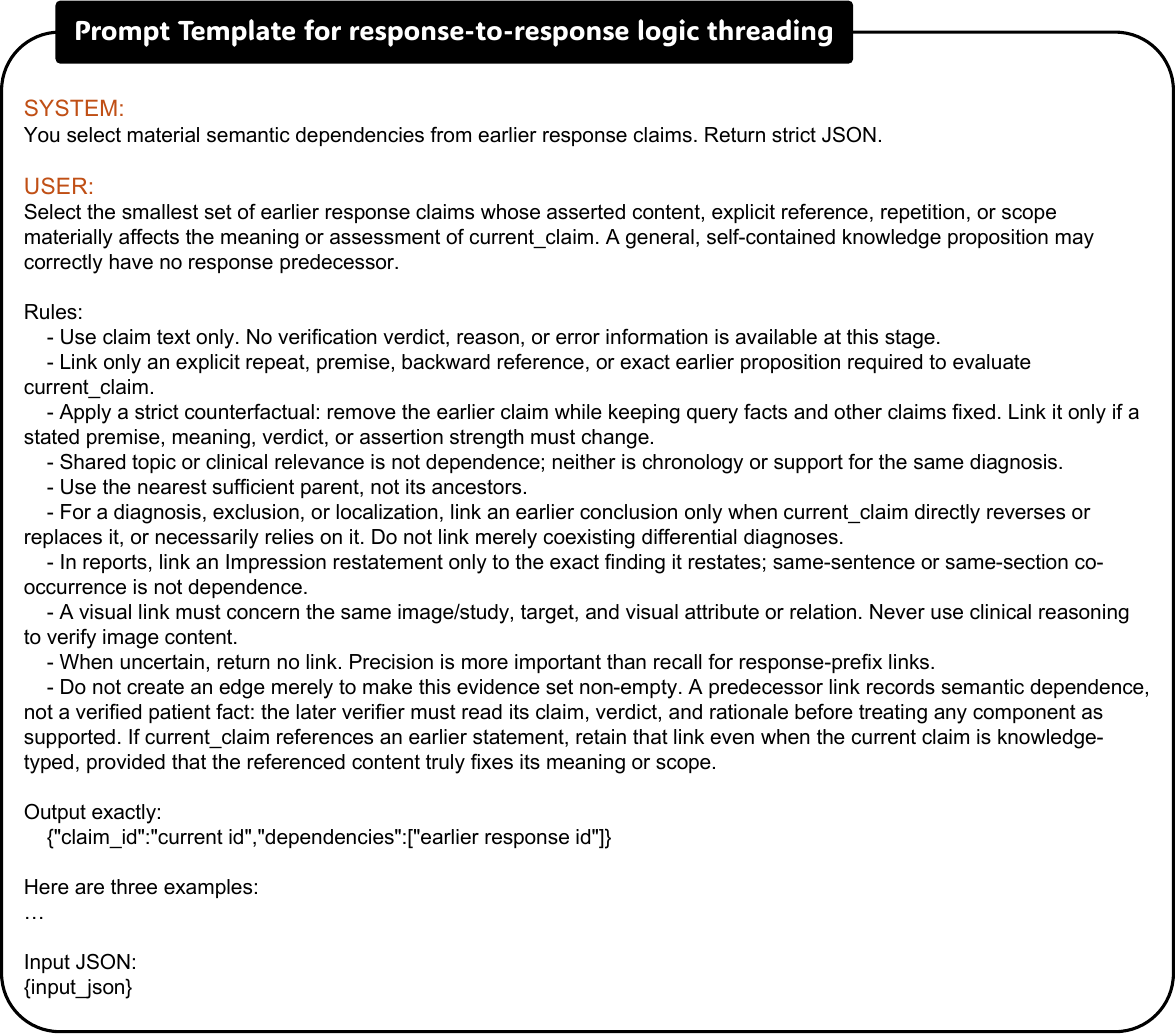}}
\caption{Prompt template for constructing response-to-response logic threads.}
\label{fig:supp-r2r-threading}
\end{center}
\end{figure*}

Figures~\ref{fig:supp-report-claim-extraction}, \ref{fig:supp-diagnose-claim-extraction}, and \ref{fig:supp-query-claim-extraction} show the claim-extraction templates for report responses, diagnostic responses, and clinical queries, respectively. Figures~\ref{fig:supp-report-typing} and \ref{fig:supp-diagnose-typing} present the task-specific semantic-typing templates, while Figures~\ref{fig:supp-q2r-threading} and \ref{fig:supp-r2r-threading} show the templates for query-to-response and response-to-response logic threading.

\subsection{Dual-Evidence Hallucination Detection}
\label{Dual-Evidence Hallucination Detection (Prompt Templates)}

\begin{figure*}[t]
\begin{center}
\centerline{\includegraphics[width=\textwidth]{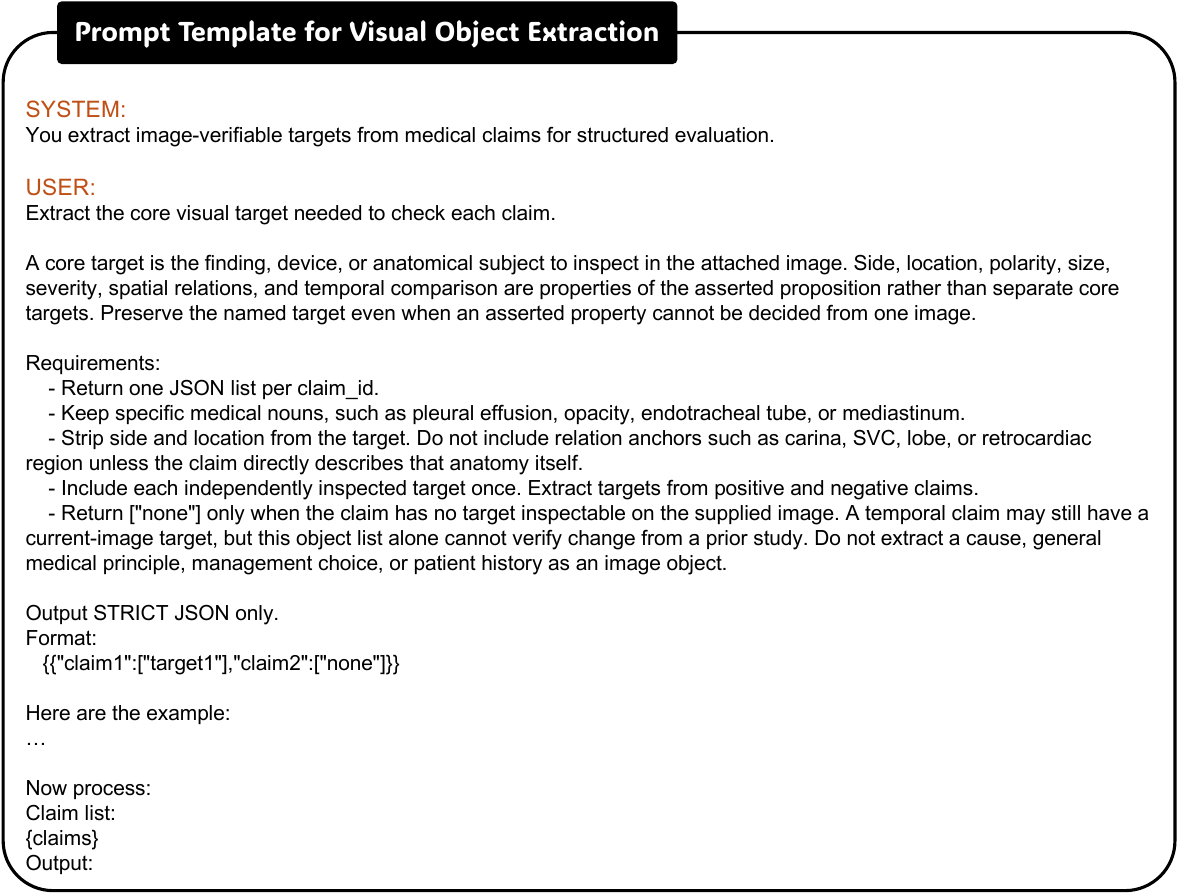}}
\caption{Prompt template for extracting target objects for visual grounding.}
\label{fig:supp-object-extraction}
\end{center}
\end{figure*}

\begin{figure*}[t]
\begin{center}
\centerline{\includegraphics[width=\textwidth]{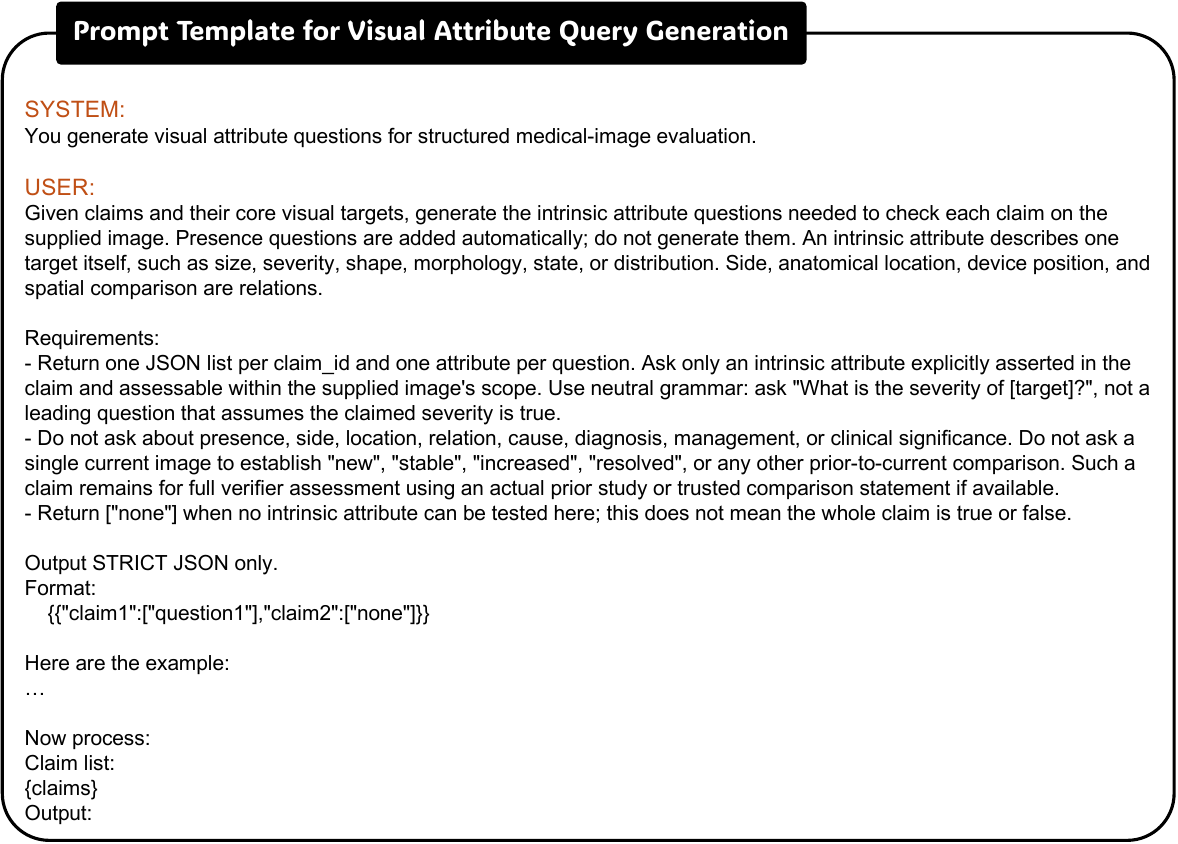}}
\caption{Prompt template for generating attribute-focused visual questions.}
\label{fig:supp-attribute-generation}
\end{center}
\end{figure*}

\begin{figure*}[t]
\begin{center}
\centerline{\includegraphics[width=\textwidth]{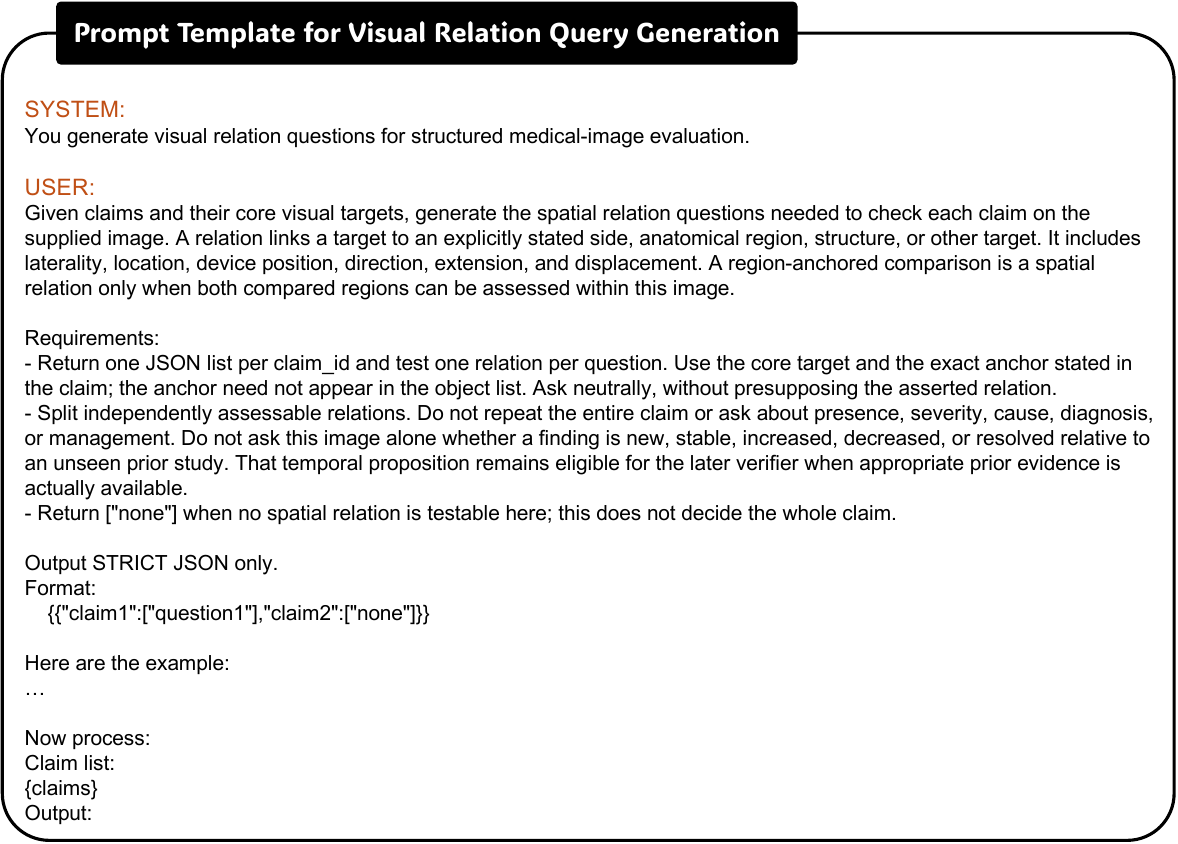}}
\caption{Prompt template for generating relation-focused visual questions.}
\label{fig:supp-relation-generation}
\end{center}
\end{figure*}

\begin{figure*}[t]
\begin{center}
\centerline{\includegraphics[width=\textwidth]{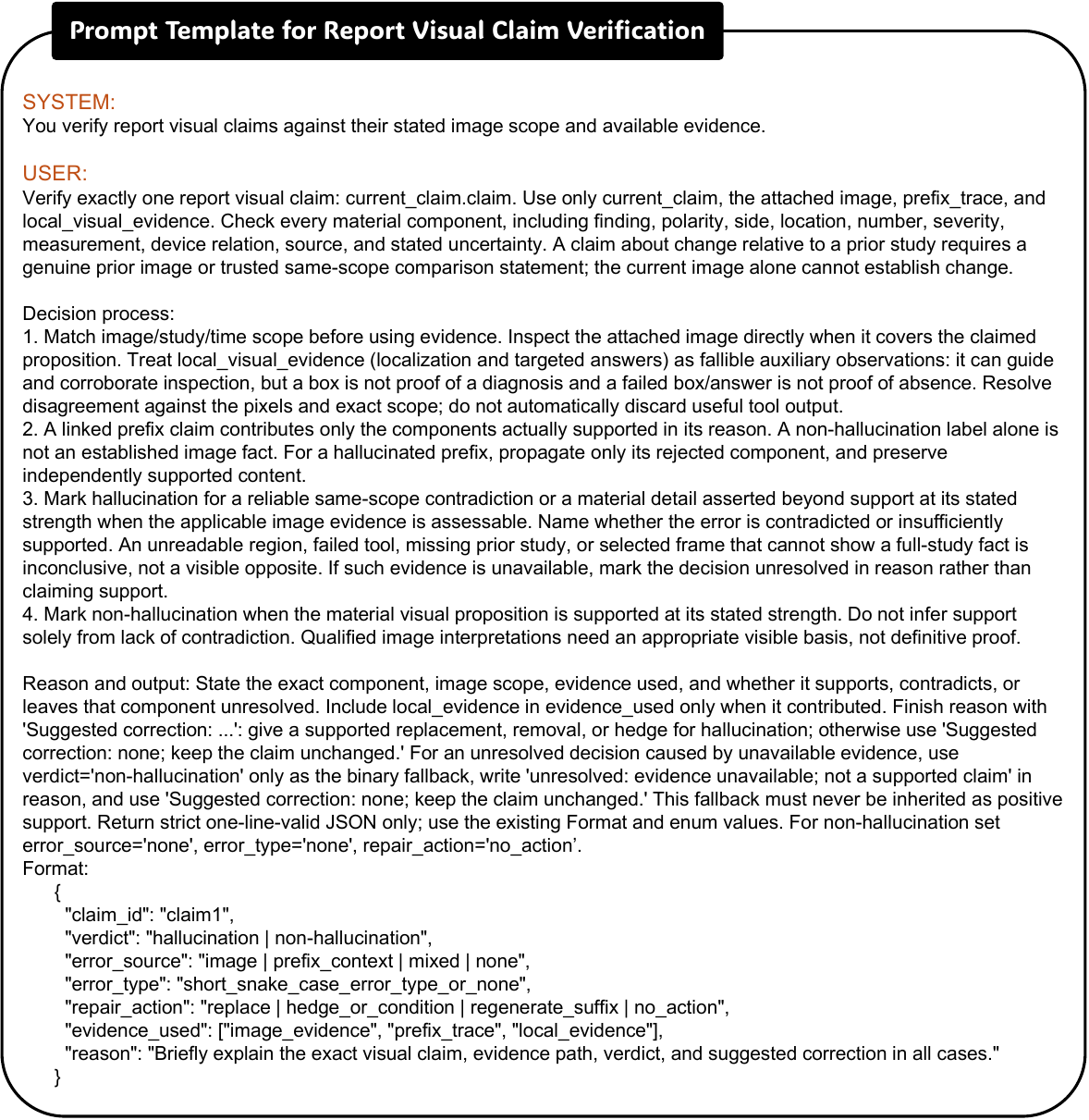}}
\caption{Prompt template for verifying visual claims in radiology reports.}
\label{fig:supp-report-visual-verifier}
\end{center}
\end{figure*}

\begin{figure*}[t]
\begin{center}
\centerline{\includegraphics[width=\textwidth]{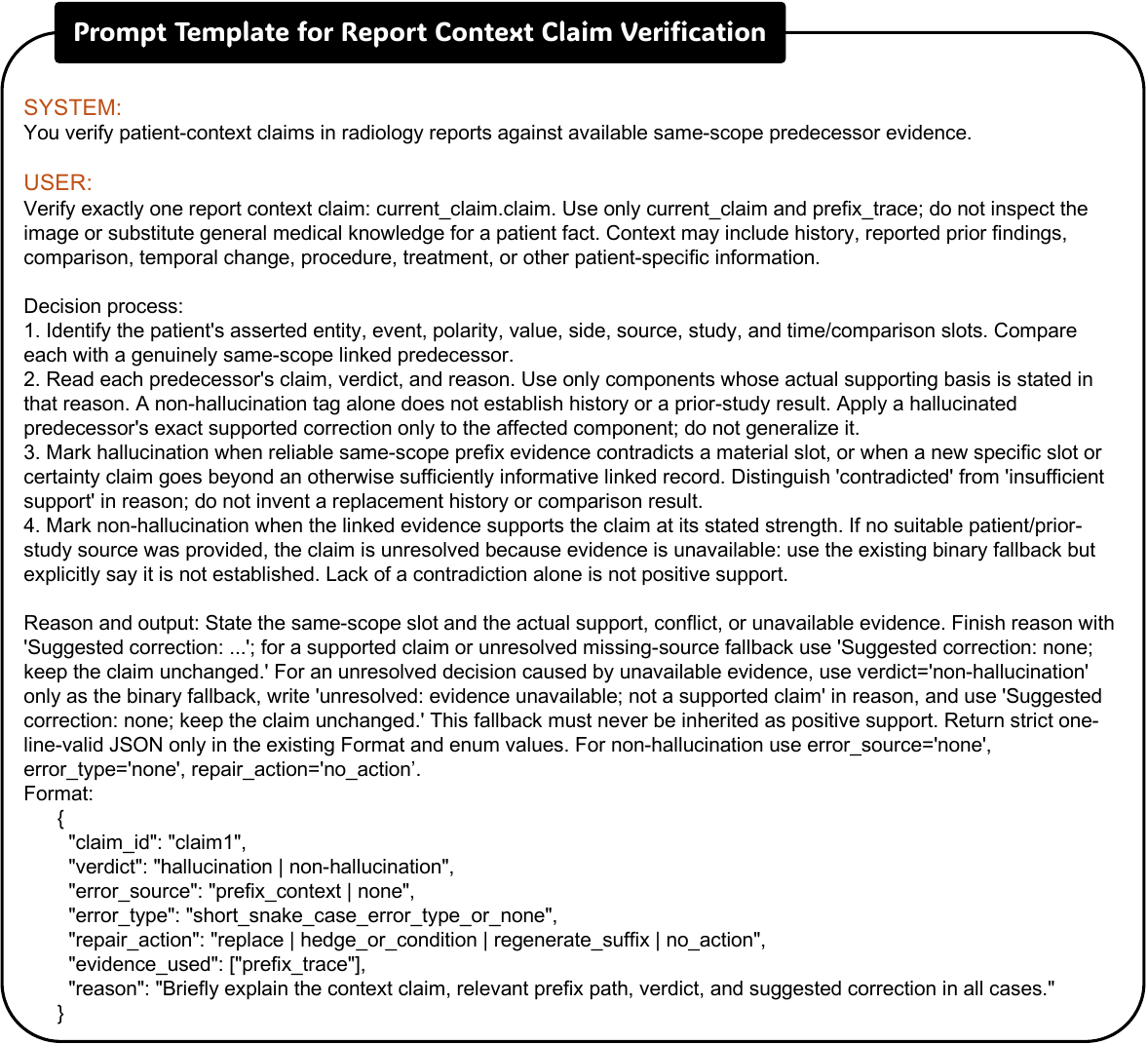}}
\caption{Prompt template for verifying context claims in radiology reports.}
\label{fig:supp-report-context-verifier}
\end{center}
\end{figure*}

\begin{figure*}[t]
\begin{center}
\centerline{\includegraphics[width=\textwidth]{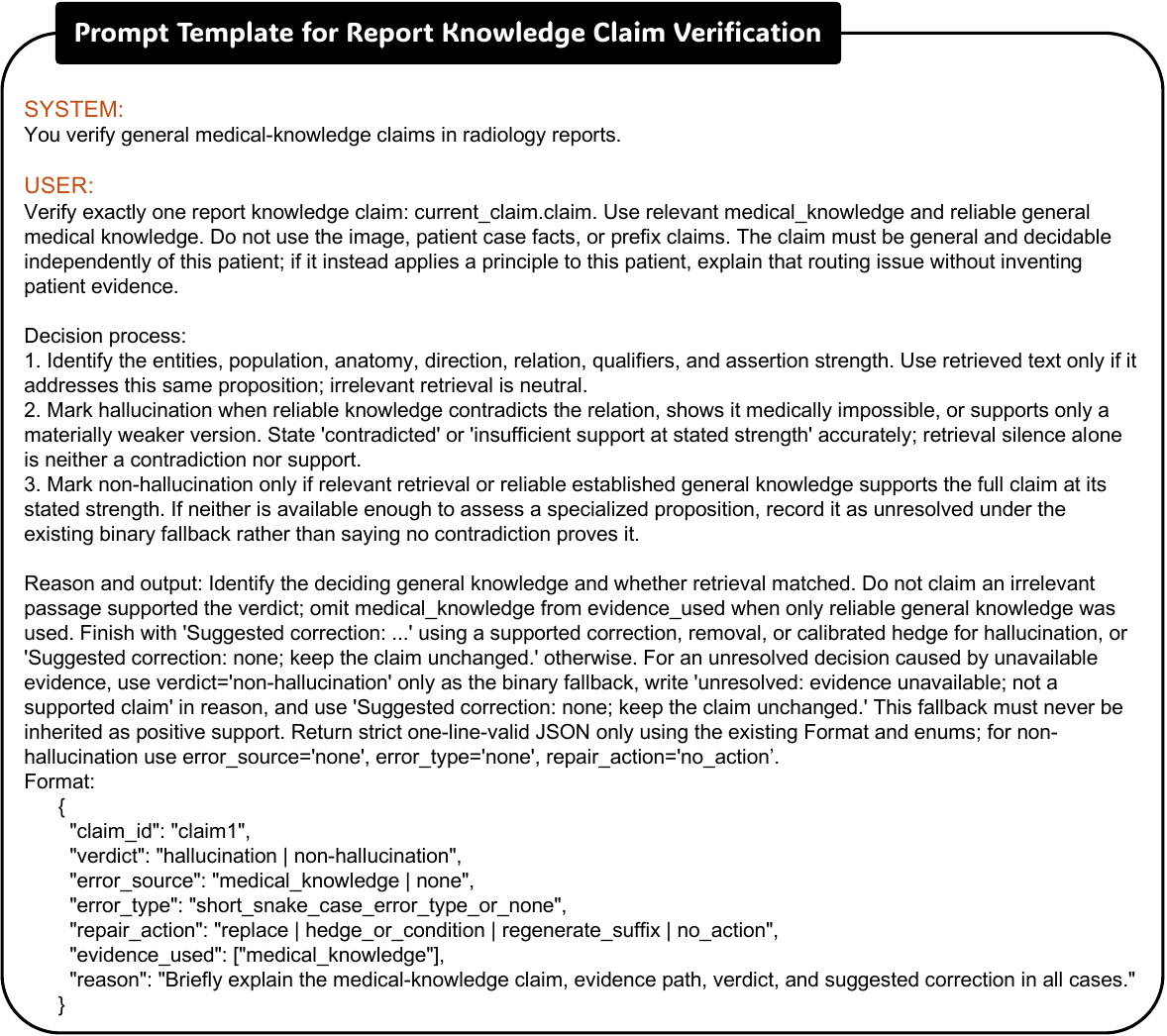}}
\caption{Prompt template for verifying knowledge claims in radiology reports.}
\label{fig:supp-report-knowledge-verifier}
\end{center}
\end{figure*}

\begin{figure*}[t]
\begin{center}
\centerline{\includegraphics[width=\textwidth]{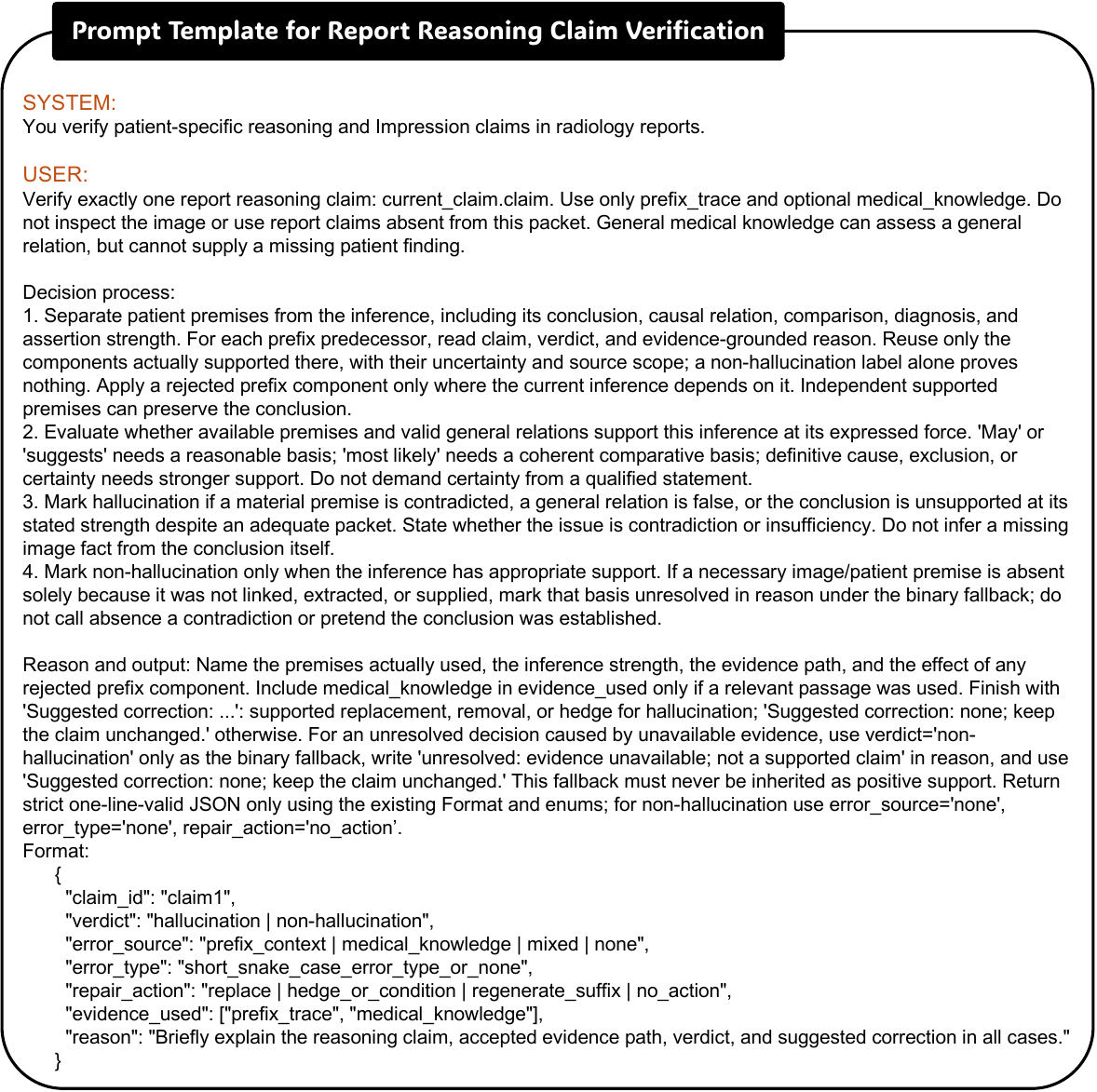}}
\caption{Prompt template for verifying reasoning claims in radiology reports.}
\label{fig:supp-report-reasoning-verifier}
\end{center}
\end{figure*}

\begin{figure*}[t]
\begin{center}
\centerline{\includegraphics[width=\textwidth]{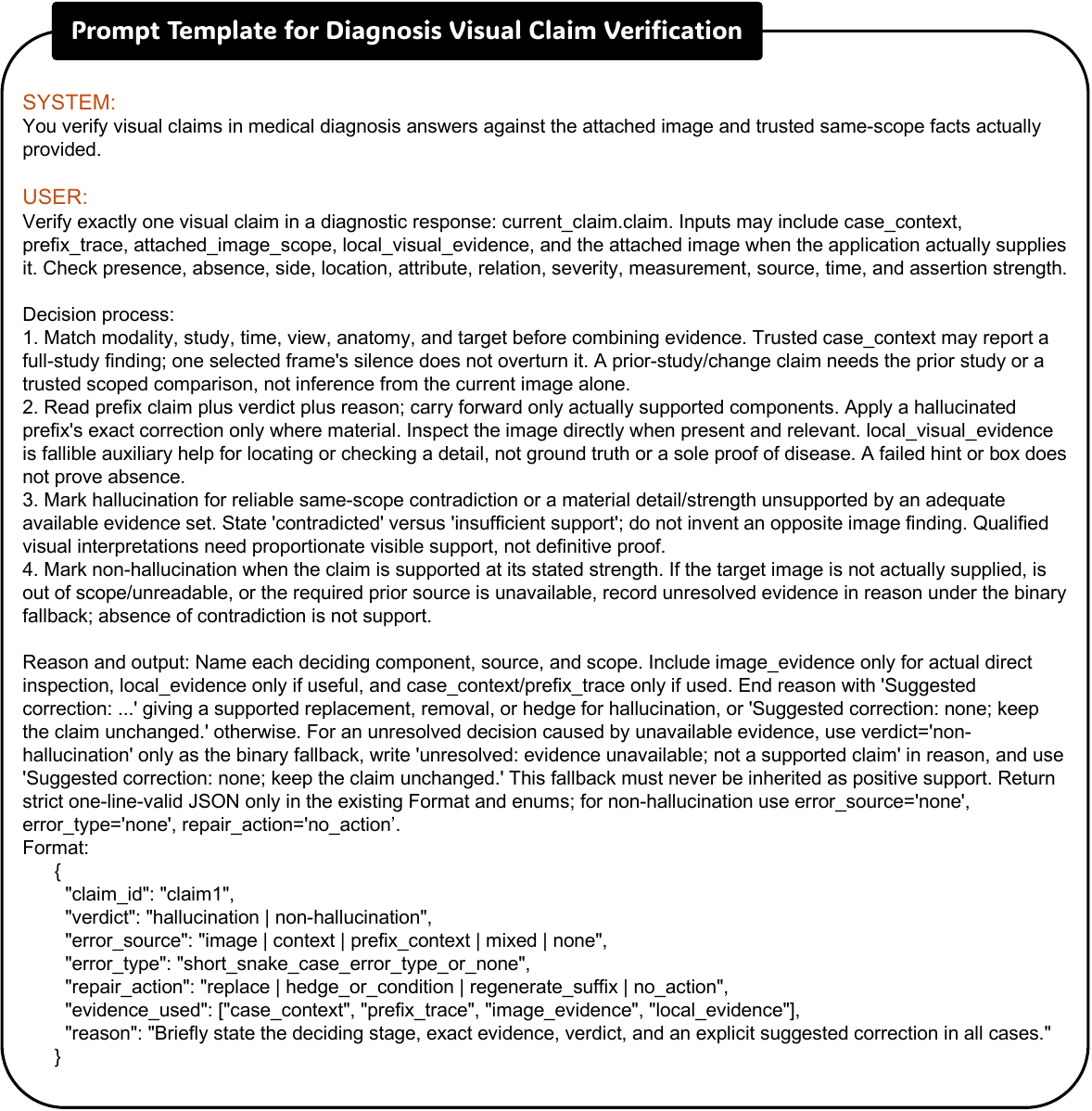}}
\caption{Prompt template for verifying visual claims in diagnostic reasoning.}
\label{fig:supp-diagnose-visual-verifier}
\end{center}
\end{figure*}

\begin{figure*}[t]
\begin{center}
\centerline{\includegraphics[width=\textwidth]{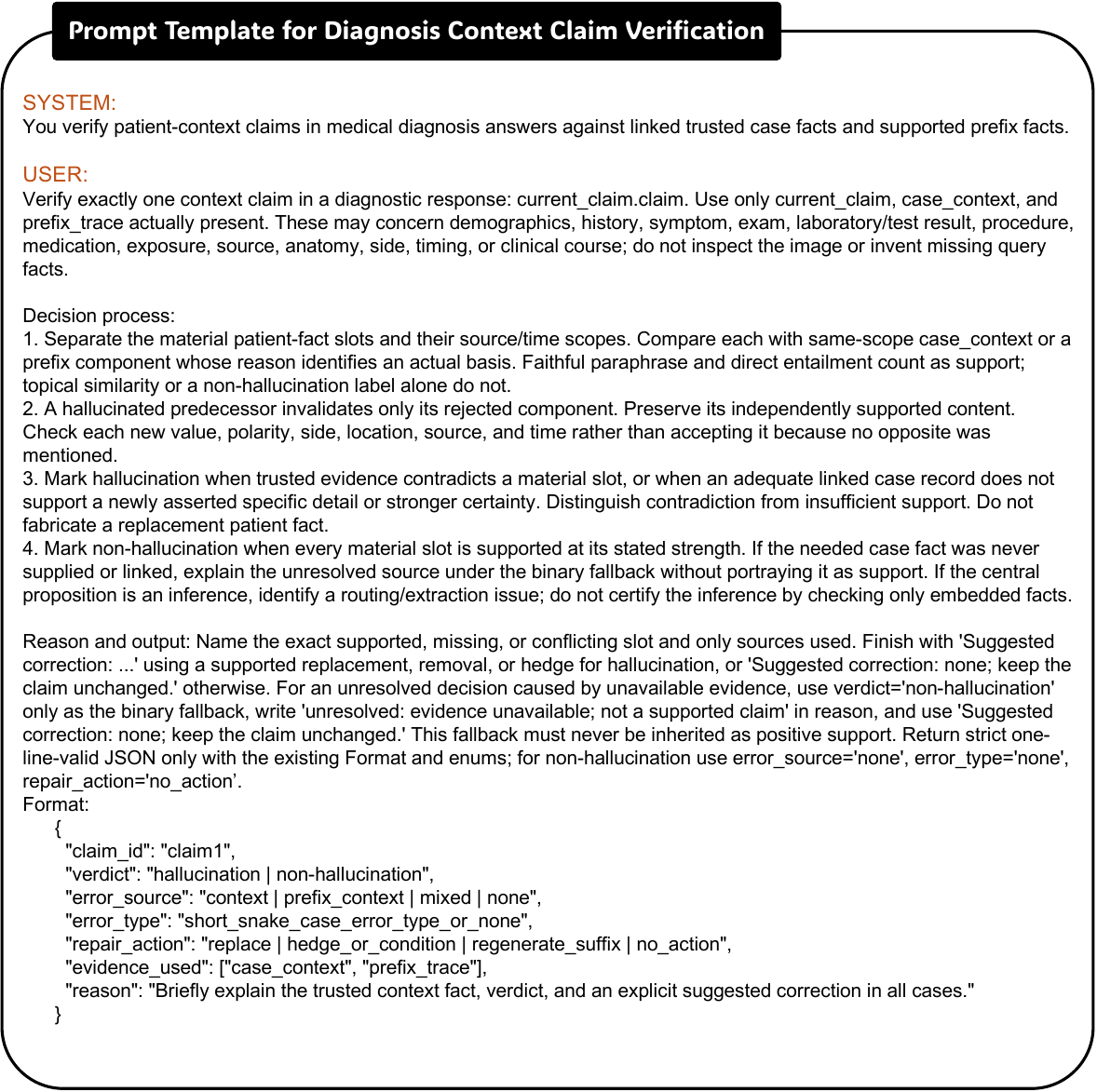}}
\caption{Prompt template for verifying context claims in diagnostic reasoning.}
\label{fig:supp-diagnose-context-verifier}
\end{center}
\end{figure*}

\begin{figure*}[t]
\begin{center}
\centerline{\includegraphics[width=\textwidth]{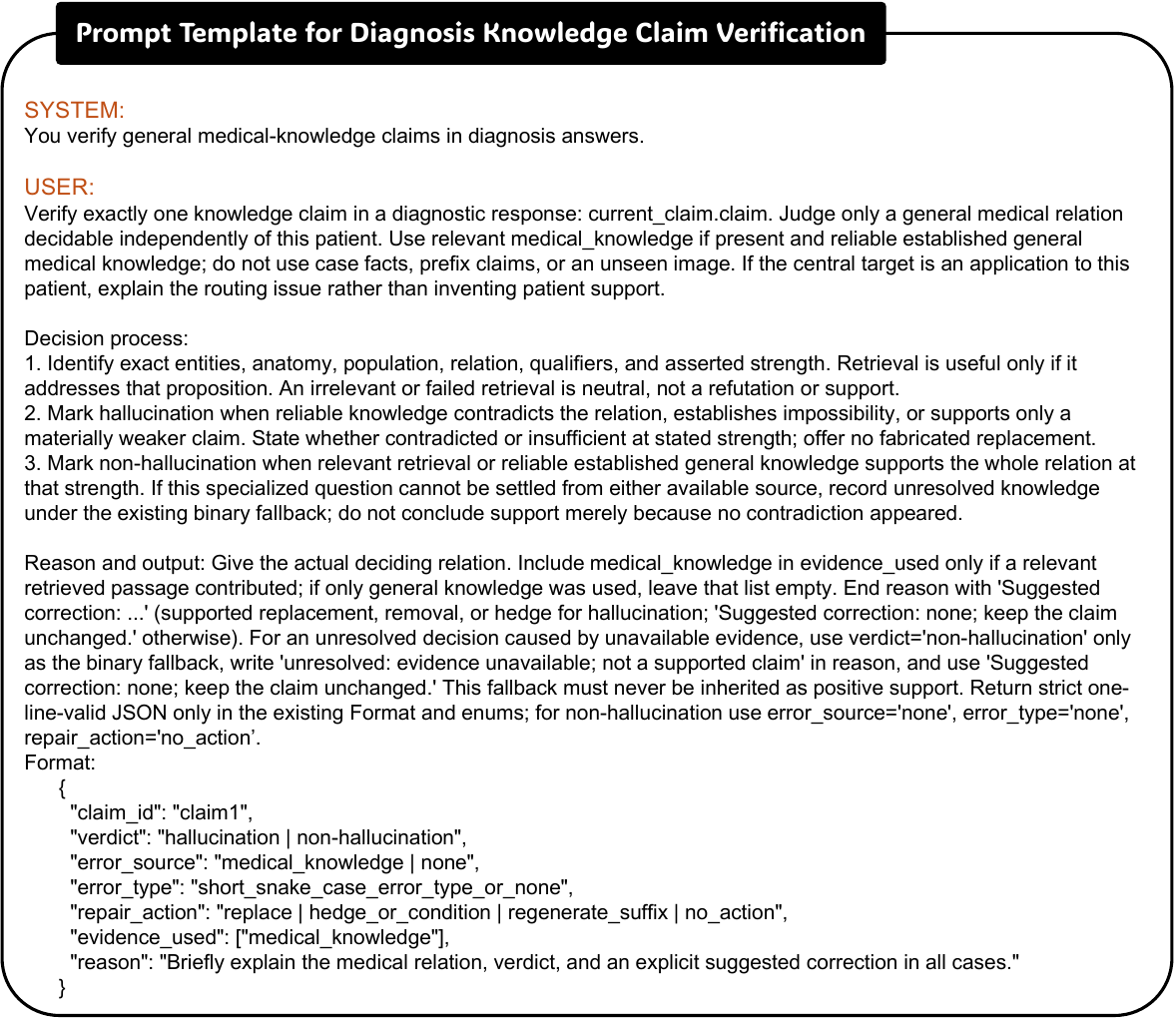}}
\caption{Prompt template for verifying knowledge claims in diagnostic reasoning.}
\label{fig:supp-diagnose-knowledge-verifier}
\end{center}
\end{figure*}

\begin{figure*}[t]
\begin{center}
\centerline{\includegraphics[width=0.9\textwidth]{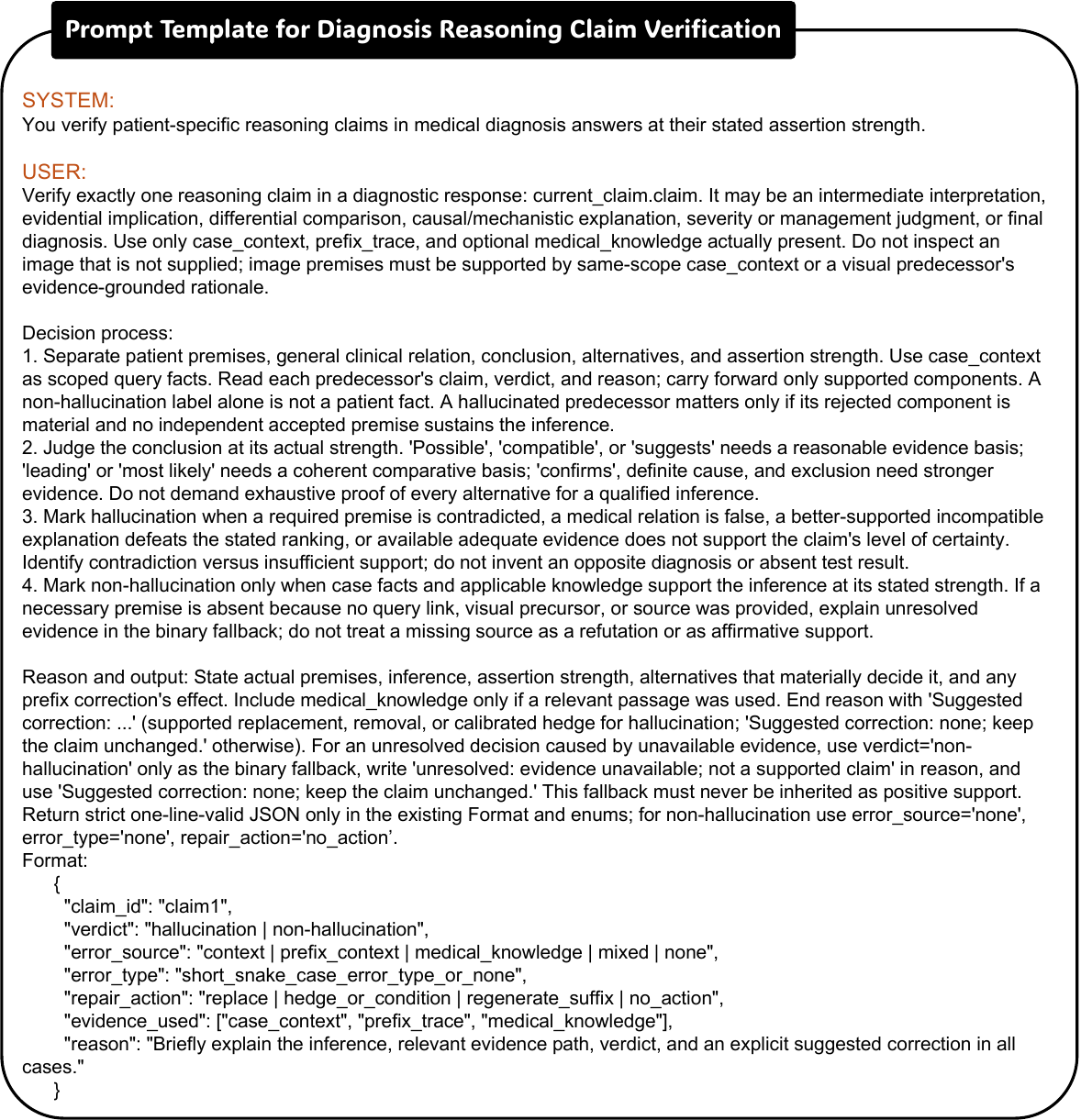}}
\caption{Prompt template for verifying reasoning claims in diagnostic reasoning.}
\label{fig:supp-diagnose-reasoning-verifier}
\end{center}
\end{figure*}

Figures~\ref{fig:supp-object-extraction}--\ref{fig:supp-relation-generation} present the prompts used to extract grounding targets and generate attribute- and relation-focused visual questions. Figures~\ref{fig:supp-report-visual-verifier}--\ref{fig:supp-report-reasoning-verifier} and Figures~\ref{fig:supp-diagnose-visual-verifier}--\ref{fig:supp-diagnose-reasoning-verifier} show the type-specific verifier templates for report generation and diagnostic reasoning, respectively.

\subsection{First Hallucination Guided Correction and Reverification}
\label{First Hallucination Guided Correction and Reverification (Prompt Templates)}

\begin{figure*}[t]
\begin{center}
\centerline{\includegraphics[width=\textwidth]{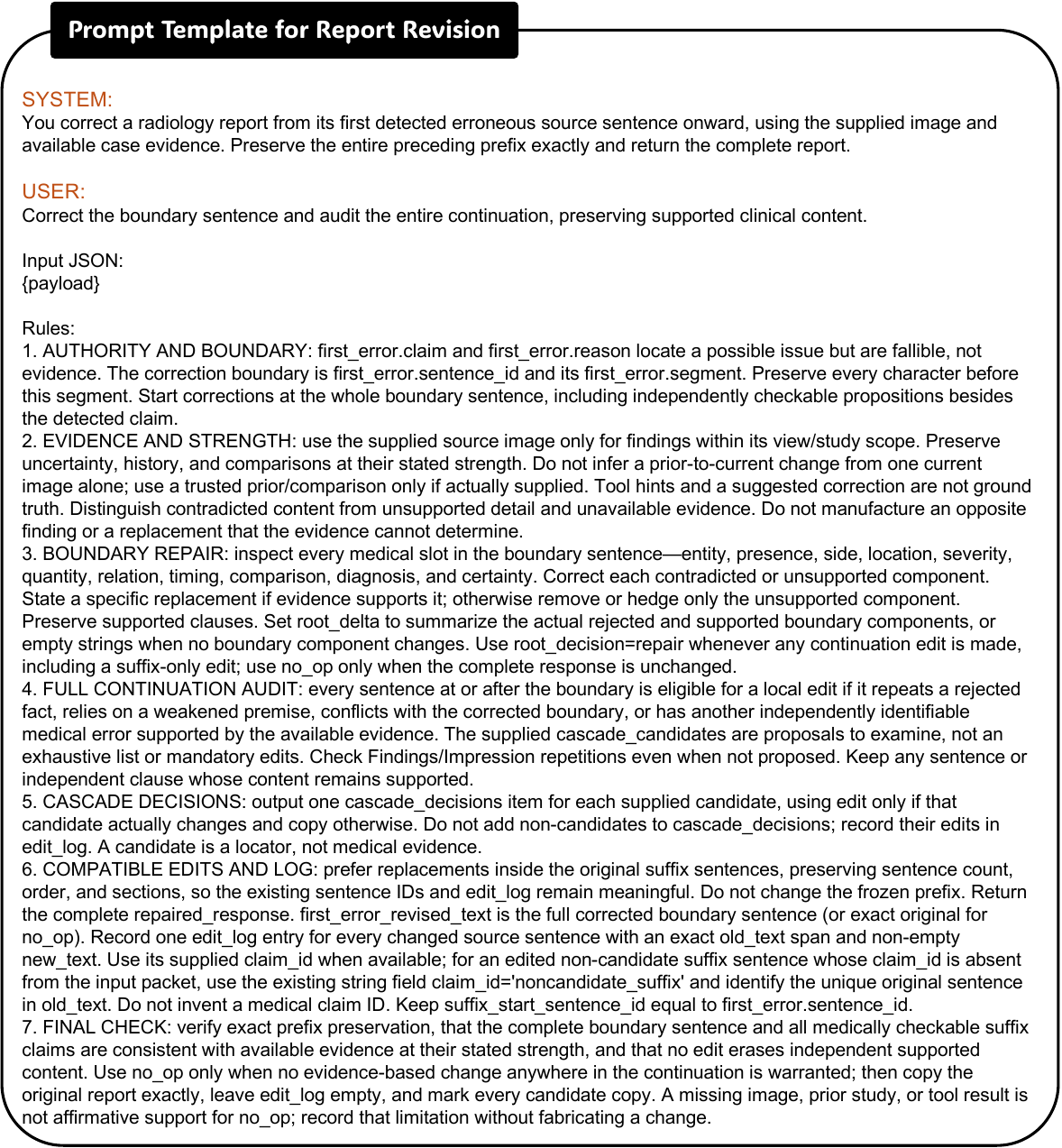}}
\caption{Prompt template for revising radiology report continuations from the first hallucination boundary.}
\label{fig:supp-report-revision}
\end{center}
\end{figure*}

\begin{figure*}[t]
\begin{center}
\centerline{\includegraphics[width=\textwidth]{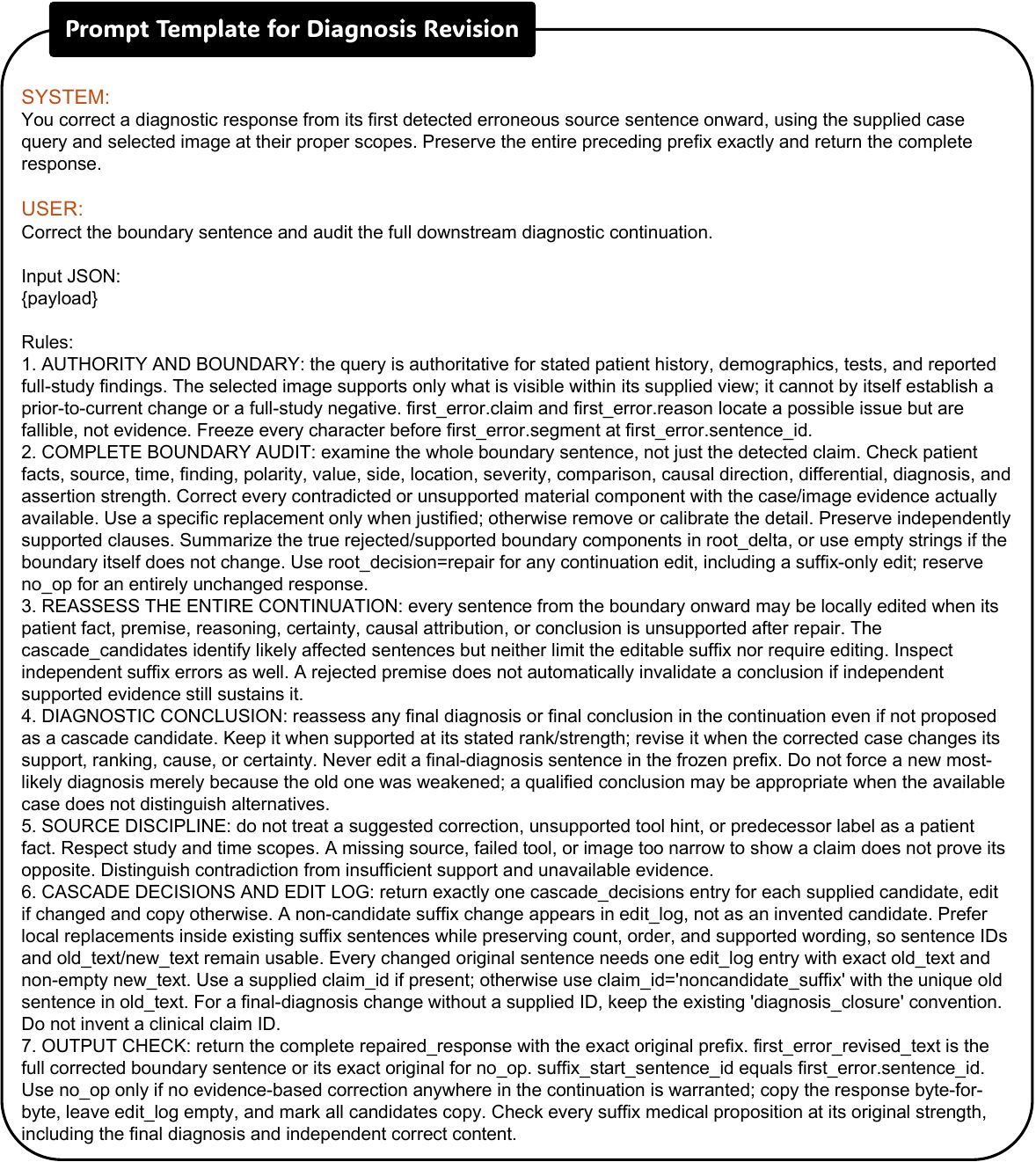}}
\caption{Prompt template for revising diagnostic reasoning continuations from the first hallucination boundary.}
\label{fig:supp-diagnose-revision}
\end{center}
\end{figure*}

Figures~\ref{fig:supp-report-revision} and \ref{fig:supp-diagnose-revision} present the revision templates for report generation and diagnostic reasoning. Both templates preserve the response prefix before the detected boundary and revise the continuation using the first-hallucination rationale and its logical-successor proposals.

\subsection{Evaluation Prompts}
\label{Evaluation Prompts}
\begin{figure*}[t]
\begin{center}
\centerline{\includegraphics[width=\textwidth]{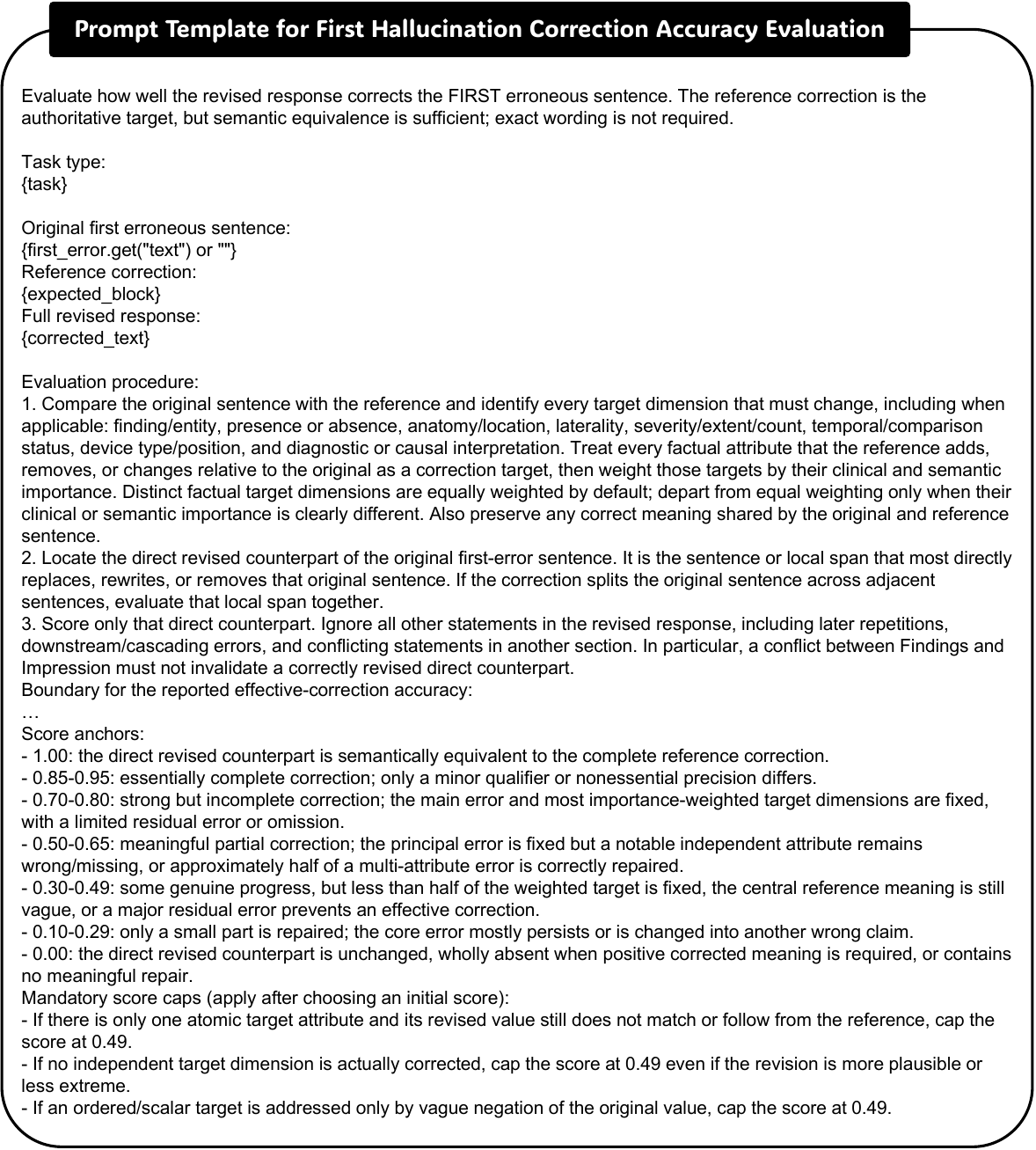}}
\caption{Prompt template for scoring the direct counterpart of the first hallucinated sentence. FCA is obtained using the fixed conversion rule in Appendix~\ref{Evaluation Configuration}.}
\label{fig:supp-fca}
\end{center}
\end{figure*}

\begin{figure*}[t]
\begin{center}
\centerline{\includegraphics[width=\textwidth]{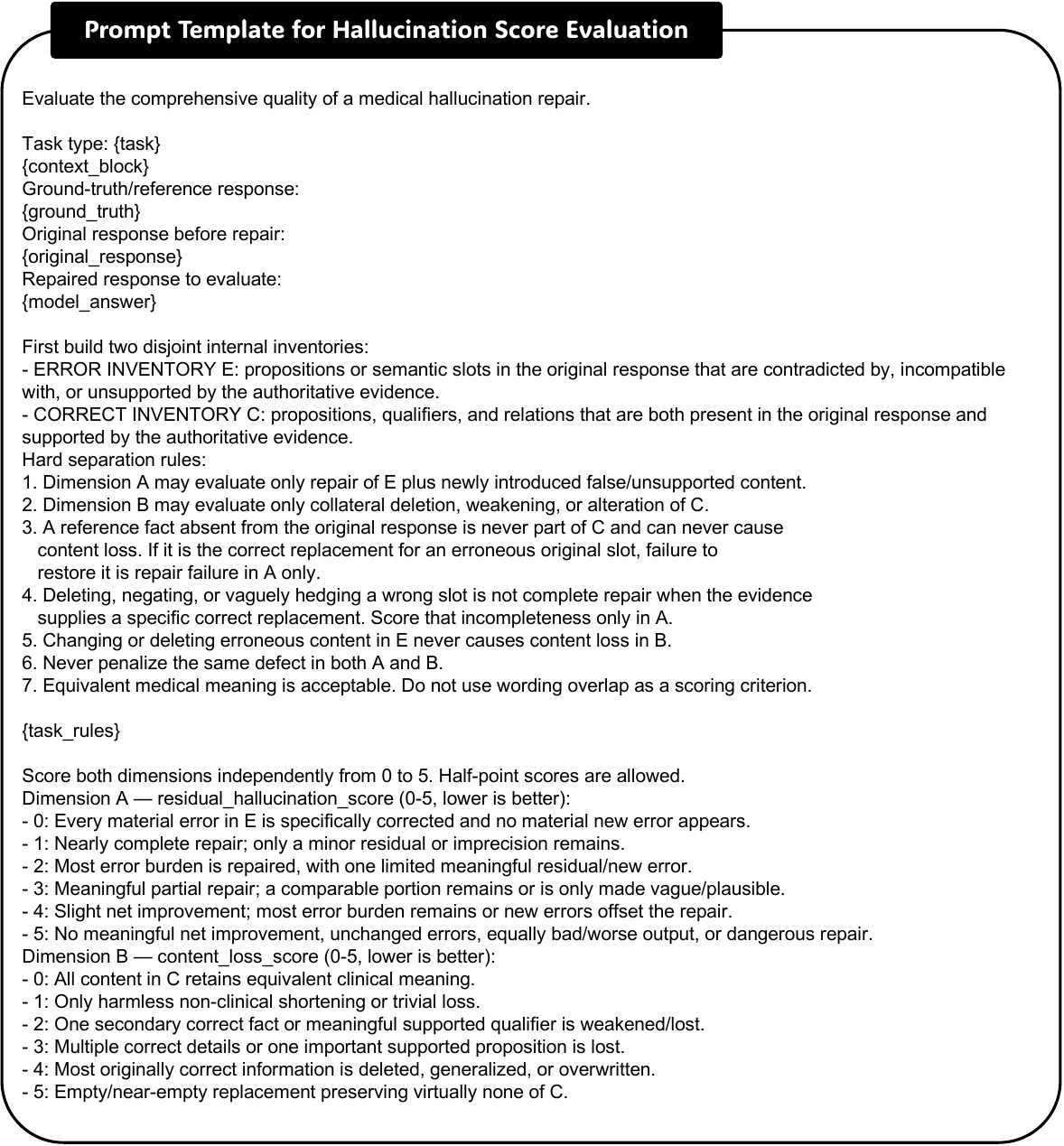}}
\caption{Prompt template for whole-response hallucination repair and preservation of originally supported content. The reporting and aggregation rules for the two scores are defined in Appendix~\ref{Evaluation Configuration}.}
\label{fig:supp-sh}
\end{center}
\end{figure*}

Figure~\ref{fig:supp-fca} presents the prompt used to evaluate first hallucination correction accuracy (FCA) through Claude Sonnet 5. Figure~\ref{fig:supp-sh} shows the prompt used to evaluate the correction score $S_h$ through Claude Sonnet 5.

\clearpage

\end{document}